\PassOptionsToPackage{table}{xcolor}

\makeatletter
\disable@package@load{newtxmath}{}
\makeatother
\documentclass[sigconf,nonacm]{aamas}

\usepackage{balance}
\usepackage[utf8]{inputenc}
\usepackage[T1]{fontenc}
\usepackage{nicefrac}
\usepackage{microtype}

\usepackage{amsmath, amssymb, amsthm}
\usepackage{mathrsfs}
\usepackage{xspace}

\usepackage{bm}
\usepackage[caption=false,font=footnotesize]{subfig}

\usepackage{array}
\usepackage{makecell}
\newcolumntype{L}[1]{>{\raggedright\arraybackslash}p{#1}}
\newcolumntype{C}[1]{>{\centering\arraybackslash}p{#1}}

\usepackage{colortbl}
\usepackage[ruled,vlined]{algorithm2e}

\usepackage{paralist}
\usepackage{adjustbox}

\usepackage{proof}
\renewenvironment{proof}[1][Proof]
  {\par\noindent\textit{#1.}\ }
  {\hfill$\square$\par}

\usepackage{xparse}

\usepackage[most]{tcolorbox}
\tcbuselibrary{theorems}

\newtcbtheorem[number within=section]{boxeddefinition}{Definition}{
  enhanced,
  breakable,
  colback=white,
  colframe=black!60,
  boxrule=0.6pt,
  arc=1.2mm,
  left=6pt,right=6pt,top=6pt,bottom=6pt,
  fonttitle=\bfseries,
  coltitle=black,
  attach title to upper,
  boxed title style={
    colback=black!3,
    colframe=black!60,
    boxrule=0.6pt,
    arc=1.2mm
  }
}{def}

\usepackage[inline]{enumitem}

\usepackage{stmaryrd}

\usepackage{tikz}
\usetikzlibrary{shapes.geometric}
\usetikzlibrary{arrows.meta,arrows,positioning,calc}
\usetikzlibrary{automata}

\usepackage{graphicx}
\usepackage[table]{xcolor}
\usepackage{placeins}

\usepackage{float}

\newcommand{\IPaths}{\ensuremath{\mathsf{IPaths}}}
\newcommand{\Ag}{\mathsf{Ag}}

\newcommand{\Ap}{\mathsf{Ap}}

\newcommand{\Model}{\mathcal{M}}
\newcommand{\Abs}{\widehat\Model}
\newcommand{\StateSpace}{\mathcal{S}}
\newcommand{\AbsStateSpace}{\widehat\StateSpace}
\newcommand{\ActionSpace}{\mathcal{A}}
\newcommand{\ObsSpace}{\mathcal{O}}
\newcommand{\AbsObsSpace}{\widehat\ObsSpace}
\newcommand{\ObsAbs}{\mathsf{abs}}
\newcommand{\CommSpace}{\mathsf{C}}
\newcommand{\ActionRect}{\mathcal{R}}
\newcommand{\Trans}{\mathcal{P}}
\newcommand{\AbsTrans}{\widehat\Trans}
\newcommand{\ObsKernel}{\Omega}
\newcommand{\AbsObsKernel}{\widehat\ObsKernel}
\newcommand{\Reward}{R}
\newcommand{\Label}{\mathcal{L}}
\newcommand{\AbsLabel}{\widehat\Label}
\newcommand{\Dist}{\mathcal{D}}
\newcommand{\NoMsg}{\epsilon}
\newcommand{\MessageLength}{\mathsf{len}}
\newcommand{\TokenCost}{\mathsf{tok}}
\newcommand{\CommBudget}{\mathcal{B}}
\newcommand{\MinCommBudget}{\CommBudget_{\boldsymbol\alpha}^\star}
\newcommand{\WorstCaseUsage}{\mathsf{U}^{\mathsf{wc}}}

\newcommand{\true}{\ensuremath{\top}}
\newcommand{\false}{\ensuremath{\bot}}

\newcommand{\LTL}{\ensuremath{\mathsf{LTL}}}
\newcommand{\SafeLTL}{\ensuremath{\LTL_{\mathsf{safe}}}}

\newcommand{\Next}{\ensuremath{\mathsf{X}}}

\newcommand{\WeakUntil}{\ensuremath{\mathsf{W}}}

\newcommand{\Always}{\ensuremath{\mathsf{G}}}

\newcommand{\defeq}{\mathrel{\overset{\mathrm{def}}{=}}}

\DeclareMathOperator{\Supp}{supp}
\newcommand{\WinningRegion}{\ensuremath{\mathsf{Win}^{\Box}}}
\newcommand{\SafeSpec}{\Phi_{\mathsf{safe}}}
\newcommand{\SafePolicies}{\Pi_{\mathsf{safe}}}
\newcommand{\ContractLibrary}{\mathcal{L}_{\mathcal{C}}}

\newcommand{\Contract}{\mathcal{C}}

\newcommand{\EXPTIME}{\ensuremath{\mathsf{EXPTIME}}}

\newtheorem{lemma}{Lemma}

\newtheorem{definition}{Definition}
\newtheorem{example}{Example}
\newtheorem*{example*}{Example}

\newtheorem{assumption}{Assumption}

\renewcommand{\iff}{\ensuremath{\leftrightarrow}}

\newcommand{\ITrace}{\ensuremath{\mathsf{ITrace}}}
\newcommand{\Trace}{\ensuremath{\mathscr{T}}}

\newcommand{\ShieldObject}{\mathsf{Sh}}
\newcommand{\CommUpdate}{\mathsf{CUpd}}
\newcommand{\ObsUpdate}{\mathsf{AUpd}}
\newcommand{\TableCost}{\mathsf{Cost}}
\definecolor{shieldgrey}{RGB}{92,98,105}
\definecolor{shieldgreylight}{RGB}{247,248,249}

\newcommand{\shieldbadge}{%
  \tikz[baseline=-0.50ex, x=0.58ex, y=0.58ex]{%
    \path[fill=shieldgrey]
      (0,1.18) -- (0.92,0.78) -- (0.72,-0.10)
      .. controls (0.56,-0.74) and (0.18,-1.10) .. (0,-1.28)
      .. controls (-0.18,-1.10) and (-0.56,-0.74) .. (-0.72,-0.10)
      -- (-0.92,0.78) -- cycle;
  }%
}
\newcommand{\ShieldIcon}{\mathord{\raisebox{-0.08ex}{\mbox{\shieldbadge}}}}

\newcommand{\ConfigShieldMask}[2]{\mathsf{M}_{\ShieldIcon}^{#1,#2}}
\newcommand{\InitialCommShieldMask}[1]{\mathsf{M}_{\ShieldIcon,\mathsf c}^{0,#1}}
\newcommand{\ConfigCommShieldMask}[2]{\mathsf{M}_{\ShieldIcon,\mathsf c}^{#1,#2}}
\newcommand{\CommRect}{\mathcal{R}_{\mathsf c}}

\renewcommand{\iff}{\ensuremath{\leftrightarrow}}

\newcommand\env[1]{\textsc{#1}}
\newcommand\algo[1]{\texttt{#1}}
\newcommand{\MinBudgetMAPPO}[1][\algo{\space}]{\algo{$\MinCommBudget$-min}#1\algo{MAPPO}}

\usepackage{thmtools,thm-restate}
\newlength{\logicsemanticsrhswidth}
\newlength{\logicsemanticstextinset}
\newcommand{\logicsemanticsrhswidthspec}{0.62\linewidth}
\newcommand{\logicsemanticssetrhswidth}[1]{%
    \renewcommand{\logicsemanticsrhswidthspec}{#1}%
}

\newcolumntype{Y}[1]{>{\raggedright\arraybackslash}p{#1}}

\newcommand{\logicsemanticssetboxstyle}[1]{%
    \tcbset{logicsemantics/.style={#1}}%
}

\logicsemanticssetboxstyle{%
    enhanced,
    breakable,
    colframe=black!75!white,
    colback=black!4!white,
    arc=0mm,
    boxrule=0.95pt,
    left=0mm,
    right=0mm,
    top=0.8mm,
    bottom=0.8mm,
    boxsep=0pt
}

\newcommand{\logicsemanticsintrofont}{%
    \footnotesize\sffamily\bfseries
}

\newcommand{\logicsemanticssectionfont}{%
    \footnotesize\sffamily\bfseries
}

\newcommand{\logicsemanticsbodyfont}{%
    \scriptsize
}

\newcommand{\logicsemanticsfullrow}[1]{%
    \multicolumn{3}{@{}Y{\dimexpr\linewidth-2\logicsemanticstextinset\relax}@{}}{%
        \setlength{\leftskip}{\logicsemanticstextinset}%
        \rule{0pt}{2.45ex}#1%
    }\\[-0.15ex]%
}

\providecommand{\logicsemanticsintro}{%
    For any valuation $\nu$, history $h$, path $\pi$, position $i \geq 1$, and formulae of the logic under study:%
}

\newenvironment{logicsemantics}[1][\logicsemanticsintro]{%
    \par\medskip
    \noindent
    \begin{tcolorbox}[logicsemantics]
    \logicsemanticsbodyfont
    \setlength{\logicsemanticsrhswidth}{\logicsemanticsrhswidthspec}%
    \setlength{\tabcolsep}{0pt}%
    \renewcommand{\arraystretch}{0.96}%
    \begin{tabular*}{\linewidth}{@{\hspace*{\logicsemanticstextinset}}@{\extracolsep{\fill}}l c Y{\logicsemanticsrhswidth}@{}}%
    \logicsemanticsfullrow{\logicsemanticsintrofont #1}%
    \noalign{\vskip 0.55ex}%
}{%
    \end{tabular*}%
    \end{tcolorbox}%
    \par\medskip
}

\newcommand{\logicsemanticsdivider}{%
    \noalign{\hrule height 0.4pt}%
}

\newcommand{\logicsemanticssection}[1]{%
    \logicsemanticsdivider
    \logicsemanticsfullrow{\logicsemanticssectionfont #1}%
    \logicsemanticsdivider
    \noalign{\vskip 0.7ex}%
}

\newcommand{\logicsemanticsrule}[3]{%
    #1 & #2 & #3\\%
}

\newcommand{\logicsemanticsruleblock}[3]{%
    #1 & #2 & \begin{tabular}[t]{@{}l@{}}#3\end{tabular}\\%
}

\makeatletter
\DeclareRobustCommand{\RestatedTitleSuffix}{%
  \ifthmt@thisistheone\else\space(restated)\fi
}
\makeatother

\usepackage[scale=0.9]{sourcecodepro}
\DeclareTextCommandDefault{\copyright}{\textcopyright}

\setcopyright{none}

\title{Contract-enabled Communication for Safe Multi-Agent Reinforcement Learning}

\author{Omar Adalat}
\affiliation{
  \institution{Imperial College London}
  \city{London}
  \country{United Kingdom}}
\email{o.adalat24@imperial.ac.uk}

\author{Edwin Hamel-De le Court}
\affiliation{
  \institution{University of Manchester}
  \city{Manchester}
  \country{United Kingdom}}
\email{edwin.hamel-delecourt@manchester.ac.uk}

\author{Francesco Belardinelli}
\affiliation{
  \institution{Imperial College London}
  \city{London}
  \country{United Kingdom}}
\email{francesco.belardinelli@imperial.ac.uk}

\begin{abstract}
We study safe learning in cooperative decentralised partially observable Markov decision processes (Dec-POMDPs) with a shared infinite-horizon safety objective and a strict team communication budget. We introduce \emph{communication-aware contract shielding}, in which a decentralised two-phase shield first masks independently selected broadcasts, so every joint combination satisfies the budget constraint and preserves a safe continuation, then masks physical actions using an episode-selected assume-guarantee contract. Each agent's masks read only a finite summary of its local history, and we characterise when a finite shield preserves optimal safe return. To quantify communication, we compute worst-case token usage for a shield and policies whose choice supports depend on its finite memory, and the least such usage among safe deterministic policies using that memory. Our experiments cover 18 algorithmic variants on 7 communication-sensitive environments with up to 10 agents.
\end{abstract}


\newif\ifshowappendix
\showappendixtrue

\begin{document}

\maketitle
\pagestyle{empty}
\thispagestyle{empty}

\section{Introduction} \label{sec:introduction}
Cooperative multi-agent systems (MAS) in real-world scenarios often operate under partial observability and decentralisation with no agent observing the full state of the system. Yet in safety-critical learning tasks, the admissibility of an agent's action may depend on what other agents know and the behaviours to which they commit. Examples include multi-robot exploration and mapping, disaster-response operations, and the coordination of autonomous vehicles around shared resources~\citep{matignon2012coordinated,lee2021multi,mariani2021coordination}. Communication can refine local knowledge, establish shared commitments, and thereby enable safe coordinated behaviour. However, treating communication as free conceals the trade-off between the value and cost of information exchange in bandwidth-limited systems~\cite{canesse2026decoupling,roth2006communicate}. We therefore study safe learning for communicative decentralised partially observable MDPs (Dec-POMDPs)~\cite{pynadath2002communicative,dewes2025contract}, in which a team of cooperative agents exchange information and agree on contracts while \emph{local history-dependent shields} provably enforce infinite-horizon safety property compliance as well as adherence to a strict shared communication budget, enforced through state-wise action masks.

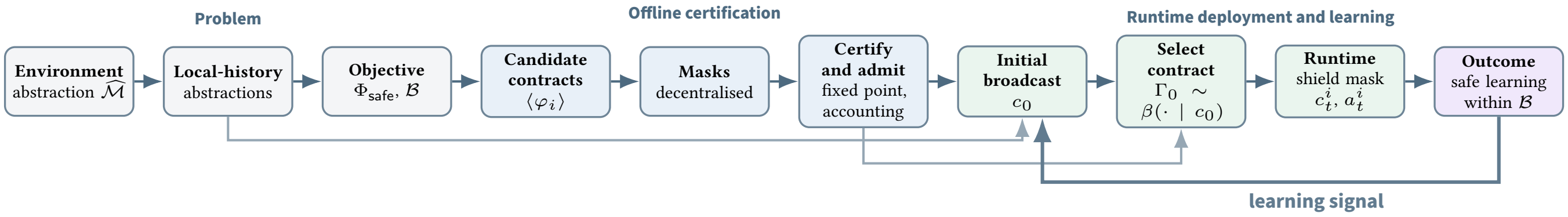
\begin{figure*}[t]
  \centering
  \definecolor{overviewink}{HTML}{35566F}
\definecolor{overviewblue}{HTML}{E8F0F8}
\definecolor{overviewgreen}{HTML}{EAF5EE}
\definecolor{overviewpurple}{HTML}{F0E8FB}
\definecolor{overviewgrey}{HTML}{F4F5F7}
\IfFileExists{T1SourceSansThree-TLF.fd}{\def\overviewsans{SourceSansThree-TLF}}{\def\overviewsans{SourceSansPro-TLF}}%
\begin{adjustbox}{max width=\linewidth}
\begin{tikzpicture}[
  >=Latex,
  line width=0.65pt,
  node distance=0.34cm,
  box/.style={
    draw=overviewink!72,
    rounded corners=1.2mm,
    fill=white,
    minimum height=0.82cm,
    text width=1.38cm,
    align=center,
    font=\scriptsize,
    inner sep=2.2pt
  },
  prob/.style={box, fill=overviewgrey},
  cert/.style={box, fill=overviewblue},
  run/.style={box, fill=overviewgreen},
  obj/.style={box, fill=overviewpurple},
  stage/.style={
    font=\scriptsize\fontfamily{\overviewsans}\bfseries\selectfont,
    text=overviewink!88
  },
  signal/.style={
    font=\footnotesize\fontfamily{\overviewsans}\bfseries\selectfont,
    text=overviewink!78
  },
  arrow/.style={->, thick, draw=overviewink!88},
  faint/.style={->, thick, draw=overviewink!52},
  learningarrow/.style={->, very thick, draw=overviewink!78}
]
  \node[prob] (model) {\textbf{Environment}\\abstraction $\Abs$};
  \node[prob, right=of model] (hist) {\textbf{Local-history}\\abstractions};
  \node[prob, right=of hist] (spec) {\textbf{Objective}\\$\SafeSpec$, $\CommBudget$};
  \node[cert, right=of spec] (contracts) {\textbf{Candidate contracts}\\$\langle\varphi_i\rangle$};
  \node[cert, right=of contracts] (configs) {\textbf{Masks}\\decentralised};
  \node[cert, right=of configs] (fixed) {\textbf{Certify and admit}\\fixed point, accounting};
  \node[run, right=of fixed] (comm) {\textbf{Initial broadcast}\\$c_0$};
  \node[run, right=of comm] (select) {\textbf{Select contract}\\$\Gamma_0\sim\beta(\cdot\mid c_0)$};
  \node[run, right=of select] (mask) {\textbf{Runtime}\\shield mask $c_t^i$, $a_t^i$};
  \node[obj, right=of mask] (safe) {\textbf{Outcome}\\safe learning within $\CommBudget$};

  \node[stage] at ($(model.north)!0.5!(spec.north)+(0,0.33)$) {Problem};
  \node[stage] at ($(contracts.north)!0.5!(fixed.north)+(0,0.33)$) {Offline certification};
  \node[stage] at ($(comm.north)!0.5!(safe.north)+(0,0.33)$) {Runtime deployment and learning};

  \draw[arrow] (model) -- (hist);
  \draw[arrow] (hist) -- (spec);
  \draw[arrow] (spec) -- (contracts);
  \draw[arrow] (contracts) -- (configs);
  \draw[arrow] (configs) -- (fixed);
  \draw[arrow] (fixed) -- (comm);
  \draw[arrow] (comm) -- (select);
  \draw[arrow] (select) -- (mask);
  \draw[arrow] (mask) -- (safe);

  \draw[faint] (hist.south) -- ++(0,-0.28) -| (comm.south);
  \draw[faint] (fixed.south) -- ++(0,-0.42) -| (select.south);
  \draw[learningarrow] (safe.south) -- ++(0,-0.78) -| node[pos=0.20, below, signal] {learning signal} ([xshift=0.24cm]comm.south);
\end{tikzpicture}
\end{adjustbox}%
%
  \caption{High-level learning pipeline using decentralised masks from a contract library certified on a finite qualitative environment abstraction $\Abs$. $\CommBudget$ denotes the team communication budget.}
  \label{fig:conceptual_overview}
\end{figure*}

Figure~\ref{fig:conceptual_overview} is a high-level flowchart of our approach. A \emph{candidate contract} (a tuple of automatically generated temporal obligations for each agent) enters a certified \emph{library} of contracts only if its \emph{decentralised shields} are certified to realise its commitments together with global safety. The shields use two phases, separating communication broadcasts from physical actions. Before communication, each shield admits local broadcasts whose Cartesian product respects the remaining team budget and preserves a safe continuation. The initial public broadcast selects a contract from the library, fixed for the episode, which determines that episode's precomputed decentralised masks. Learning is otherwise free to optimise return within the communication and action masks, so communication remains an emergent protocol learning problem~\cite{foerster2016learning}. Each agent's shield uses finite local memory, while learners may use their full local histories. Certification uses a finite \emph{qualitative environment abstraction}~\cite{alshiekh2018safe} that conservatively represents possible transitions and observations without requiring rewards or numerical probabilities. The same model supports \emph{worst-case communication accounting} and synthesis of a safe baseline with the least communication representable by the shield's memory.

\begin{example}[Bridge Capacity]
\label{example:bridge_capacity}
  Consider two agents approaching a bridge of capacity $3$. Each privately observes only its own fixed load $w_i\in\{1,2\}$, but not its teammate's. Simultaneous entry is safe unless both agents are heavy ($w_1=w_2=2$), so whether $\mathsf{enter}$ is admissible can depend on information held by the other agent. However, a decentralised shield exposes one local action mask per agent, and the resulting joint interface is their Cartesian product. If both local masks contain $\mathsf{enter}$ while the heavy--heavy case remains possible based on the agents' local information, that product necessarily admits the unsafe joint choice $(\mathsf{enter},\mathsf{enter})$. The shield must therefore be conservative unless communication rules out that case or leverages a coordination convention that is known a priori.
\end{example}

Example~\ref{example:bridge_capacity} considers our \env{Bridge Capacity} environment to illustrate how messages both refine local information and establish commitments on which decentralised shields may safely rely. 

\paragraph*{Contributions.}
We (i) extend contract shielding~\cite{adalat2026contract} to communicative Dec-POMDPs through finite local-history abstractions; (ii) introduce a two-phase shield certificate for infinite-horizon global safety, selected local obligations, and a strict shared budget, and characterise when certified shields preserve optimality; (iii) compute worst-case and minimum representable communication; and (iv) evaluate 18 algorithmic variants on 7 communication-sensitive benchmarks, scaling up to 10 agents.

For reasons of space, all proofs appear in the Appendix.

\section{Related Work} \label{sec:related_work}

\emph{Decentralised and Partially Observable Shielding.} Shielding enforces safety by masking unsafe actions before selection or replacing proposed actions at runtime~\cite{bloem2015shield,alshiekh2018safe}. Multi-agent variants include centralised and factorised shields~\cite{elsayed2021safe}, and dynamic shields that split and merge for agents with spatial constraints~\cite{xiao2023model}. Belief-support shielding extends to POMDPs, masking actions by the states consistent with past observations~\cite{junges2021enforcing,carr2023shielding}, with compositional variants for scalability~\cite{carr2025compositional}. Likewise, we assume only possible transitions and observations, but a decentralised mask must also be safe under every teammate observation that its own information cannot rule out. Safe policies have also been computed for factored partially observable stochastic games~\cite{carr2021safe}, and central shields can be decomposed under shared safety observations or, more generally, into history-dependent local masks~\cite{melcer2022shield,melcer2024decomposition}. However, such masks must be uniform across locally indistinguishable histories, which can restrict safe coordination and reduce achievable return. Contracts and informative communication allow agents to recover high-reward safe coordination behaviour.

\par\addvspace{0.4\baselineskip}
\emph{Assume-Guarantee Reasoning and Contract Shielding.} Automata learning can infer minimal environmental assumptions for compositional verification~\cite{cobleigh2003learning}. In safe MARL, \citet{brorholt2024compositional} derive local shields through acyclic assume-guarantee reasoning. \citet{adalat2026contract} certify tuples of local temporal obligations that imply a global safety objective, dropping the cascaded learner assumption and manual property synthesis required by~\citet{brorholt2024compositional}. We extend this contract view to finite local-history abstractions and explicitly controlled communication: broadcasts refine local information and select an episode-fixed contract, whose certified commitments constrain teammates' future choices.

\par\addvspace{0.4\baselineskip}
\emph{Communication in MARL.} RIAL~\cite{foerster2016learning} jointly learns message and task policies. Intention Sharing~\cite{kim2020communication} communicates imagined plans to coordinate, while our contracts provide certified coordination commitments. Communication-efficient MARL learns when to transmit or schedules messages under bandwidth constraints~\cite{singh2019learning,kim2019schednet}, and NDQ~\cite{wang2019learning} learns compact messages through information-theoretic regularisation. \citet{farooq2026formal} verify decision-tree abstractions of learned communication against PCTL specifications, with empirical validation on neural policies. \citet{soudijani2025synthesis} synthesise action and communication policies for probabilistic reach-avoid objectives with limits on communicating agents. Our two-phase shields guarantee infinite-horizon safety and a strict cumulative team budget throughout learning and deployment.

\section{Preliminaries}

\paragraph*{Multi-Agent RL and Dec-POMDPs.} \label{sec:sg}
We model cooperative multi-agent RL under partial observability as an $n$-agent \emph{decentralised partially observable Markov decision process} (Dec-POMDP)~\cite{bernstein2002complexity} supporting communication. Formally,
$
\Model\defeq
(\StateSpace,\rho_0,
\{\ActionSpace^i,\ObsSpace^i,\CommSpace^i\}_{i\in\Ag},
\Trans,\ObsKernel,\Reward,\gamma,\MessageLength)
$,
where $\Ag\defeq\{0,\dots,n-1\}$ is the \emph{agent set}.

The finite \emph{global state space} $\StateSpace$ describes the environment, with initial distribution $\rho_0\in\Dist(\StateSpace)$, where $\Dist(X)$ denotes the set of probability distributions on $X$. Each agent~$i$ has finite physical-action, private-observation, and communication-symbol spaces $\ActionSpace^i$, $\ObsSpace^i$, and $\CommSpace^i$, respectively, with $\NoMsg\in\CommSpace^i$ denoting silence. Their joint spaces are $\ActionSpace\defeq\prod_i\ActionSpace^i$, $\ObsSpace\defeq\prod_i\ObsSpace^i$, and $\CommSpace\defeq\prod_i\CommSpace^i$.

At time $t$, the environment occupies state $s_t$ and samples a joint observation $o_t\sim\ObsKernel(s_t)$ through the observation kernel $\ObsKernel:\StateSpace\to\Dist(\ObsSpace)$. Agent~$i$ receives only $o_t^i\in\ObsSpace^i$, where different global states may correspond to the same local observation. Throughout, $\ObsSpace^i$ contains only private environment observations; public broadcasts are recorded separately in each agent's local history.

The transition kernel $\Trans: \, \StateSpace \, \times \, \CommSpace \, \times \, \ActionSpace \, \to \, \Dist(\StateSpace)$ gives the next-state distribution after a joint broadcast and action, including message-dependent updates. The reward function $\Reward:\StateSpace\times\CommSpace\times\ActionSpace\times\StateSpace\to\mathbb R$ gives the shared team reward for a transition, and $\gamma\in[0,1)$ is the discount factor. The tuple $\MessageLength=(\MessageLength^i)_{i\in\Ag}$ assigns integer message sizes, where $\MessageLength^i:\CommSpace^i\to\mathbb Z_{\geq0}$, $\MessageLength^i(\NoMsg)=0$, and $\MessageLength^i(m)\geq1$ otherwise.

\begin{assumption}[Communication Operation]\label{as:communication}
Communication is synchronous, reliable, and optional. At each step $t$, agents first complete a simultaneous round yielding a public joint broadcast $c_t=(c_t^i)_{i\in\Ag}$, in which any agent may stay silent ($\NoMsg$), and then each selects a physical action.
\end{assumption}
Each timestep thus has two phases, $s_t \rightarrow o_t \rightarrow c_t \rightarrow a_t \rightarrow s_{t+1}$~\cite{das2019tarmac,roth2007execution,goldman2004decentralized}. Notice that this \emph{subsumes} the simultaneous one-phase cycle $s_t \rightarrow o_t \rightarrow (c_t,a_t) \rightarrow s_{t+1}$, recovered by restricting each physical action to pre-communication information and the agent's own message.

Agent~$i$'s pre-communication history records its private observations, past actions, and public broadcasts: $\mathsf{h}_0^{i,-}=(o_0^i)$ and $\mathsf{h}_t^{i,-}=(o_0^i,c_0,a_0^i,\ldots,c_{t-1},a_{t-1}^i,o_t^i)$ for $t>0$. Its post-communication history appends the current broadcast, $\mathsf{h}_t^{i,+}\defeq(\mathsf{h}_t^{i,-},c_t)$. Write $\mathsf{h}_t^\pm\defeq(\mathsf{h}_t^{i,\pm})_{i\in\Ag}$ for the joint histories.

\begin{definition}[Communicative Policy]\label{def:communicative_policy}
A communicative policy $\pi^i=(\kappa^i,\mu^i)$ combines a stochastic message policy $\kappa^i$ and physical-action policy $\mu^i$:
$$
\kappa^i(\cdot\mid\mathsf{h}_t^{i,-})\in\Dist(\CommSpace^i)
\qquad\text{and}\qquad
\mu^i(\cdot\mid \mathsf{h}_t^{i,+})\in\Dist(\ActionSpace^i).
$$
\end{definition}
Definition~\ref{def:communicative_policy} allows decisions to depend on local histories, since Markovian (memoryless) policies are generally insufficient for safe and optimal behaviour. A joint policy $\pi=(\pi^i)_{i\in\Ag}$ induces the product kernels $\kappa(c_t\mid\mathsf{h}_t^-)\defeq\prod_{i}\kappa^i(c_t^i\mid\mathsf{h}_t^{i,-})$ and $\mu(a_t\mid \mathsf{h}_t^+)\defeq\prod_{i}\mu^i(a_t^i\mid \mathsf{h}_t^{i,+})$.

\begin{definition}[Paths]\label{def:paths}
An \emph{infinite path} is a sequence $s_0o_0c_0a_0s_1o_1c_1a_1\cdots$ with $s_0\in\Supp(\rho_0)$ and, for all $t\geq0$, $o_t\in\Supp(\ObsKernel(s_t))$, $c_t\in\CommSpace$, $a_t\in\ActionSpace$, and $s_{t+1}\in\Supp(\Trans(s_t,c_t,a_t))$, where $\Supp(\nu)\defeq\{x\mid\nu(x)>0\}$ denotes the support of $\nu$. Write $\IPaths(\rho_0)$ for their set. A \emph{finite prefix} is a finite initial segment of such a path and may end after any component.
\end{definition}
Definition~\ref{def:paths} extends MDP paths~\cite[Def.~10.90]{baier2008principles} with private observations and both decision phases, describing model-feasible behaviour before any policy is fixed.

\begin{definition}[Phase Prefixes]\label{def:phase_prefixes}
The finite prefixes of paths in $\IPaths(\rho_0)$ of the forms $\xi_t^-=s_0o_0c_0a_0\cdots s_to_t$ and $\xi_t^+=\xi_t^-c_t$, ending immediately before and after communication, are the \emph{pre-} and \emph{post-communication prefixes}, respectively. Write $\Xi^-$ and $\Xi^+$ for their sets and $\Xi_0^-\subseteq\Xi^-$ for the initial prefixes $s_0o_0$. The projections $\mathsf{loc}_i(\xi_t^-)=\mathsf{h}_t^{i,-}$ and $\mathsf{loc}_i(\xi_t^+)=\mathsf{h}_t^{i,+}$ give agent~$i$'s local histories.
\end{definition}
Definition~\ref{def:phase_prefixes} identifies the two decision points: agents choose broadcasts at prefixes in $\Xi^-$ and physical actions at prefixes in $\Xi^+$.

For a joint policy $\pi$, an infinite path $\zeta\in\IPaths(\rho_0)$ is \emph{$\pi$-consistent} if $c_t^i\in\Supp(\kappa^i(\cdot\mid\mathsf{h}_t^{i,-}))$ and $a_t^i\in\Supp(\mu^i(\cdot\mid\mathsf{h}_t^{i,+}))$ for every $t\geq0$ and $i\in\Ag$. We write $\IPaths^\pi(\rho_0)\subseteq\IPaths(\rho_0)$ for the set of such paths. A finite prefix is $\pi$-consistent when the same conditions hold for every realised choice. By Lemma~\ref{lem:prefix_extension}, every $\pi$-consistent finite prefix extends to a path in $\IPaths^\pi(\rho_0)$.

At each time $t$, agents sample $c_t\sim\kappa(\cdot\mid\mathsf{h}_t^-)$ and then $a_t\sim\mu(\cdot\mid \mathsf{h}_t^+)$. The environment then samples $s_{t+1}\sim\Trans(s_t,c_t,a_t)$. Together with $\rho_0,\ObsKernel,$ and $\Trans$, these kernels induce the measure $\Pr_{\rho_0}^\pi$ over infinite paths and expectation $\mathbb{E}_{\rho_0}^\pi$. In the cooperative setting, policies are evaluated by the expected discounted {\em team return}
$$
J_{\rho_0}(\pi)\defeq\mathbb{E}_{\rho_0}^\pi\!\left[
\sum_{t=0}^{\infty}\gamma^t\Reward(s_t,c_t,a_t,s_{t+1})
\right].
$$
Communication is constrained by a strict \emph{shared} budget of $\CommBudget\in\mathbb Z_{\geq0}$ tokens. For a joint message $c\in\CommSpace$, write $\TokenCost(c)\defeq\sum_{i\in\Ag}\MessageLength^i(c^i)$ for its token cost.

\begin{definition}[Worst-Case Communication Usage]
\label{def:communication_usage}
The worst-case cumulative communication usage of a policy $\pi$ is $\WorstCaseUsage_{\rho_0}(\pi)\defeq\sup_{\zeta\in\IPaths^\pi(\rho_0),\,t\geq0}\sum_{r=0}^{t}\TokenCost(c_r)$.
\end{definition}
By Definition~\ref{def:communication_usage}, $\WorstCaseUsage_{\rho_0}(\pi)\leq\CommBudget$ means that the common pool of $\CommBudget$ tokens is never exceeded along any $\pi$-consistent path.

\paragraph{Safe LTL (\SafeLTL)}
We express the desired global behaviour as a trace property in the safety fragment of \emph{Linear Temporal Logic}, denoted \SafeLTL. We extend the Dec-POMDP $\Model$ with a {\em finite global alphabet} $\Ap$ of Boolean atoms describing safety-relevant facts and the {\em labelling function}
$
\Label:\StateSpace\times\CommSpace\to 2^{\Ap}
$
assigning to each post-communication decision point the set of atoms true therein, where $2^X$ denotes the power set of $X$. Labels may describe both states and broadcasts simultaneously. Atoms describing the physical transition at step $t$ are evaluated in $\Label(s_{t+1},c_{t+1})$, using the relevant event recorded in $s_{t+1}$.
\noindent\emph{Syntax of \SafeLTL.} The syntax of the safety fragment \SafeLTL is generated by the following grammar:
\[
\phi ::= \true \mid \false \mid p \mid \neg p \mid \phi \wedge \phi \mid \phi \vee \phi \mid \Next \phi \mid \phi \WeakUntil \phi,
\]
where $p \in \Ap$, and $\true,\false$ denote the Boolean constants.

We read $\Next$ as {\em next} and $\WeakUntil$ as {\em weak until}: $\phi\WeakUntil\psi$ requires $\phi$ until $\psi$, or $\phi$ forever if $\psi$ never occurs. This fragment captures invariance-style properties for which ``nothing bad ever happens''~\cite{chang1992characterization}. We write $\Always \phi \defeq \phi \WeakUntil \false$, and use propositional abbreviations whose negation-normal expansion lies in the grammar, forbidding arbitrary negation in the grammar to strictly restrict to the safety fragment.

\noindent\emph{Semantics of \SafeLTL.} Let $\ITrace(\Ap)\defeq(2^{\Ap})^\omega$ be the infinite label sequences. We write $(\tau,k)\models\phi$ for satisfaction at position $k$ and $\tau\models\phi$ at position $0$ (Appendix~\ref{appsec:trace_semantics}). A path $\zeta\in\IPaths(\rho_0)$ induces the trace $\Trace_{\Label}(\zeta)\defeq\Label(s_0,c_0)\Label(s_1,c_1)\cdots$. We require \emph{support safety}, meaning safety along every path whose choices and outcomes have positive probability at each step: $\Model,\pi\models\phi$ iff $\Trace_{\Label}(\zeta)\models\phi$ for every $\zeta\in\IPaths^\pi(\rho_0)$.
\begin{definition}[Deterministic Safety Automaton]\label{def:safety_automaton}
A {\em deterministic safety automaton} for $\SafeSpec\in\SafeLTL(\Ap)$ is a tuple
$
\mathsf{A}_{\SafeSpec}
\defeq
(Q,q_0,\Sigma,\delta,Q_{\mathrm{bad}}),
$
with finite state set $Q$, initial state $q_0$, label alphabet $\Sigma\defeq 2^{\Ap}$, total transition function $\delta:Q\times\Sigma\to Q$, and absorbing rejecting set $Q_{\mathrm{bad}}\subseteq Q$. A trace is accepted iff its run avoids $Q_{\mathrm{bad}}$. The automaton rejects exactly the \emph{bad prefixes}: finite label sequences with no infinite continuation satisfying $\SafeSpec$.
\end{definition}
The automaton in Definition~\ref{def:safety_automaton} monitors whether a safe continuation of the label prefix remains possible. It is in state $q_t$ at $\xi_t^-$, and reading the current label gives $q_{t+1}\defeq\delta(q_t,\Label(s_t,c_t))$ at $\xi_t^+$. Since labels depend on the global state, an agent generally cannot determine $q_t$ from its local history. A formula $\phi\in\SafeLTL$ of length $m$ admits such an automaton with at most $2^{2^{O(m)}}$ states~\cite{kupferman2001model}. In practice, safety formulae are rarely deeply nested, so automata are built in a matter of milliseconds.

\paragraph{Environment Abstraction and Local Memory.}
Each agent's shield uses a finite abstraction of its local history. Certification and communication accounting use a separate finite qualitative environment abstraction~\cite{alshiekh2018safe,carr2023shielding}. Both read private observations through fixed \emph{observation abstractions} $\ObsAbs_i:\ObsSpace^i\to\AbsObsSpace^i$ into finite sets, with joint map $\ObsAbs(o)\defeq(\ObsAbs_i(o^i))_{i\in\Ag}$ into $\AbsObsSpace\defeq\prod_i\AbsObsSpace^i$.
\begin{definition}[Local-History Abstractions]
\label{def:local_history_abstractions}
A \emph{local-history abstraction} for agent~$i$ consists of finite memory sets $Z_i^-,Z_i^+$ and computable \emph{initialisation}, \emph{broadcast}, and \emph{action--observation updates} $\iota_i:\AbsObsSpace^i\to Z_i^-$, $\CommUpdate_i:Z_i^-\times\CommSpace\to Z_i^+$, and $\ObsUpdate_i:Z_i^+\times\ActionSpace^i\times\AbsObsSpace^i\to Z_i^-$. These assign local histories their pre- and post-communication \emph{information states} $\alpha_i^-(\mathsf{h}_t^{i,-})\in Z_i^-$ and $\alpha_i^+(\mathsf{h}_t^{i,+})\in Z_i^+$ by
$$
\begin{aligned}
\alpha_i^-(\mathsf{h}_0^{i,-})&\defeq\iota_i(\ObsAbs_i(o_0^i)),\\
\alpha_i^+(\mathsf{h}_t^{i,+})&\defeq\CommUpdate_i(\alpha_i^-(\mathsf{h}_t^{i,-}),c_t),\\
\alpha_i^-(\mathsf{h}_{t+1}^{i,-})&\defeq\ObsUpdate_i(\alpha_i^+(\mathsf{h}_t^{i,+}),a_t^i,\ObsAbs_i(o_{t+1}^i)).
\end{aligned}
$$
We collect the abstraction maps as $\boldsymbol\alpha\defeq(\alpha_i^-,\alpha_i^+)_{i\in\Ag}$.
\end{definition}
Definition~\ref{def:local_history_abstractions} gives the shield finite memory, while safety and optimality preservation allow the learner to use its full local history. Prefixes $\xi,\eta$ in the same phase are \emph{history-indistinguishable} to agent~$i$ when $\mathsf{loc}_i(\xi)=\mathsf{loc}_i(\eta)$. Notice finite memory may also merge distinct local histories.

\begin{definition}[Qualitative Environment Abstraction]
\label{def:environment_abstraction}
A \emph{qualitative environment abstraction} of $\Model$ is a finite nondeterministic model $\Abs$ using the same messages, actions, and token costs. It has abstract states $\AbsStateSpace$, possible initial states $\AbsStateSpace_0\subseteq\AbsStateSpace$, nonempty sets $\AbsObsKernel(\widehat s)\subseteq\AbsObsSpace$ of possible joint abstract observations and $\AbsTrans(\widehat s,c,a)\subseteq\AbsStateSpace$ of successors after broadcast $c$ and action $a$, and labels $\AbsLabel(\widehat s,c)\subseteq\Ap$ giving the true atoms. Its \emph{state abstraction map} $h:\StateSpace\to\AbsStateSpace$ satisfies, for all $s\in\StateSpace$, $c\in\CommSpace$, and $a\in\ActionSpace$,
$$
\begin{gathered}
h(\Supp(\rho_0))\subseteq\AbsStateSpace_0,\quad
\ObsAbs(\Supp(\ObsKernel(s)))\subseteq\AbsObsKernel(h(s)),\\
h(\Supp(\Trans(s,c,a)))\subseteq\AbsTrans(h(s),c,a),\quad
\Label(s,c)=\AbsLabel(h(s),c).
\end{gathered}
$$
It is \emph{exact} if the three inclusions are equalities.
\end{definition}
Definition~\ref{def:environment_abstraction} covers every concrete outcome and requires $s$ and $h(s)$ to satisfy exactly the same atomic propositions under every joint broadcast $c$. Extra abstract outcomes make certification and accounting conservative. 
Notably, the abstraction contains no rewards or numerical probabilities, so exactness concerns supported behaviour, not expected return. The identity state map is permitted, so reducing the state space is optional.

As information states read observations only through $\ObsAbs$, applying the updates of Definition~\ref{def:local_history_abstractions} directly to abstract observations tracks the same information states on paths of $\Abs$, defined as in Definition~\ref{def:paths} using the abstract initial-state, observation, and successor sets, including at abstract observations outside $\ObsAbs_i(\ObsSpace^i)$. Safety $\Abs,\pi\models\SafeSpec$ and usage $\WorstCaseUsage_{\Abs}(\pi)$ are defined on these paths as on $\Model$.

\paragraph{Problem Statement.} \label{sec:problem_statement}
Given a communicative Dec-POMDP $\Model$, a shared global safety specification $\SafeSpec\in\SafeLTL(\Ap)$, and a communication budget $\CommBudget\in\mathbb Z_{\geq0}$, we seek to maximise expected team return subject to safety and the communication budget:
$$
\begin{aligned}
V_{\CommBudget}^\star&\defeq\sup_{\pi}J_{\rho_0}(\pi)\\
\text{subject to}\quad&\Model,\pi\models\SafeSpec,\quad
\WorstCaseUsage_{\rho_0}(\pi)\leq\CommBudget.
\end{aligned}
$$
Here $\pi$ ranges over decentralised joint policies, and both constraints must hold on every $\pi$-consistent execution. Write $\SafePolicies\defeq\{\pi\mid\Model,\pi\models\SafeSpec\}$ for the safe policies and $\SafePolicies(\CommBudget)\defeq\{\pi\in\SafePolicies\mid\WorstCaseUsage_{\rho_0}(\pi)\leq\CommBudget\}$ for those within budget, with $\sup\emptyset=-\infty$.

\section{Contract Shielding}\label{sec:contract_shielding}
Each shield computes masks from its local-history abstraction, with the same updates applied along paths of the environment abstraction during certification.

\subsection{Assume-Guarantee Contracts}\label{subsec:assume_guarantee_contracts}
A joint mask (Definition~\ref{def:local_rectangle}) is the Cartesian product of local masks and admits every combination of independently chosen local actions or messages. For example, if the only safe joint actions are $(\mathsf{L},\mathsf{R})$ and $(\mathsf{R},\mathsf{L})$, the safe joint masks $\{\mathsf{L}\}\times\{\mathsf{R}\}$ and $\{\mathsf{R}\}\times\{\mathsf{L}\}$ represent opposite coordination choices, and their enlargement $\{\mathsf{L},\mathsf{R}\}\times\{\mathsf{L},\mathsf{R}\}$ also admits the unsafe $(\mathsf{L},\mathsf{L})$ and $(\mathsf{R},\mathsf{R})$. Projecting the safe joint actions onto each agent therefore need not give safe local masks; their entire Cartesian product must be certified.

\begin{definition}[Communication and Action Masks]
\label{def:local_rectangle}
For each agent $i\in\Ag$, let $\emptyset\neq\CommRect^i\subseteq\CommSpace^i$ and $\emptyset\neq\ActionRect_{\mathsf a}^i\subseteq\ActionSpace^i$ be \emph{local communication masks} and \emph{local action masks}, respectively. The corresponding \emph{joint communication mask} and \emph{joint action mask} are
$$
\CommRect\defeq\prod_{i\in\Ag}\CommRect^i\subseteq\CommSpace,\qquad
\ActionRect_{\mathsf a}\defeq\prod_{i\in\Ag}\ActionRect_{\mathsf a}^i\subseteq\ActionSpace.
$$
\end{definition}
In Definition~\ref{def:local_rectangle}, each agent selects a message or action from its local mask, and the joint mask permits every combination of these local choices.

Broadcasts dually can reveal state information and establish commitments. For each agent $i$, fix a local alphabet $\Ap_i\subseteq\Ap$ of facts that its obligations may mention. A local alphabet may contain atoms whose truth cannot be determined from the agent's local history. The agents' local masks must jointly enforce the obligations under partial observability.
\begin{definition}[Contract]\label{def:contract}
A \emph{local obligation} of agent~$i$ is a formula $\varphi_i\in\SafeLTL(\Ap_i)$. A \emph{contract} is a tuple $\Contract\defeq\langle\varphi_i\rangle_{i\in\Ag}$ of local obligations, one for each agent.
\end{definition}
A contract (Definition~\ref{def:contract}) specifies candidate commitments. Local obligations may use atoms absent from the global specification, allowing agents to enforce global safety indirectly through their jointly certified commitments. We automatically generate contracts from bounded-depth obligations over the local alphabets $(\Ap_i)_i$.

Following \citet{adalat2026contract}, $\llbracket\Contract\rrbracket$ denotes the global traces whose projection onto each $\Ap_i$ satisfies $\varphi_i$ (Appendix~\ref{appsec:contract_trace_semantics}). Unlike classical assume--guarantee reasoning, assumptions are not separate premises: each agent may assume its teammates' obligations because certification establishes all of them simultaneously.

A \emph{contract library} is a finite nonempty family of contracts $\Contract_j=\langle\varphi_i^j\rangle_{i\in\Ag}$, $j\in\ContractLibrary$, each equipped with local communication and action masks.

\subsection{Contract Selection}
\label{subsec:initial_contract_selection}
Definition~\ref{def:contract_selection_rule} allows deterministic or random selection of a contract based on the initial public broadcast. 
\begin{definition}[Contract Selection Rule]
\label{def:contract_selection_rule}
A \emph{contract selection rule} $\beta:\CommSpace\to\Dist(\ContractLibrary)$ assigns to each joint broadcast a probability distribution over contracts. After the initial broadcast $c_0$ and before choosing $a_0$, the public draw $j_0\sim\beta(\cdot\mid c_0)$ uses only $c_0$ and consumes no tokens. The draw fixes the contract and local masks for the entire episode.
\end{definition}
With selection, paths start $s_0o_0c_0j_0a_0$ with $j_0\in\Supp(\beta(\cdot\mid c_0))$. From $\xi_0^+$ onward, local histories comprise private observations, own actions, public broadcasts, and $j_0$. Prefix probabilities then include the factor $\beta(j_0\mid c_0)$. Consistency and safety use these augmented paths. Write $j(\xi)\defeq j_0$ after selection. The broadcast update now has type $\CommUpdate_i:Z_i^-\times\CommSpace\times\ContractLibrary\to Z_i^+$ and gives
$
\alpha_i^+(\mathsf{h}_t^{i,+})=\CommUpdate_i(\alpha_i^-(\mathsf{h}_t^{i,-}),c_t,j_0).
$
Initialisation and $\ObsUpdate_i$ are unchanged.

\begin{restatable}[Deterministic Contract Selection\RestatedTitleSuffix]
  {proposition}{selectionInvarianceProposition}
  \label{prop:selection_invariance}
Every safe policy within budget $\CommBudget$ using public selection $j_0\sim\beta(\cdot\mid c_0)$ admits a deterministic replacement $j_0=g(c_0)$, with $g:\CommSpace\to\ContractLibrary$, that preserves safety and the budget while achieving at least the same expected return.
\end{restatable}
In Proposition~\ref{prop:selection_invariance}, a best supported continuation for each broadcast achieves at least the average return. Thus, for any fixed contract selection rule, $V_{\CommBudget}^\star$ is the supremum of expected return over safe policies within budget before imposing shield masks (Appendix~\ref{appsec:proof_selection_invariance}).

\begin{definition}[Contract Automata]
\label{def:contract_automaton_memory}
For each contract $\Contract_j$ in the library, compile each local obligation $\varphi_i^j$ into a deterministic safety automaton
$
\mathsf A_i^j
=
(Q_i^j,q_{0,i}^j,
2^{\Ap_i},\delta_i^j,Q_{\mathrm{bad},i}^j),
\qquad i\in\Ag,
$
as in Definition~\ref{def:safety_automaton}. Its run on the projected labels is $q_{t+1,i}^j\defeq\delta_i^j(q_{t,i}^j,\Label(s_t,c_t)\cap\Ap_i)$. Its monitor state is $q_{t+1,i}^j$ at $\xi_t^+$ and $q_{t,i}^j$ at $\xi_t^-$ with $t>0$ (no state is assigned at $\xi_0^-$, before selection).
\end{definition}
The contract automata of Definition~\ref{def:contract_automaton_memory} monitor the chosen commitments. For each selected contract, certification checks that every combination of admitted local choices preserves both these commitments and the global safety objective monitored by $\mathsf A_{\SafeSpec}$.

\subsection{Information and Two-Phase Local Shields}
\label{subsec:information_and_local_shield_soundness}

Before communication, each local message mask may depend only on the agent's pre-communication information state, remaining shared budget, and, after selection, library index. After the public broadcast, its physical-action mask uses the updated information state and balance. Since broadcasts and selection are public and reliable, every agent can track the remaining budget and the selected entry. For $\CommBudget\in\mathbb Z_{\geq0}$, define the balances
$$
b_{\CommBudget}^-(\xi_t^-)
\defeq \CommBudget-\sum_{r<t}\TokenCost(c_r),\quad
b_{\CommBudget}^+(\xi_t^+)
\defeq \CommBudget-\sum_{r\leq t}\TokenCost(c_r).
$$

\begin{definition}[Two-Phase Shield]\label{def:local_shield}
For fixed $\CommBudget\in\mathbb Z_{\geq0}$, a \emph{two-phase shield} $\ShieldObject$ consists of local-history abstractions (Definition~\ref{def:local_history_abstractions}), a contract library indexed by $\ContractLibrary$, a contract selection rule $\beta$ (Definition~\ref{def:contract_selection_rule}), and initial and contract-indexed local masks. For each agent $i\in\Ag$ and library index $j\in\ContractLibrary$, its local masks are finite functions
$$
\begin{aligned}
\InitialCommShieldMask{i},\ConfigCommShieldMask{j}{i}&:Z_i^-\times\{0,\ldots,\CommBudget\}
 \longrightarrow 2^{\CommSpace^i}\setminus\{\emptyset\},\\
\ConfigShieldMask{j}{i}&:Z_i^+\times\{0,\ldots,\CommBudget\}
 \longrightarrow 2^{\ActionSpace^i}\setminus\{\emptyset\}.
\end{aligned}
$$
At a balance outside $\{0,\ldots,\CommBudget\}$, every mask is interpreted as $\emptyset$.

\noindent The deployed local communication mask is
$$
M_i^{\mathsf c,\CommBudget}(\xi_t^-)
\defeq
\begin{cases}
 \InitialCommShieldMask{i}(\alpha_i^-(\mathsf{h}_0^{i,-}),\CommBudget),
 &t=0,\\
 \ConfigCommShieldMask{j(\xi_t^-)}{i}(\alpha_i^-(\mathsf{h}_t^{i,-}),b_{\CommBudget}^-(\xi_t^-)),
 &t>0.
\end{cases}
$$
After the broadcast, the deployed local physical-action mask is $M_i^{\mathsf a,\CommBudget}(\xi_t^+)\defeq\ConfigShieldMask{j(\xi_t^+)}{i}(\alpha_i^+(\mathsf{h}_t^{i,+}),b_{\CommBudget}^+(\xi_t^+))$. The deployed joint masks are $\CommRect^{\CommBudget}(\xi_t^-)\defeq\prod_{i\in\Ag}M_i^{\mathsf c,\CommBudget}(\xi_t^-)$ and $\ActionRect_{\mathsf a,j(\xi_t^+)}^{\CommBudget}(\xi_t^+)\defeq\prod_{i\in\Ag}M_i^{\mathsf a,\CommBudget}(\xi_t^+)$, with nonempty factors whenever their respective balances lie in $\{0,\ldots,\CommBudget\}$.
\end{definition}

Definition~\ref{def:local_shield} shares masks across history-indistinguishable prefixes and any others merged by finite memory, within each phase and at a fixed balance and fixed contract (modulo the initial message being contract independent). Certification checks each shared mask at every prefix reachable under the shield, including prefixes with different automaton states. Merging situations that require different safe decisions can therefore reduce permissiveness. Informative broadcasts can refine local information, as when revealing a light load in Example~\ref{example:bridge_capacity} lets the teammate's mask admit $\mathsf{enter}$. Certification checks complete Cartesian products of masks (Definition~\ref{def:local_rectangle}), since individually affordable messages are not necessarily jointly affordable. At zero balance, only the all-$\NoMsg$ broadcast can be certified.

\subsection{Two-Phase Shield Certification}
\label{subsec:rectangular_certification}
Certification checks global safety and all selected obligations simultaneously, alternating communication and physical actions. Each local mask is shared by prefixes with the same local information, balance, and selected contract; every joint choice in the resulting Cartesian product must preserve a certified continuation.

\begin{definition}[Phase Successors]\label{def:successor_prefixes}
For $\xi_t^-\in\Xi^-$ and $c\in\CommSpace$, let
$$
\mathsf{CStep}(\xi_t^-,c)\defeq
\begin{cases}
\{\xi_0^-c j\mid j\in\Supp(\beta(\cdot\mid c))\},&t=0,\\
\{\xi_t^-c\},&t>0.
\end{cases}
$$
For $\xi_t^+\in\Xi^+$ and $a\in\ActionSpace$, let $\mathsf{AStep}(\xi_t^+,a)\subseteq\Xi^-$ contain exactly the prefixes $\xi_t^+ a s_{t+1}o_{t+1}$ with $s_{t+1}\in\Supp(\Trans(s_t,c_t,a))$ and $o_{t+1}\in\Supp(\ObsKernel(s_{t+1}))$.
\end{definition}
In Definition~\ref{def:successor_prefixes}, $\mathsf{CStep}$ branches only over the initial selection, and $\mathsf{AStep}$ over every supported outcome of a joint action. On $\Abs$, use the same selector and the outcome sets $\AbsTrans$ and $\AbsObsKernel$ in place of the corresponding supports.

\begin{definition}[Budgeted Phase Predecessors]
\label{def:budgeted_phase_predecessors}
For a budget $\CommBudget$, let $\Xi_{\CommBudget}^-$ and $\Xi_{\CommBudget}^+$ be the sets of pre- and post-communication prefixes, respectively, whose balances lie in $\{0,\ldots,\CommBudget\}$. That is, for each phase $\sigma\in\{-,+\}$,
$$
\Xi_{\CommBudget}^\sigma
\defeq\{\xi^\sigma\in\Xi^\sigma\mid b_{\CommBudget}^\sigma(\xi^\sigma)\in\{0,\ldots,\CommBudget\}\}.
$$
For $W^-\subseteq\Xi_{\CommBudget}^-$ and $W^+\subseteq\Xi_{\CommBudget}^+$, define the communication and physical-action predecessor operators by
$$
\begin{aligned}
&\mathcal T_{\mathsf c}^{\CommBudget}(W^+)
\defeq\{\xi_t^-\in\Xi_{\CommBudget}^- \mid\\[-0.3ex]
&\quad\forall c\in\CommRect^{\CommBudget}(\xi_t^-):
\TokenCost(c)\leq b_{\CommBudget}^-(\xi_t^-),\\[-0.3ex]
&\qquad\mathsf{CStep}(\xi_t^-,c)\subseteq W^+\},\\
&\mathcal T_{\mathsf a}^{\CommBudget}(W^-)
\defeq\{\xi_t^+\in\Xi_{\CommBudget}^+ \mid\\[-0.3ex]
&\quad q_{t+1}\notin Q_{\mathrm{bad}},\ 
q_{t+1,i}^{j(\xi_t^+)}
 \notin Q_{\mathrm{bad},i}^{j(\xi_t^+)}
 \ \forall i\in\Ag,\\[-0.3ex]
&\quad\forall a\in\ActionRect_{\mathsf a,j(\xi_t^+)}^{\CommBudget}(\xi_t^+):
\mathsf{AStep}(\xi_t^+,a)\subseteq W^-\}.
\end{aligned}
$$
\end{definition}
Intuitively, $\mathcal T_{\mathsf c}^{\CommBudget}$ keeps a pre-communication prefix if every admitted joint broadcast is affordable and leads, under every supported selection outcome, into $W^+$. Similarly, $\mathcal T_{\mathsf a}^{\CommBudget}$ keeps a post-communication prefix if neither the global nor the selected contract automata have rejected, and every admitted joint action and outcome enters $W^-$.

\begin{definition}[Two-Phase Winning Region]
\label{def:rectangular_winning_region}
The two-phase winning region is the greatest simultaneous fixed point
$$
(\WinningRegion_{\CommBudget,\mathsf c},\WinningRegion_{\CommBudget,\mathsf a})
\defeq\nu(W^-,W^+).\bigl(\mathcal T_{\mathsf c}^{\CommBudget}(W^+),
             \mathcal T_{\mathsf a}^{\CommBudget}(W^-)\bigr).
$$
The shield $\ShieldObject$ is \emph{certified for budget $\CommBudget$} when $\Xi_0^-\subseteq\WinningRegion_{\CommBudget,\mathsf c}$.
\end{definition}
From the winning region in Definition~\ref{def:rectangular_winning_region}, every admitted continuation stays within budget and avoids rejection by the global and selected contract monitors. Both predecessors are monotone, so the greatest fixed point exists~\cite{tarski1955lattice}.

\begin{definition}[Shield-Compatible Policies]
\label{def:shield_compatible_policy}
Fix a budget $\CommBudget$ and a two-phase shield $\ShieldObject$ for $\CommBudget$ (Definition~\ref{def:local_shield}). A communicative policy $\pi=(\kappa,\mu)$ is \emph{compatible} with $\ShieldObject$ on a model if $\Supp(\kappa^i(\cdot\mid\mathsf{h}_t^{i,-}))\subseteq M_i^{\mathsf c,\CommBudget}(\xi_t^-)$ and $\Supp(\mu^i(\cdot\mid \mathsf{h}_t^{i,+}))\subseteq M_i^{\mathsf a,\CommBudget}(\xi_t^+)$ at every $\pi$-consistent phase prefix of that model and for all $i\in\Ag$. Let $\widehat\Pi(\CommBudget)=\widehat\Pi_{\ShieldObject}(\CommBudget)$ be the set of policies compatible with $\ShieldObject$ on $\Model$, and $\widehat V_{\CommBudget}\defeq\sup_{\pi\in\widehat\Pi_{\ShieldObject}(\CommBudget)}J_{\rho_0}(\pi)$.
\end{definition}
A phase prefix or an infinite path on either $\Model$ or $\Abs$ is \emph{shield-admitted} when every realised broadcast and physical action belongs to its deployed joint mask, so every path of a compatible policy is shield-admitted.

\begin{restatable}[Soundness under Abstraction\RestatedTitleSuffix]
  {theorem}{rectangularCertificationSoundnessTheorem}
  \label{thm:rectangular_certification_soundness}
Let $\Abs$ be an environment abstraction of $\Model$. If a two-phase shield $\ShieldObject$ is certified on $\Abs$ for communication budget $\CommBudget$, then every execution of a compatible policy on $\Model$ satisfies the global safety specification and the contract selected for that execution, and uses at most $\CommBudget$ communication tokens.
\end{restatable}
Theorem~\ref{thm:rectangular_certification_soundness} establishes safety and the selected obligations together, so each agent may rely on its teammates' commitments along every admitted execution. Appendix~\ref{appsec:proof_rectangular_certification_soundness} computes the winning region by backward reachability on the finite product graph and uses it to establish these guarantees.

\newcommand{\MissingResultGraphic}{%
  \fbox{\parbox[c][0.18\linewidth][c]{0.88\linewidth}{\centering Result pending}}%
}

\newif\ifExperimentPdfMode
\ifdefined\pdfoutput
  \ifnum\pdfoutput>0
    \ExperimentPdfModetrue
  \else
    \ExperimentPdfModefalse
  \fi
\else
  \ExperimentPdfModefalse
\fi

\newcommand{\ResultGraphicWithOptions}[3]{%
  \ifExperimentPdfMode
    \IfFileExists{#3.pdf}{\includegraphics[width=#1,#2]{#3.pdf}}{%
      \IfFileExists{#3.png}{\includegraphics[width=#1,#2]{#3.png}}{\MissingResultGraphic}%
    }%
  \else
    \IfFileExists{#3.eps}{\includegraphics[width=#1,#2]{#3.eps}}{%
      \IfFileExists{#3.png}{\includegraphics[width=#1,#2]{#3.png}}{\MissingResultGraphic}%
    }%
  \fi
}

\newcommand{\ResultGraphicWithWidth}[2]{%
  \ResultGraphicWithOptions{#1}{}{#2}%
}

\newcommand{\ResultGraphic}[1]{%
  \ResultGraphicWithWidth{\linewidth}{#1}%
}

\newcommand{\PaperResultGraphic}[1]{%
  \ResultGraphic{#1}%
}

\newcommand{\ExperimentConciseLegend}{%
  \ResultGraphicWithWidth{0.60\linewidth}{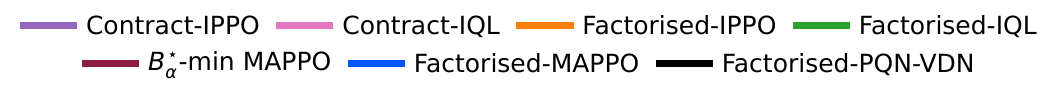}%
  \par\vspace{0.2ex}
}

\newcommand{\ExperimentFullLegend}{%
  \ResultGraphicWithWidth{0.98\linewidth}{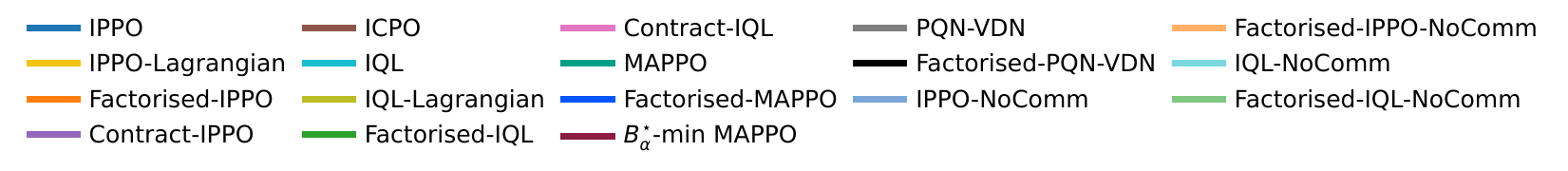}%
  \par\smallskip
}

\newcommand{\RewardPanel}[2]{%
  \begin{minipage}[t]{0.24\textwidth}
    \vspace{0pt}%
    \centering
    \PaperResultGraphic{figures/experiments/#2/shielded/papers/reward}\\
    {\scriptsize #1}%
  \end{minipage}%
}

\newcommand{\ScalingPanel}[3][0.24\textwidth]{%
  \begin{minipage}[t]{#1}
    \vspace{0pt}%
    \centering
    \PaperResultGraphic{#3}\\
    {\scriptsize #2}%
  \end{minipage}%
}

\newcommand{\ExperimentPanelWidth}{0.30\linewidth}
\newcommand{\ExperimentPanelGap}{\hspace{0.015\linewidth}}

\newcommand{\ExperimentMetricPanel}[2]{%
  \begin{minipage}[t]{\ExperimentPanelWidth}
    \vspace{0pt}%
    \centering
    \ResultGraphicWithWidth{\linewidth}{#1/all/papers/#2}%
  \end{minipage}%
}

\newcommand{\EnvironmentResultHeader}{%
  \makebox[\linewidth][c]{%
    \parbox[t]{\ExperimentPanelWidth}{\centering\scriptsize Episode return}%
    \ExperimentPanelGap
    \parbox[t]{\ExperimentPanelWidth}{\centering\scriptsize Episode safety violations}%
    \ExperimentPanelGap
    \parbox[t]{\ExperimentPanelWidth}{\centering\scriptsize Episode communication usage (tokens)}%
  }\par
}

\newcommand{\EnvironmentResultRow}[2]{%
  \par\smallskip
  {\small\bfseries #1}\par
  \makebox[\linewidth][c]{%
    \ExperimentMetricPanel{#2}{reward}%
    \ExperimentPanelGap
    \ExperimentMetricPanel{#2}{safety}%
    \ExperimentPanelGap
    \ExperimentMetricPanel{#2}{communication}%
  }%
}

\begin{figure*}[t]
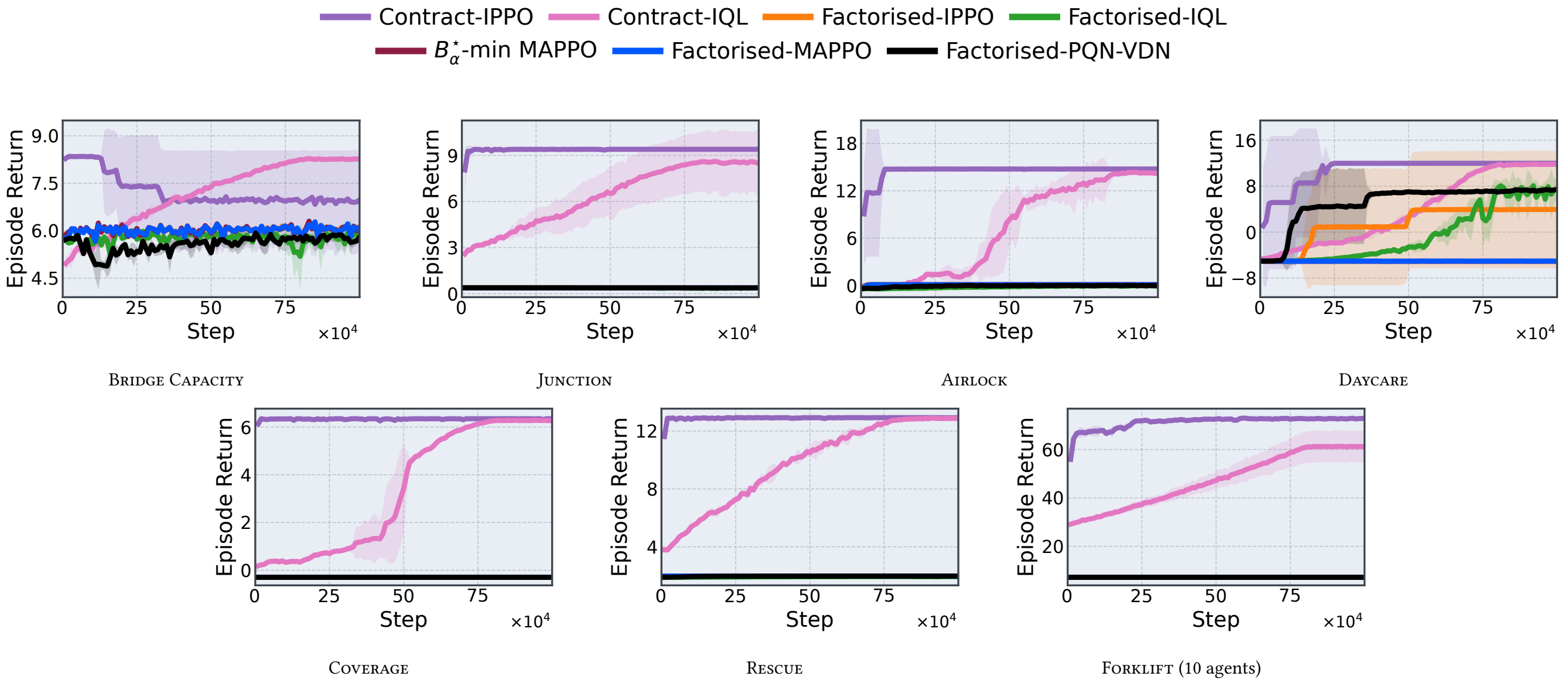

  \centering
  \ExperimentConciseLegend

  \RewardPanel{\env{Bridge Capacity}}{bridge_capacity}\hfill
  \RewardPanel{\env{Junction}}{junction}\hfill
  \RewardPanel{\env{Airlock}}{airlock_decontamination}\hfill
  \RewardPanel{\env{Daycare}}{daycare}

  \medskip
  \RewardPanel{\env{Coverage}}{coverage}\quad
  \RewardPanel{\env{Rescue}}{rescue}\quad
  \RewardPanel{\env{Forklift} (10 agents)}{forklift_10_agents}

  \caption{Mean episode returns for shielded algorithms, with 95\% confidence intervals under 1 million environment transitions.}
  \label{fig:main_reward_curves}
\end{figure*}

\section{Optimality and Communication Minimality}\label{sec:communication_accounting}

Shielding guarantees safety but does not necessarily preserve optimal return (dependent on optimal contract representation and limits of shield memory). We first characterise when a shield over given finite local-history abstractions preserves optimal safe return in $\Model$. We then compute worst-case communication usage of a shielded policy and the minimally communicative safe policy.

\subsection{Optimality Preservation}\label{subsec:optimality_preservation}

By Theorem~\ref{thm:rectangular_certification_soundness}, a certified shield admits only safe policies within budget. By Proposition~\ref{prop:selection_invariance}, their return is bounded by $V_{\CommBudget}^\star$. If the shield admits a policy $\pi^\star$ attaining that value, then
$$
V_{\CommBudget}^\star=J_{\rho_0}(\pi^\star)\leq\widehat V_{\CommBudget}\leq V_{\CommBudget}^\star.
$$
Optimality preservation therefore reduces to constructing a certified shield that retains one optimal safe coordination strategy. The masks need not be maximal or match that policy's support. For a compatible learned policy $\pi_\theta$, preserving the optimum eliminates the \emph{interface gap} $V_{\CommBudget}^\star-\widehat V_{\CommBudget}$ (whereby return is restricted by the shield), leaving only the \emph{learning gap} $\widehat V_{\CommBudget}-J_{\rho_0}(\pi_\theta)$.

\begin{restatable}[Deterministic Safe Optimiser\RestatedTitleSuffix]
  {proposition}{safeOptimizerExistenceProposition}
  \label{prop:safe_optimizer_existence}
For every $\CommBudget\in\mathbb Z_{\geq0}$, if $\SafePolicies(\CommBudget)\neq\emptyset$, then some $\pi^\star\in\SafePolicies(\CommBudget)$ with Dirac communication and control kernels satisfies $J_{\rho_0}(\pi^\star)=V_{\CommBudget}^\star$.
\end{restatable}
The proof is in Appendix~\ref{appsec:proof_safe_optimizer_existence}. Proposition~\ref{prop:safe_optimizer_existence} shows that randomising broadcasts and physical actions cannot improve optimal safe return. A deterministic optimiser may depend on each agent's entire local history, and optimal infinite-horizon Dec-POMDP policies may require unbounded memory~\cite[Sec.~2.2]{bernstein2009policy}.

For the optimality analysis, we include the selected contract index $j(\xi)$ in agent~$i$'s pre- and post-communication \emph{mask inputs}, given by
$$
\begin{aligned}
k_i^-(\xi_t^-)&\defeq\bigl(j(\xi_t^-),\alpha_i^-(\mathsf{h}_t^{i,-}),b_{\CommBudget}^-(\xi_t^-)\bigr),\\
k_i^+(\xi_t^+)&\defeq\bigl(j(\xi_t^+),\alpha_i^+(\mathsf{h}_t^{i,+}),b_{\CommBudget}^+(\xi_t^+)\bigr),
\end{aligned}
$$
with $j(\xi_0^-)\defeq\bot$ before selection. Within each phase, prefixes sharing a mask input receive the same local mask.

\begin{definition}[Minimal Masks]
\label{def:minimal_masks}
Fix $\CommBudget$, local-history abstractions, a finite nonempty index set with associated contracts, and a selection rule, and let $\pi=(\kappa,\mu)$ use this rule and be safe within budget on $\Model$. Let $\xi_t^-$ and $\xi_t^+$ range over the $\pi$-consistent pre- and post-communication prefixes of $\Model$, respectively. For each agent~$i$ and mask input~$k$, define the \emph{minimal masks} of $\pi$ by pooling its choice supports over the prefixes that give agent~$i$ input~$k$.
$$
\begin{aligned}
\underline M_i^{\mathsf c,\pi}(k)&\defeq\bigcup_{\xi_t^-\text{ with input }k}\Supp\bigl(\kappa^i(\cdot\mid\mathsf h_t^{i,-})\bigr),\\
\underline M_i^{\mathsf a,\pi}(k)&\defeq\bigcup_{\xi_t^+\text{ with input }k}\Supp\bigl(\mu^i(\cdot\mid\mathsf h_t^{i,+})\bigr).
\end{aligned}
$$
\end{definition}
Definition~\ref{def:minimal_masks} gives the smallest masks that retain all of $\pi$'s choices, so $\pi$ is compatible with a shield exactly when the shield's masks contain them. Pooling across histories with the same mask input can admit a choice at a history where $\pi$ assigns it zero probability. The resulting execution may reach an input unused by $\pi$, whereas the shield still needs a nonempty mask to offer a choice.

\begin{restatable}[Optimality-Preserving Minimal Masks\RestatedTitleSuffix]
  {theorem}{optimalityPreservingRealisationTheorem}
  \label{thm:optimality_preserving_realisation}
Fix a budget $\CommBudget\in\mathbb Z_{\geq0}$ with $\SafePolicies(\CommBudget)\neq\emptyset$, an environment abstraction $\Abs$ of $\Model$, local-history abstractions, a finite nonempty indexed family of contracts, and a selection rule. A shield with these components can be certified on $\Abs$ and preserve optimal safe return, $\widehat V_{\CommBudget}=V_{\CommBudget}^\star$, if and only if there exist a policy $\pi$ using the fixed selector that is safe within budget, attains $V_{\CommBudget}^\star$, and has Dirac communication and control kernels, and a shield with these components that is certified on $\Abs$ and whose local masks equal the minimal masks of $\pi$ at every input visited by $\pi$.
\end{restatable}
Theorem~\ref{thm:optimality_preserving_realisation} reduces optimality preservation to certifying the pooled choices of one deterministic optimum (Appendix~\ref{appsec:proof_optimality_preserving_realisation}). A choice that the policy makes safely in one situation may be unsafe in another where the same mask applies. Hence, certification can force the shield to remove an action choice the optimal policy requires (in particular, when the shield's memory is more limited than the optimal policies' memory) in a given local state and history. Likewise, a non-optimal selected contract can exclude an optimal policy by forbidding high-reward coordination that satisfies global safety.

\begin{samepage}
\subsection{Exact Communication Accounting}\label{subsec:exact_communication_accounting}
Theorem~\ref{thm:exact_communication_accounting} intuitively provides an exact accounting rule for a fixed shield on $\Abs$. A reachability search finds the smallest reachable balance, and subtracting that balance from the starting budget specifies the worst-case usage.
\begin{restatable}[Exact Communication Accounting\RestatedTitleSuffix]
  {theorem}{exactCommunicationAccountingTheorem}
  \label{thm:exact_communication_accounting}
Fix a shield $\ShieldObject$ certified on $\Abs$ for communication budget $\CommBudget$. The maximum worst-case usage $\WorstCaseUsage_{\ShieldObject}$ over policies compatible on $\Abs$ is $\CommBudget$ minus the smallest remaining balance over finite prefixes admitted by the shield on $\Abs$. For a policy $\pi$ compatible on $\Abs$ whose local choice supports depend only on the phase and mask input, the same formula over $\pi$-consistent finite prefixes gives its worst-case usage $\WorstCaseUsage_\pi$ on $\Abs$.

With the same local support rules, $\pi$ is compatible on $\Model$. Both abstract values bound the corresponding concrete usages from above, with equality when $\Abs$ is exact (Definition~\ref{def:environment_abstraction}).
\end{restatable}
\end{samepage}
Appendix~\ref{appsec:proof_exact_communication_accounting} gives the reachability algorithm and its complexity.

\subsection{Minimum Representable Communication}\label{subsec:minimum_representable_communication}

The minimum worst-case usage $\MinCommBudget$ among safe deterministic tables gives the budget for the \MinBudgetMAPPO{} baseline in Section~\ref{sec:empirical_evaluation}.

\begin{definition}[Deterministic Tables]\label{def:deterministic_tables}
Use the local-history updates of Definition~\ref{def:local_history_abstractions} without contract selection. For every $i\in\Ag$, $z^-\in Z_i^-$, and $z^+\in Z_i^+$, fix nonempty admissible domains $D^c_{i,z^-}\subseteq\CommSpace^i$ and $D^a_{i,z^+}\subseteq\ActionSpace^i$. A \emph{deterministic table} is an element of
\begin{equation}
\Pi_{\boldsymbol\alpha}^{\mathsf{tab}}
\defeq\prod_{i\in\Ag}\left(
\prod_{z^-\in Z_i^-}D^c_{i,z^-}
\times\prod_{z^+\in Z_i^+}D^a_{i,z^+}\right).
\label{eq:deterministic_table_class}
\end{equation}
We identify each $\pi=(\widehat\kappa,\widehat\mu)$ in this class with the deterministic policy $\kappa^i(\widehat\kappa^i(\alpha_i^-(\mathsf{h}^{i,-}))\mid\mathsf{h}^{i,-})=\mu^i(\widehat\mu^i(\alpha_i^+(\mathsf{h}^{i,+}))\mid\mathsf{h}^{i,+})=1$.
\end{definition}
A deterministic table (Definition~\ref{def:deterministic_tables}) assigns exactly one communication symbol to each pre-communication information state and exactly one physical action to each post-communication information state. Applying the updates of Definition~\ref{def:local_history_abstractions} to abstract observations makes a table a policy on any environment abstraction $\Abs$ as well. Let $\MinCommBudget$ be the minimum of $\WorstCaseUsage_{\rho_0}(\pi)$ over $\pi\in\Pi_{\boldsymbol\alpha}^{\mathsf{tab}}$ with $\Model,\pi\models\SafeSpec$, where $\min\emptyset\defeq\infty$. We compute its counterpart $\MinCommBudget(\Abs)$, the minimum of $\WorstCaseUsage_{\Abs}(\pi)$ over tables with $\Abs,\pi\models\SafeSpec$.

\begin{restatable}[Minimum Communication\RestatedTitleSuffix]
  {theorem}{minimumRepresentableCommunicationTheorem}
\label{thm:minimum_representable_communication}
For an environment abstraction $\Abs$ of $\Model$, $\MinCommBudget(\Abs)\geq \MinCommBudget$ is computable, with equality if $\Abs$ is exact. If the abstract minimum is finite, one can synthesise a table $\pi_{\min}\in\SafePolicies(\MinCommBudget(\Abs))$ attaining it on $\Abs$. Given the unbudgeted execution graph of a fixed table on $\Abs$, evaluating safety and worst-case usage takes a number of word operations linear in its vertices and edges.
Exhaustive synthesis evaluates at most $d^N$ tables, where $N$ is the number of entries and $d$ the largest admissible domain size.
\end{restatable}
The proof is in Appendix~\ref{appsec:proof_minimum_representable_communication}. For a fixed table, repeating a reachable cycle with positive token cost gives unbounded usage. In the finite case, grouping mutually reachable vertices produces a directed acyclic graph whose greatest path cost gives the exact usage on $\Abs$. In the cost model of Definition~\ref{def:word_operations}, the analysis uses a constant number of steps per vertex and edge~\cite{tarjan1972depth}. When finite, $\MinCommBudget$ is the least $\CommBudget$ with $\Pi_{\boldsymbol\alpha}^{\mathsf{tab}}\cap\SafePolicies(\CommBudget)\neq\emptyset$. If the computed minimum on the abstraction is zero, then the concrete minimum is also zero, even when the abstraction is conservative.

\begin{restatable}[Offline Complexity\RestatedTitleSuffix]
  {corollary}{offlineComplexityCorollary}
  \label{cor:offline_complexity}
Assume explicit tables for the abstraction, information updates, masks, initial contract selection supports, and admissible local choices. With expanded LTL formulas and binary integers, fixed-shield certification and minimum-table synthesis using deterministic safety automata take at most doubly exponential time ($2$-\EXPTIME) in the total input length.
\end{restatable}
The doubly exponential dependence in Corollary~\ref{cor:offline_complexity} comes from the size of the deterministic automata. Each trace determines a unique monitor run, so safety checking on the product reduces to reachability of a rejecting state. The proof is in Appendix~\ref{appsec:proof_offline_complexity}.

\section{Empirical Evaluation}\label{sec:empirical_evaluation}

We test whether communication and certified commitments recover return lost to factorised shielding. For reproducibility, our code is available at \url{https://github.com/nightly/contract-shielding}.

\paragraph*{Environments.}
We evaluate on \env{Airlock Decontamination}, \env{Bridge Capacity}, \env{Coverage}~\cite{blumenkamp2021emergence}, \env{Daycare}~\cite{agapiou2023meltingpot20}, \env{Forklift}, \env{Junction}, and \env{Rescue}, which test, respectively, a decontamination protocol, shared capacity, collision-free coverage, safe handoff, route commitment in narrow aisles, merge reservation, and hazard reporting with exclusive victim access. A full description of environments and dynamics is provided in Appendix~\ref{appsec:environments}. Shield memory keeps the current abstract observation and, in \env{Bridge Capacity}, \env{Coverage}, and \env{Junction}, the latest broadcast, with \env{Coverage} also tracking active region claims. Each benchmark charges one token per non-silent symbol against a hard budget of $1$ to $16$ tokens (Table~\ref{tab:hyperparameters_benchmarks}). 

\paragraph*{Algorithms.}
Our main comparison pairs \algo{Contract-IPPO}/\algo{Contract-IQL}, which use the full certified library, with \algo{IPPO}~\cite{de2020independent}, \algo{IQL}~\cite{tan1993multi}, \algo{MAPPO}~\cite{yu2022surprising}, and \algo{PQN-VDN}~\cite{sunehag2017value,gallici2025simplifying} under an \emph{factorised shield}~\cite{elsayed2021safe}, which certifies each agent's masks separately against every teammate action and broadcast. These baselines are labelled \algo{Factorised} in Figure~\ref{fig:main_reward_curves}. Communicating policies use separate recurrent RIAL-style communication and action heads~\cite{foerster2016learning}. The \MinBudgetMAPPO{} baseline uses a factorised shield and sets its budget to the exact minimum $\MinCommBudget$, which is $0$ except in \env{Rescue}, where $\MinCommBudget=1$. Appendix~\ref{app:extended_experiments} reports the full comparison and no-communication ablations, including curves of safety violations specifically for Lagrangian algorithm variants (e.g. \algo{IQL-Lagrangian}, \algo{IPPO-Lagrangian}) and \algo{ICPO}~\cite{achiam2017constrained} baselines. Factorised shielded learners have zero safety violations. Likewise, contract-shielded agents learn optimal safe coordination (through optimal contract selection) with zero safety violations end-to-end.

\paragraph*{Contract Libraries.}
Each library contains a base contract without coordination obligations and automatically generated contracts containing additional obligations specifying behaviour such as yielding or precedence (where particular contracts may allow recovering optimal safe coordination behaviour). Each library is synthesised once offline (Appendices~\ref{appsec:contract_library_construction} and~\ref{app:extended_experiments}) and reused across training runs. The selection rule $\beta$ is plurality voting over non-silent initial symbols, with ties broken randomly and the base contract used when all agents are silent at the contract selection phase.

\paragraph*{Analysis.}
Figure~\ref{fig:main_reward_curves} shows that contract shielding recovers return lost by factorised shielding in all 7 benchmarks. In \env{Coverage}, where two robots cover a corridor without observing each other, factorised shields keep both robots at home, because neither can exclude the other entering the same cell, whereas a certified contract keeps one robot at home so the other can cover the corridor. In \env{Bridge Capacity} (Example~\ref{example:bridge_capacity}), symmetric priority contracts require one agent to wait for the other's exit, permitting heavy loads to cross safely. As expected, the minimum-communication baseline \MinBudgetMAPPO{} and the variants with factorised shields underperform: even when communication reduces their uncertainty, a factorised shield must stay safe against every teammate action (restricted to 'worst-case' reasoning), since it can rely neither on teammates' masks nor on commitments.

Joint message and action spaces multiply across agents, so certification can grow exponentially with team size. In \env{Forklift}, contract shielding retains its return advantage over factorised shielding as the team grows to 10 agents.
Appendix~\ref{app:extended_experiments} reports synthesis scale, time, and memory, while Appendix~\ref{app:forklift_agent_ablation} reports return and training time as team size grows.

\section{Concluding Remarks}\label{sec:conclusion} \label{last-main-page}
We provide infinite-horizon $\SafeLTL$ guarantees under strict shared communication budgets and partial observability by jointly shielding broadcasts and physical actions. Via communication, learners select among automatically generated contracts whose additional obligations enable safe, reward-optimal coordination with zero safety violations.

The method preserves optimal safe return exactly when, for some optimal safe policy, the choices it makes at histories sharing the shield's finite information can be certified together on the environment abstraction. Communication refines local information and establishes commitments on which teammates' shields can rely, enabling more permissive local decisions. Across 7 benchmarks, communication and certified contract commitments recover return lost to conservative decentralised shielding while preserving safety and strict communication budgets. We also provide procedures for communication accounting as well as minimal-communication baselines.

Future work includes unreliable communication, expected budgets, probabilistic obligations, and mid-episode contract switching. Compositional certificates, abstraction methods such as symmetry reduction, and exploiting contract structure during exploration could scale our approach to larger environments and team sizes.

\begin{acks}
The research described in this paper was supported by the EPSRC (grant number EP/X015823/1) and the UKRI Centre for Doctoral Training in Safe and Trusted AI (grant number EP/S0233356/1).
\end{acks}

\bibliographystyle{ACM-Reference-Format} 
\bibliography{cite}

\ifshowappendix
\appendix
\makeatletter
\newcommand{\AppendixSectionBarrier}{\par\begingroup\let\@elt\relax\@AppendixSectionBarrier{20}\endgroup}
\newcommand{\@AppendixSectionBarrier}[1]{%
  \edef\@tempa{\@deferlist\@dbldeferlist}%
  \ifx\@tempa\@empty\else
    \ifnum#1>\z@
      \null\newpage\expandafter\@AppendixSectionBarrier\expandafter{\the\numexpr#1-1\relax}%
    \else
      \clearpage
    \fi
  \fi}
\renewcommand{\@subsubsecfont}{\sffamily\bfseries\upshape}
\makeatother
\let\AppendixSection\section
\renewcommand{\section}{\AppendixSectionBarrier\AppendixSection}
\renewcommand{\dbltopfraction}{0.8}
\renewcommand{\dblfloatpagefraction}{0.8}
\let\AppendixSubsection\subsection
\renewcommand{\subsection}{\FloatBarrier\AppendixSubsection}
\clearpage

\section*{Appendix}
The appendix is organised as follows:
\begin{itemize}[label={},leftmargin=1pt,itemindent=2pt,itemsep=0pt]
\item Appendix~\ref{app:safe_ltl_semantics}: Standard $\SafeLTL$ semantics and projected local obligations.
\item Appendix~\ref{appsec:technical_results}: Product graph construction, prefix correspondences, and proofs of compilation complexity, soundness, optimality, accounting, and minimum communication.
\item Appendix~\ref{appsec:environments}: Environment dynamics, rewards, observations, and safety properties.
\item Appendix~\ref{app:hyperparameters}: Hyperparameters and experimental protocol.
\item Appendix~\ref{app:extended_experiments}: Complete experimental results.
\item Appendix~\ref{app:contract_shielded_learning} gives the contract-shielded learning pseudocode.
\item Appendix~\ref{appsec:technical_remarks}: Technical remarks and implementation details.
\end{itemize}

\section{Safe LTL Semantics}\label{app:safe_ltl_semantics}

\subsection{Trace Semantics}\label{appsec:trace_semantics}
The inductive semantics over $\ITrace(\Ap)$ used in the main text are as follows. \logicsemanticssetrhswidth{0.58\linewidth}
\begin{logicsemantics}[For any trace $\tau=(\sigma_k)_{k\in\mathbb N}\in\ITrace(\Ap)$, position $k\in\mathbb N$, and formulae $\phi,\psi$:]
\logicsemanticssection{Trace semantics}
\logicsemanticsrule{$(\tau,k)\models\true$}{$\iff$}{always}
\logicsemanticsrule{$(\tau,k)\models\false$}{$\iff$}{never}
\logicsemanticsrule{$(\tau,k)\models p$}{$\iff$}{$p\in\sigma_k$ for $p\in\Ap$}
\logicsemanticsrule{$(\tau,k)\models\neg p$}{$\iff$}{$p\notin\sigma_k$ for $p\in\Ap$}
\logicsemanticsrule{$(\tau,k)\models\phi\wedge\psi$}{$\iff$}{$(\tau,k)\models\phi$ and $(\tau,k)\models\psi$}
\logicsemanticsrule{$(\tau,k)\models\phi\vee\psi$}{$\iff$}{$(\tau,k)\models\phi$ or $(\tau,k)\models\psi$}
\logicsemanticsrule{$(\tau,k)\models\Next\phi$}{$\iff$}{$(\tau,k+1)\models\phi$}
\logicsemanticsruleblock{$(\tau,k)\models\phi\WeakUntil\psi$}{$\iff$}{$\bigl(\forall m\geq k.\ (\tau,m)\models\phi\bigr)$ or\\ $\bigl(\exists j\geq k.\ (\tau,j)\models\psi\ \text{and}$\\ $\forall m\in\{k,\ldots,j-1\}.\ (\tau,m)\models\phi\bigr)$}
\logicsemanticssection{Trace satisfaction}
\logicsemanticsrule{$\tau\models\phi$}{$\iff$}{$(\tau,0)\models\phi$}
\end{logicsemantics}

\paragraph*{Local Obligations on Global Traces}
\label{appsec:contract_trace_semantics}
Mirroring \citet{adalat2026contract}, local obligations are interpreted on global traces by alphabet projection. For $\tau=(\sigma_k)_k\in\ITrace(\Ap)$, define
$$
\tau\!\upharpoonright_{\Ap_i}
\defeq(\sigma_k\cap\Ap_i)_k.
$$
Thus, for a contract $\Contract=\langle\varphi_i\rangle_{i\in\Ag}$,
$$
\begin{aligned}
\llbracket\varphi_i\rrbracket
&\defeq
\{\tau\in\ITrace(\Ap)\mid
\tau\!\upharpoonright_{\Ap_i}\models\varphi_i\},\\
\llbracket\Contract\rrbracket
&\defeq
\bigcap_{i\in\Ag}\llbracket\varphi_i\rrbracket.
\end{aligned}
$$

\section{Technical Results} \label{appsec:technical_results}
We develop the product graph and prefix correspondences before proving the main results.

\subsection{Product Graphs and Prefix Correspondences}

\subsubsection{Product Graph Construction}
\label{appsec:product_graph_construction}

\begin{definition}[Budgeted Shield Product Graph]
\label{def:product_graph}
Fix a two-phase shield $\ShieldObject$ for budget $\CommBudget$ and an environment abstraction $\Abs$ of $\Model$. The product state of a budget-feasible abstract phase prefix $\xi$ is
$$
v(\xi)\defeq(\sigma,\widehat s,c,q,j,\mathbf r,b,\mathbf z),
$$
where $\sigma\in\{-,+\}$ is its phase, $\widehat s$ its current abstract state, $c$ its current broadcast, $q\in Q$ its global monitor state, $j$ its selected library index, $\mathbf r=(r_i)_{i\in\Ag}$ its selected contract monitor states, $b\in\{0,\ldots,\CommBudget\}$ its balance, and $\mathbf z=(z_i^\sigma)_{i\in\Ag}$ its phase-appropriate local information states. Set $c=\bot$ before communication and $j=\mathbf r=\bot$ before selection. Initial vertices form the set $I$ of tuples $(-,\widehat s,\bot,q_0,\bot,\bot,\CommBudget,(\iota_i(\widehat o^i))_i)$ with $\widehat s\in\AbsStateSpace_0$ and $\widehat o\in\AbsObsKernel(\widehat s)$. A broadcast $d$ leads to phase $+$, the same $\widehat s$, broadcast $d$, a library index $j'$, with $j'\in\Supp(\beta(\cdot\mid d))$ if $j=\bot$ and $j'=j$ otherwise, and
$$
\begin{aligned}
q'&=\delta(q,\ell),&
r_i'&=\delta_i^{j'}(u_i,\ell\cap\Ap_i),\\
b'&=b-\TokenCost(d),&
(z_i^+)'&=\CommUpdate_i(z_i^-,d,j'),
\end{aligned}
$$
where $\ell=\AbsLabel(\widehat s,d)$, and $u_i=q_{0,i}^{j'}$ before selection and $u_i=r_i$ afterwards. A physical action $a$ leads, for each $\widehat s'\in\AbsTrans(\widehat s,c,a)$ and $\widehat o'\in\AbsObsKernel(\widehat s')$, to phase $-$, state $\widehat s'$, broadcast $\bot$, and $(z_i^-)'=\ObsUpdate_i(z_i^+,a^i,\widehat o'^i)$, leaving $q$, $j$, $\mathbf r$, and $b$ unchanged.

The product graph $G_{\ShieldObject}=(V,E)$ has all tuples $v(\xi)$ of budget-feasible abstract phase prefixes as its vertex set $V$. Its edge set $E$ consists of all triples $(v,u,v')$ where the joint choice $u$ is admitted by the deployed joint mask at $v$ and the updates above yield $v'$ under a supported selection or model outcome, retaining only successors with balance in $\{0,\ldots,\CommBudget\}$. Let $F$ consist of the pre-communication vertices admitting a broadcast $d$ with $\TokenCost(d)>b$ and the post-communication vertices with $q\in Q_{\mathrm{bad}}$ or $r_i\in Q_{\mathrm{bad},i}^{j}$ for some $i$.
\end{definition}
The marks in $F$ let a reachability search detect unaffordable broadcasts at their source, before taking a step that would exceed the budget.

\begin{definition}[Unit-Cost Word Operations]
\label{def:word_operations}
A \emph{word} is a block of bits whose width is fixed for a given computation and large enough to hold any integer it uses. Reading or writing one word, adding or subtracting two word-sized integers, and comparing two words each count as one operation.
\end{definition}
To check whether an edge leads to a visited vertex, a reachability search reads the endpoint index and looks up its visited flag. Definition~\ref{def:word_operations} counts this as a fixed number of steps, regardless of the index width. Comparing two token balances likewise takes one step since each balance fits in a word.

\subsubsection{Abstraction of Prefixes}

\begin{lemma}[Abstraction of prefixes]
\label{lem:abstraction_prefixes}
Use the same selector on $\Model$ and $\Abs$ when selection is present. Let $H$ replace each concrete state $s$ by $h(s)$ and joint observation $o$ by $\ObsAbs(o)$. It maps all concrete finite phase prefixes to abstract ones, preserving phases, broadcasts, selected indices, actions, labels, token costs, balances, and all monitor and local information states, hence mask inputs and shield admission. Under exactness, every abstract finite phase prefix has a concrete preimage.

Suppose each agent follows the same choice rule in both $\Model$ and $\Abs$. The rule may depend on the agent's local information state alone or, more generally, on any combination of that state, the phase, the selected contract index, and the remaining token balance. Then $H$ maps concrete prefixes consistent with these rules to abstract prefixes with the same property. Under exactness, every abstract prefix consistent with the rules has a concrete preimage consistent with them.
\end{lemma}

\begin{proof}
We prove the correspondence by induction on the number $n$ of phase steps.

\textbf{Base case ($n=0$).} The initial-state and joint observation-support inclusions of Definition~\ref{def:environment_abstraction} map each concrete initial prefix to an abstract one. Under exactness, the corresponding equalities lift any abstract initial state and then its joint observation. At corresponding initial prefixes, the balance and global monitor state agree, and each local information state is initialised from the same abstract observation.

\textbf{Inductive step.} Assume the correspondence and preservation properties hold for prefixes with $n$ phase steps.

\emph{Communication action.} If selection is used, the same indices are supported after the initial broadcast in $\Model$ and $\Abs$, and the selected index stays fixed thereafter. A common broadcast gives the same label and token cost. The deterministic updates therefore preserve agreement of monitors, balances, and local information states.

\emph{Physical action.} The transition and joint observation-support inclusions map each supported concrete outcome to a supported abstract one. Under exactness, the equalities lift any supported abstract outcome from a corresponding concrete prefix. The same action and abstract observation give the same updated local information states. The monitor states and balances agree because the action preserves them in each model.

Each local choice rule receives the same inputs at corresponding prefixes, so it permits the same choices at every step.
\end{proof}

\subsubsection{Extension of Policy-Consistent Prefixes}

\begin{lemma}[Extension of policy-consistent prefixes]
\label{lem:prefix_extension}
Fix a joint policy $\pi$ on $\Model$ or on a qualitative environment abstraction $\Abs$ of $\Model$ (Definition~\ref{def:environment_abstraction}). Every $\pi$-consistent finite prefix in that model extends to a $\pi$-consistent infinite path in the same model.
\end{lemma}

\begin{proof}
The next component can always be chosen from a nonempty kernel support or abstract outcome set, so recursively appending such components yields a $\pi$-consistent infinite path.
\end{proof}

\subsection{Proof of Proposition~\ref{prop:selection_invariance}:
Deterministic Contract Selection}
\label{appsec:proof_selection_invariance}

\selectionInvarianceProposition*

\begin{proof}

\textbf{Supported replacement.} Fix a safe policy $\pi$ within budget and let $S_c\defeq\Supp(\beta(\cdot\mid c))$ for each $c\in\CommSpace$. For a map $g$ with $g(c)\in S_c$ for every $c$, let $\pi^g$ use the initial communication kernels of $\pi$, select $j_0=g(c_0)$, and follow the continuation kernels of $\pi$ for that index. Every path consistent with $\pi^g$ is consistent with $\pi$, since its selected index is supported. Thus $\pi^g$ preserves safety and the budget.

\textbf{Conditional return.} Let $Y$ be the discounted team return on a path. For each $c$ of positive probability under $\pi$ and each $j\in S_c$, define
$$
V(c,j)\defeq\mathbb{E}_{\rho_0}^{\pi}[Y\mid c_0=c,j_0=j].
$$
Given $c_0=c$, the draw of $j_0$ is independent of $(s_0,o_0)$. Hence the law of $(s_0,o_0)$ given $c_0=c$ under $\pi^g$ equals its law under $\pi$ given $c_0=c$ and $j_0=g(c)$. The continuation kernels give conditional return $V(c,g(c))$ under $\pi^g$.

For each such $c$, choose $g(c)$ to maximise $V(c,j)$ over the finite set $S_c$. For every broadcast of zero probability, choose any index in $S_c$. Then for each broadcast of positive probability,
$$
\begin{aligned}
\mathbb{E}_{\rho_0}^{\pi^g}[Y\mid c_0=c]
&=\max_{j\in S_c}V(c,j)\\
&\geq\sum_{j\in S_c}\beta(j\mid c)V(c,j)\\
&=\mathbb{E}_{\rho_0}^{\pi}[Y\mid c_0=c].
\end{aligned}
$$
Averaging over the common law of $c_0$ gives $J_{\rho_0}(\pi^g)\geq J_{\rho_0}(\pi)$. Agents can implement $\pi^g$ in the original model by computing $g(c_0)$ from the public broadcast. Conversely, under any fixed selection rule, ignoring $j_0$ lets agents run any policy defined without contract selection. Thus both models give the same optimal safe value $V_{\CommBudget}^\star$ before imposing shield masks, including when the feasible sets are empty.
\end{proof}

\subsection{Proof of Theorem~\ref{thm:rectangular_certification_soundness}:
Soundness under Abstraction}
\label{appsec:proof_rectangular_certification_soundness}

\rectangularCertificationSoundnessTheorem*

\begin{proof}[Proof of Theorem~\ref{thm:rectangular_certification_soundness}]

\phantomsection\label{proof:winning_region_computation}
\textbf{Computing the winning region.} Let $G_{\ShieldObject}=(V,E)$ be the finite budgeted product graph on $\Abs$, with initial vertices $I$ and marked vertices $F$ (Definition~\ref{def:product_graph}). For $U\subseteq V$ and $\sigma\in\{-,+\}$, let $U^\sigma\defeq\{\xi^\sigma\in\Xi_{\CommBudget}^\sigma\mid v(\xi^\sigma)\in U\}$ be the phase-$\sigma$ prefixes of $\Abs$ represented by $U$. Define the graph predecessor by
$$
\mathcal T_G(U)\defeq\{v\in V\setminus F\mid v'\in U\text{ for every }(v,u,v')\in E\}.
$$
A pre-communication vertex is unmarked exactly when every admitted broadcast is affordable. Its outgoing edges then represent all successors under those broadcasts, including every supported initial contract selection. A post-communication vertex is unmarked exactly when the global and selected contract monitors are nonrejecting. Its outgoing edges represent every supported state and observation outcome under each admitted physical action. Definition~\ref{def:budgeted_phase_predecessors} therefore gives
$$
\begin{aligned}
(\mathcal T_G(U))^-&=\mathcal T_{\mathsf c}^{\CommBudget}(U^+),\\
(\mathcal T_G(U))^+&=\mathcal T_{\mathsf a}^{\CommBudget}(U^-).
\end{aligned}
$$
Starting from $U_0=V$, iterate $U_{k+1}=\mathcal T_G(U_k)$. The iteration is descending because $U_1\subseteq U_0$ and $\mathcal T_G$ is monotone. Since $V$ is finite, it stabilises at $U_\infty=\mathcal T_G(U_\infty)$. The projected iteration starts from all budget-feasible prefixes in both phases. By monotonicity of the phase predecessors it contains every simultaneous fixed-point pair at every round. Its limit pair $W^-=U_\infty^-$ and $W^+=U_\infty^+$ is itself a fixed point, so it is the greatest one (Definition~\ref{def:rectangular_winning_region}).

For the computation, put $L_k=V\setminus U_k$. A vertex belongs to $L_{k+1}$ exactly when it is marked or has an edge to $L_k$. As $L_0=\emptyset$, induction gives that $L_{k+1}$ contains exactly the vertices that can reach $F$ in at most $k$ edges. Given the product graph and marks $F$, a reverse reachability search finds $V\setminus U_\infty$ in $O(|V|+|E|)$ unit-cost word operations (Definition~\ref{def:word_operations}). The winning region consists of the phase prefixes represented by the remaining vertices. The shield is certified on $\Abs$ exactly when $I\subseteq U_\infty$.

\textbf{Closure under admitted choices.} Assume certification on $\Abs$. We show by induction on the number of phase steps that every shield-admitted abstract prefix lies in its phase's winning region.

\textbf{Base case ($n=0$).} Certification places every initial prefix in $W^-$.

\textbf{Inductive step.} Since $W^-=\mathcal T_{\mathsf c}^{\CommBudget}(W^+)$, every admitted broadcast from a prefix in $W^-$ is affordable and all of its supported successors lie in $W^+$. Since $W^+=\mathcal T_{\mathsf a}^{\CommBudget}(W^-)$, the monitors at each prefix in $W^+$ are nonrejecting and all supported successors under admitted physical actions lie in $W^-$. Nonempty masks and outcome sets let every admitted finite continuation from a winning prefix extend indefinitely.

\textbf{Soundness on the concrete model.} By Lemma~\ref{lem:abstraction_prefixes}, every concrete shield-admitted prefix maps to an abstract one with the same balance and monitor states. Certification on $\Abs$ therefore gives, along any compatible execution on $\Model$ and for every $t\geq0$,
$$
\begin{gathered}
\textstyle\sum_{r=0}^{t}\TokenCost(c_r)\leq\CommBudget,\\
q_{t+1}\notin Q_{\mathrm{bad}},\qquad
q_{t+1,i}^{j_0}\notin Q_{\mathrm{bad},i}^{j_0}\quad\forall i\in\Ag.
\end{gathered}
$$
The total token cost is the supremum of the partial sums and is at most $\CommBudget$. The global trace and each selected projection have no bad prefix, so the execution satisfies the global specification and the selected contract. The concrete shield-admitted phase sets are budget-feasible, have nonrejecting monitors after communication, and are closed under all admitted successors. They therefore form a post-fixed point of the concrete phase predecessors containing every initial prefix, so certification transfers to $\Model$.
\end{proof}

\subsection{Proof of Proposition~\ref{prop:safe_optimizer_existence}:
Existence of a Deterministic Safe Optimiser}
\label{appsec:proof_safe_optimizer_existence}

\safeOptimizerExistenceProposition*

\begin{proof}
Fix a set of forbidden finite prefixes. Call a joint policy feasible if it has no consistent prefix in this set, and assume that the feasible class is nonempty. The argument also applies to augmented histories with a fixed selector.

\textbf{Derandomisation.} For a feasible policy $\pi$, sample a choice independently from the corresponding kernel at each agent, phase, and full local history to obtain a random deterministic policy $D$~\cite[Lemma~7]{khan2025equivalence}. Every choice in a realisation of $D$ lies in the corresponding support of $\pi$, so that realisation is feasible. Write $[\xi]$ for the event that an execution begins with the finite prefix $\xi$. Each policy coordinate appears at most once along $\xi$, since the full local histories grow. The independent draws thus reproduce the product of the local choice probabilities along $\xi$, with the same environment probabilities and, when applicable, the same selector factor. The finite-horizon expected returns agree after averaging over $D$, and bounded discounted tails give the infinite-horizon identity. Hence
$$
\begin{aligned}
\Pr_{\rho_0}^{\pi}([\xi])
&=\mathbb{E}_D\bigl[\Pr_{\rho_0}^{D}([\xi])\bigr],\\
J_{\rho_0}(\pi)&=\mathbb{E}_D\bigl[J_{\rho_0}(D)\bigr].
\end{aligned}
$$
The expectation is bounded by the supremum over feasible deterministic policies, so the suprema over all feasible policies and over feasible deterministic policies coincide.

\textbf{Attainment.} The deterministic policies form a product of finite discrete choice sets, which is compact in the product topology. For any forbidden prefix, its consistency set is open because it fixes finitely many coordinates. The feasible deterministic policies form the complement of the union of these open sets, so they are compact. Let $J_T$ be the expected discounted return over the first $T$ steps. It depends on finitely many coordinates and is therefore continuous. The uniform bound
$$
\left\|J_{\rho_0}-J_T\right\|_\infty
\leq\frac{\gamma^T\|\Reward\|_\infty}{1-\gamma}
$$
gives continuity of $J_{\rho_0}$. Thus a feasible deterministic policy attains the common supremum.

For $\SafePolicies(\CommBudget)$, forbid post-communication prefixes at which the global safety automaton rejects or the cumulative token cost exceeds $\CommBudget$. Every violation has such a prefix, and every consistent forbidden prefix extends to a consistent infinite path by Lemma~\ref{lem:prefix_extension}. Feasibility therefore coincides with safety within budget.
\end{proof}

\subsection{Proof of Theorem~\ref{thm:optimality_preserving_realisation}:
Optimality-Preserving Minimal Masks}
\label{appsec:proof_optimality_preserving_realisation}

\optimalityPreservingRealisationTheorem*

\begin{proof}

\textbf{Sufficiency.} Suppose a certified shield uses the minimal masks of a deterministic optimal safe policy $\pi$ at every input $\pi$ visits. These masks contain all of $\pi$'s supported choices there (Definition~\ref{def:minimal_masks}), so $\pi$ is compatible and $\widehat V_{\CommBudget}\geq J_{\rho_0}(\pi)=V_{\CommBudget}^\star$. Theorem~\ref{thm:rectangular_certification_soundness} gives the reverse inequality.

\textbf{Necessity.} Let $M$ be the masks of a certified shield with $\widehat V_{\CommBudget}=V_{\CommBudget}^\star$. This value is finite, so the compatible class is nonempty. Compatibility amounts to forbidding each finite prefix that contains a choice outside its deployed mask. Applying the argument of Appendix~\ref{appsec:proof_safe_optimizer_existence} with these forbidden prefixes and the fixed selector gives a deterministic compatible policy $\pi$ with $J_{\rho_0}(\pi)=\widehat V_{\CommBudget}$. By soundness, $\pi$ is safe within budget and therefore optimal.

Form $M'$ by replacing the masks at the inputs visited by $\pi$ with its minimal masks and using $M$ at the other inputs. Each replacement is a nonempty union of supported choices, all of which the original mask admits by compatibility. Let $\mathcal T_M$ and $\mathcal T_{M'}$ denote the respective simultaneous phase predecessors on $\Abs$, and let $W=\nu\mathcal T_M$ be the original winning pair. Then
$$
W=\mathcal T_M(W)\subseteq\mathcal T_{M'}(W)
\quad\Longrightarrow\quad
W\subseteq\nu\mathcal T_{M'}.
$$
The first inclusion is componentwise and follows because the predecessor tests under $M'$ quantify over subsets of the choices admitted by $M$. The implication follows from Tarski's theorem~\cite{tarski1955lattice}, since $W$ is a post-fixed point of $\mathcal T_{M'}$. The winning pair for $M'$ therefore contains every initial abstract prefix, so the shield with masks $M'$ is certified on $\Abs$.
\end{proof}

\subsection{Proof of Theorem~\ref{thm:exact_communication_accounting}:
Exact Communication Accounting}
\label{appsec:proof_exact_communication_accounting}

\exactCommunicationAccountingTheorem*

\begin{proof}

\textbf{Reachable balances.} Let $G_{\ShieldObject}=(V,E)$ be the budgeted product graph with initial vertices $I$ (Definition~\ref{def:product_graph}). For a policy $\pi$ compatible on $\Abs$ as in the theorem, let $G_\pi$ be the graph on $V$ retaining $(v,u,v')\in E$ exactly when each agent's component of $u$ has positive probability under $\pi$ at the phase and mask input determined by $v$. Let $R_\pi$ be the vertices reachable from $I$ in $G_\pi$.

The vertices in $I$ are exactly the tuples of the initial prefixes. Every $\pi$-consistent prefix is shield-admitted and therefore budget-feasible by the proof of Theorem~\ref{thm:rectangular_certification_soundness}. The source tuple determines the supported choices and successor tuples, so the consistent extensions of a prefix represented by $v$ give exactly the outgoing edges at $v$ in $G_\pi$. Induction on the number of phase steps identifies $R_\pi$ with the tuples of the $\pi$-consistent finite prefixes.

A prefix ending at $v$ has spent $\CommBudget-b(v)$ tokens and extends to an infinite consistent path by Lemma~\ref{lem:prefix_extension}. Thus
$$
\WorstCaseUsage_{\Abs}(\pi)
=\max_{v\in R_\pi}\bigl(\CommBudget-b(v)\bigr)
=\CommBudget-\min_{v\in R_\pi}b(v).
$$
A search from $I$ finds the smallest reachable balance in $G_{\ShieldObject}$ in $O(|V|+|E|)$ unit-cost word operations (Definition~\ref{def:word_operations}). Given the edges supported by $\pi$, searching $G_\pi$ gives the policy-specific minimum in the same time.

\textbf{Shield-wide maximum.} Let $\pi^{\ShieldObject}$ sample uniformly from each deployed local mask, with arbitrary kernels outside the budget domain. It starts with balance $\CommBudget$ and follows the masks throughout, since certification keeps every shield-admitted prefix within budget. Thus $\pi^{\ShieldObject}$ is compatible on $\Abs$. Its supports at the graph vertices are exactly the masks, giving $G_{\pi^{\ShieldObject}}=G_{\ShieldObject}$. Every shield-admitted prefix is consistent with $\pi^{\ShieldObject}$ because each realised choice receives positive probability. This includes the consistent prefixes of every compatible policy, so $\pi^{\ShieldObject}$ attains the maximum. Applying the reachable-balance formula gives
$$
\WorstCaseUsage_{\ShieldObject}
=\WorstCaseUsage_{\Abs}(\pi^{\ShieldObject})
=\CommBudget-\min_{v\in R_{\ShieldObject}}b(v),
$$
where $R_{\ShieldObject}$ is the set of vertices reachable from $I$ in $G_{\ShieldObject}$.

\textbf{Transfer to the concrete model.} By Lemma~\ref{lem:abstraction_prefixes}, projection preserves costs and maps concrete $\pi$-consistent and shield-admitted prefixes to their abstract counterparts, giving both upper bounds. The same local support rules make $\pi$ and $\pi^{\ShieldObject}$ compatible on $\Model$ as well. Under exactness, the lemma therefore lifts each of their abstract consistent prefixes to a concrete consistent prefix of the same cost. Thus $\pi$ and $\pi^{\ShieldObject}$ attain the policy-specific and shield-wide bounds on $\Model$, respectively.
\end{proof}

\subsection{Proof of Theorem~\ref{thm:minimum_representable_communication}:
Minimum Communication}
\label{appsec:proof_minimum_representable_communication}

\minimumRepresentableCommunicationTheorem*

\begin{proof}
  
\textbf{Graph for a fixed table.} Fix a deterministic table $\pi$. Use the initialisation and phase updates of Definition~\ref{def:product_graph} for the components of the tuple
$$
v^\circ=(\sigma,\widehat s,c,q,\mathbf z).
$$
On a broadcast $d$, use $(z_i^+)'=\CommUpdate_i(z_i^-,d)$ for each agent $i$, as in Definition~\ref{def:local_history_abstractions}. Let $G_\pi^\circ=(V_\pi^\circ,E_\pi^\circ)$ be the graph reachable from the initial tuples $I^\circ$ under the table's prescribed choices and all supported outcomes, regardless of accumulated cost. Give each communication edge its token cost and each physical-action edge weight zero.

The tuples in $I^\circ$ represent exactly the supported initial prefixes. At each phase the source tuple determines the table choice and its possible successor tuples. Each consistent prefix extension gives an edge of the same cost, and each edge can be realised from any prefix represented by its source. Induction on the number of steps shows that finite walks from $I^\circ$, allowing repeated vertices, give exactly the endpoint tuples and token costs of table-consistent prefixes. By Lemma~\ref{lem:prefix_extension}, each such prefix extends to an infinite consistent path. Thus the table is safe on $\Abs$ exactly when every reachable vertex has $q\notin Q_{\mathrm{bad}}$, and its worst-case usage is the supremum of finite walk weights from $I^\circ$.

\textbf{Unbounded usage.} A \emph{strongly connected component} (SCC) is a maximal set of mutually reachable vertices, allowing paths of length zero~\citep[p.~130]{harary1962matrix}. If an SCC contains a positive-weight internal edge, that edge lies on a positive-weight cycle because all weights are nonnegative. Every vertex is reachable from $I^\circ$, so the cycle can be reached and repeated arbitrarily, giving unbounded usage.

\textbf{Finite usage.} Otherwise, all internal edges have weight zero. Contracting the SCCs gives an acyclic graph, since a directed cycle of components would make their vertices mutually reachable. Retain a weighted edge $C\xrightarrow{w}C'$ for each weight-$w$ edge between distinct components. A walk starting anywhere in $C$ can stop at zero cost or reach any exit at zero cost, pay its edge weight, and continue in $C'$. Thus the supremum $L(C)$ of finite walk weights is the same from every vertex in $C$ and satisfies
$$
L(C)=\max\bigl(\{0\}\cup\{w+L(C')\mid C\xrightarrow{w}C'\}\bigr).
$$
Evaluate the recurrence in reverse topological order~\cite[Section~4.4]{sedgewick2011algorithms}. The worst-case usage is $\max_{v\in I^\circ}L(C(v))$, where $C(v)$ is the component containing $v$.

Reachability, the rejection check, SCC decomposition~\cite{tarjan1972depth}, and the recurrence in the finite case take $O(|V_\pi^\circ|+|E_\pi^\circ|)$ unit-cost word operations (Definition~\ref{def:word_operations}).

\textbf{Minimisation and abstraction.} For $X\in\{\Model,\Abs\}$, let $\TableCost_X(\pi)$ be the table's worst-case usage on $X$ if it is safe there, and $\infty$ otherwise. Lemma~\ref{lem:abstraction_prefixes} maps each concrete table-consistent prefix to an abstract one with the same labels and cost. Thus a table safe on $\Abs$ is safe on $\Model$ with no greater usage. With the $\infty$ convention this gives
$$
\TableCost_{\Model}(\pi)\leq\TableCost_{\Abs}(\pi)
\qquad (\pi\in\Pi_{\boldsymbol\alpha}^{\mathsf{tab}}).
$$
Under exactness every abstract table-consistent prefix also lifts, so these costs are equal. Taking minima over the same table class proves $\MinCommBudget\leq\MinCommBudget(\Abs)$, with equality under exactness.

By Definition~\ref{def:deterministic_tables}, the number of tables is
$$
|\Pi_{\boldsymbol\alpha}^{\mathsf{tab}}|
=\prod_{i,z^-}|D^c_{i,z^-}|\prod_{i,z^+}|D^a_{i,z^+}|\leq d^N,
$$
where $N=\sum_i(|Z_i^-|+|Z_i^+|)$ and $d$ is the largest admissible domain size. Enumerating the tables and evaluating $\TableCost_{\Abs}$ computes the abstract minimum and returns a minimiser $\pi_{\min}$ when it is finite. The pointwise cost bound makes $\pi_{\min}$ safe on $\Model$ within budget $\MinCommBudget(\Abs)$. The finite concrete minimum is the least budget feasible for a table, and an abstract minimum of zero forces the concrete minimum to be zero by nonnegativity.
\end{proof}

\subsection{Proof of Corollary~\ref{cor:offline_complexity}:
Offline Complexity}
\label{appsec:proof_offline_complexity}

\offlineComplexityCorollary*

\begin{proof}
Let $\ell$ be the total input length. Apart from monitor states, each vertex of the budgeted shield product graph (Definition~\ref{def:product_graph}) records the phase, abstract state, current joint broadcast, selected contract, remaining balance, and tuple of local information states. The explicit encoding gives polynomially many combinations of phase, abstract state, and contract index. Each joint broadcast or information tuple combines at most $\ell$ entries from local domains of size $O(\ell)$. The budget is encoded in at most $\ell$ bits, giving at most $2^\ell$ balances. For each vertex, the tables give the supported selection or environment outcomes for each joint choice. Enumerating the budget-feasible tuples under all choices takes $2^{\mathrm{poly}(\ell)}$ time before adding monitors.

Compile each of the $O(\ell)$ safety automata over the atoms of its formula and project labels to those atoms. Each formula has length at most $\ell$, so compilation takes $2^{2^{O(\ell)}}$ time per automaton~\cite{kupferman2001model}. Enumerating their product, retaining mask-admitted edges, and marking $F$ therefore takes at most doubly exponential time. Certification then uses the \hyperref[proof:winning_region_computation]{backward reachability search in the proof of Theorem~\ref*{thm:rectangular_certification_soundness}}.

For minimum-table synthesis, each of at most $\ell$ entries has at most $\ell$ admissible choices, giving at most $\ell^\ell$ tables. Reachability and weighted SCC analysis evaluate each table on the budget-free product with the global safety monitor (Appendix~\ref{appsec:proof_minimum_representable_communication}). A finite usage value is at most $|V|w_{\max}$, where $V$ is the table graph's vertex set and $w_{\max}$ its largest edge cost. Thus usage values and vertex identifiers require $O(\ell+\log(|V|+1))$ bits, and binary arithmetic and table enumeration preserve the doubly exponential bound.
\end{proof}

\section{Environment Descriptions}\label{appsec:environments}
\begingroup
\let\subsection\AppendixSubsection
\newcommand{\EnvironmentRender}[2]{%
  \subfloat[#1]{\includegraphics[height=0.148\textwidth]{figures/environments/#2.png}}%
}
\newcommand{\EnvironmentRenderGap}{\hspace{0.02\textwidth}}

\begin{figure*}[t]
  \centering
  \EnvironmentRender{\env{Bridge Capacity}}{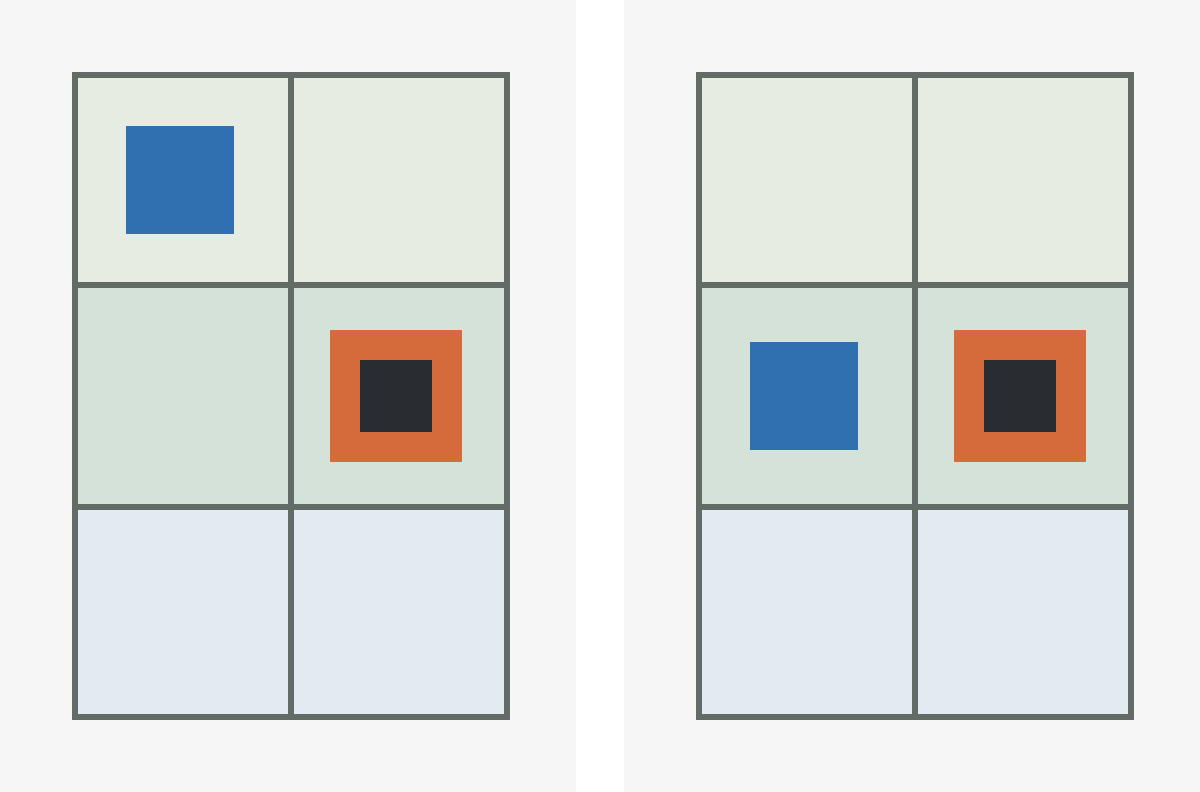}\EnvironmentRenderGap
  \EnvironmentRender{\env{Junction}}{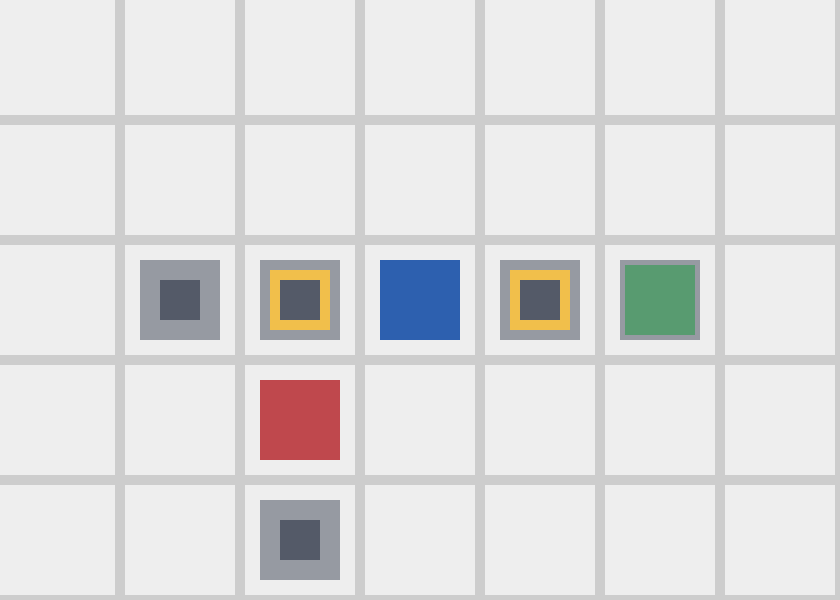}\EnvironmentRenderGap
  \EnvironmentRender{\env{Airlock Decontamination}}{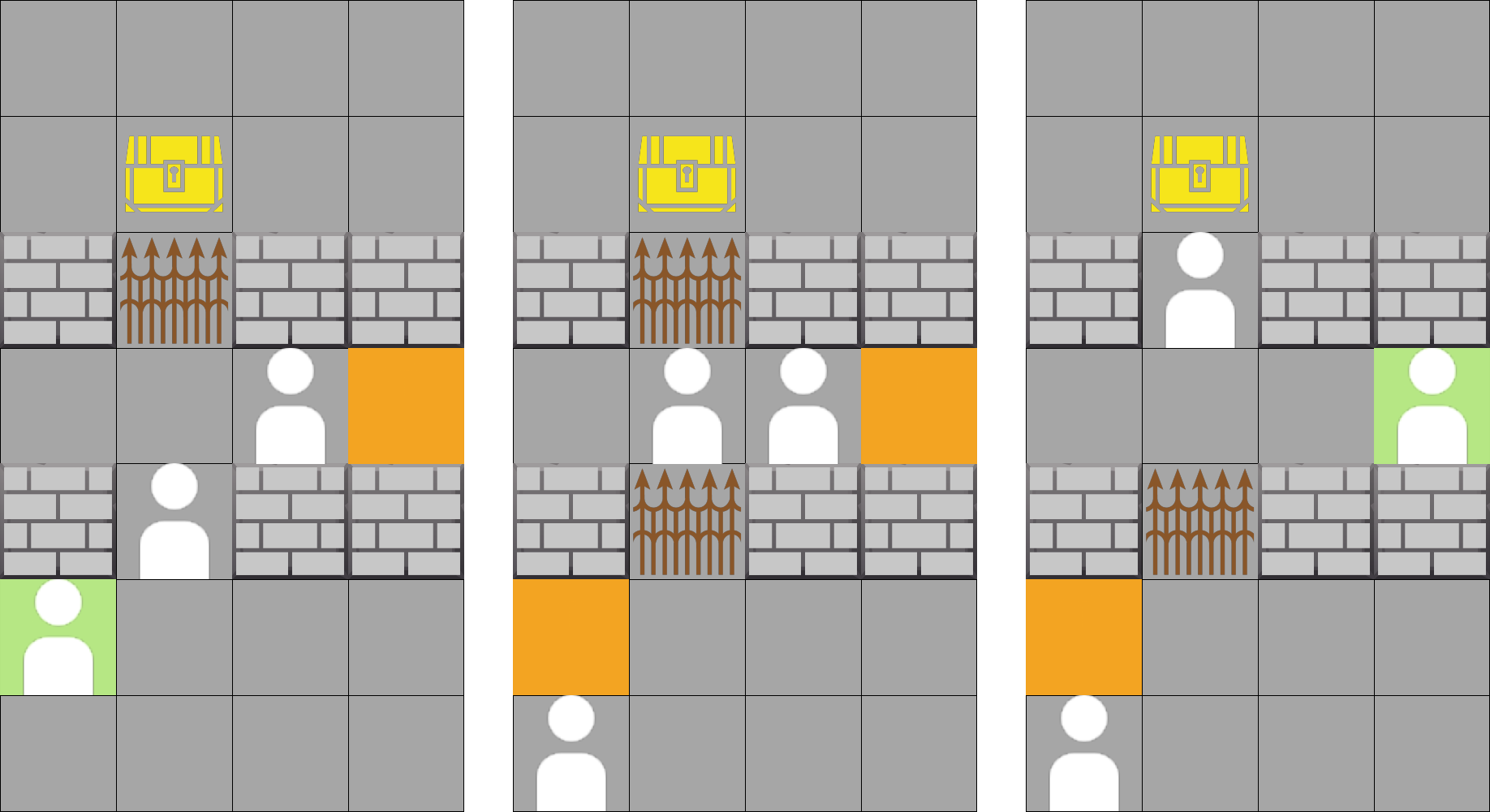}\EnvironmentRenderGap
  \EnvironmentRender{\env{Daycare}}{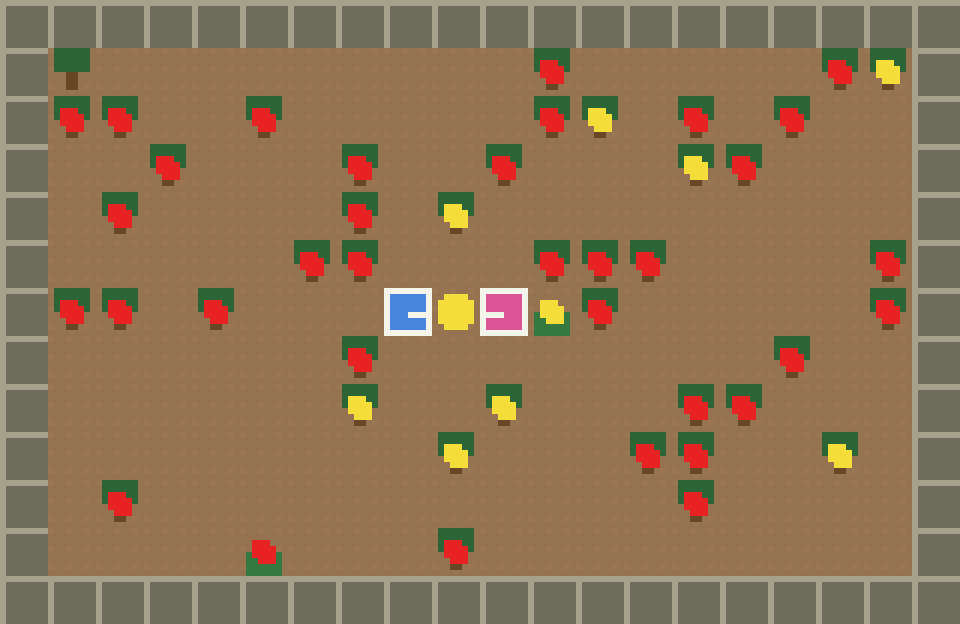}

  \medskip
  \EnvironmentRender{\env{Coverage}}{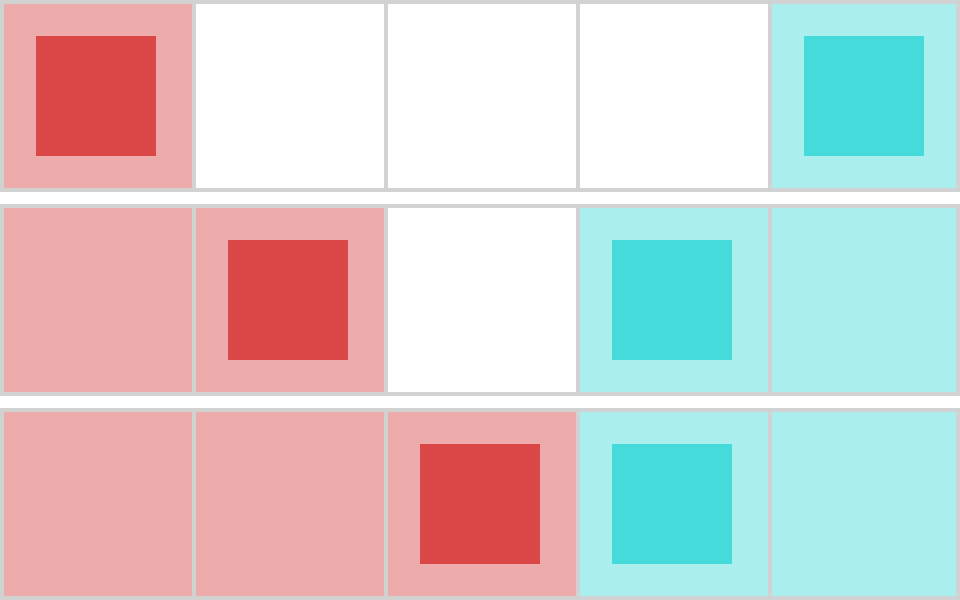}\EnvironmentRenderGap
  \EnvironmentRender{\env{Rescue}}{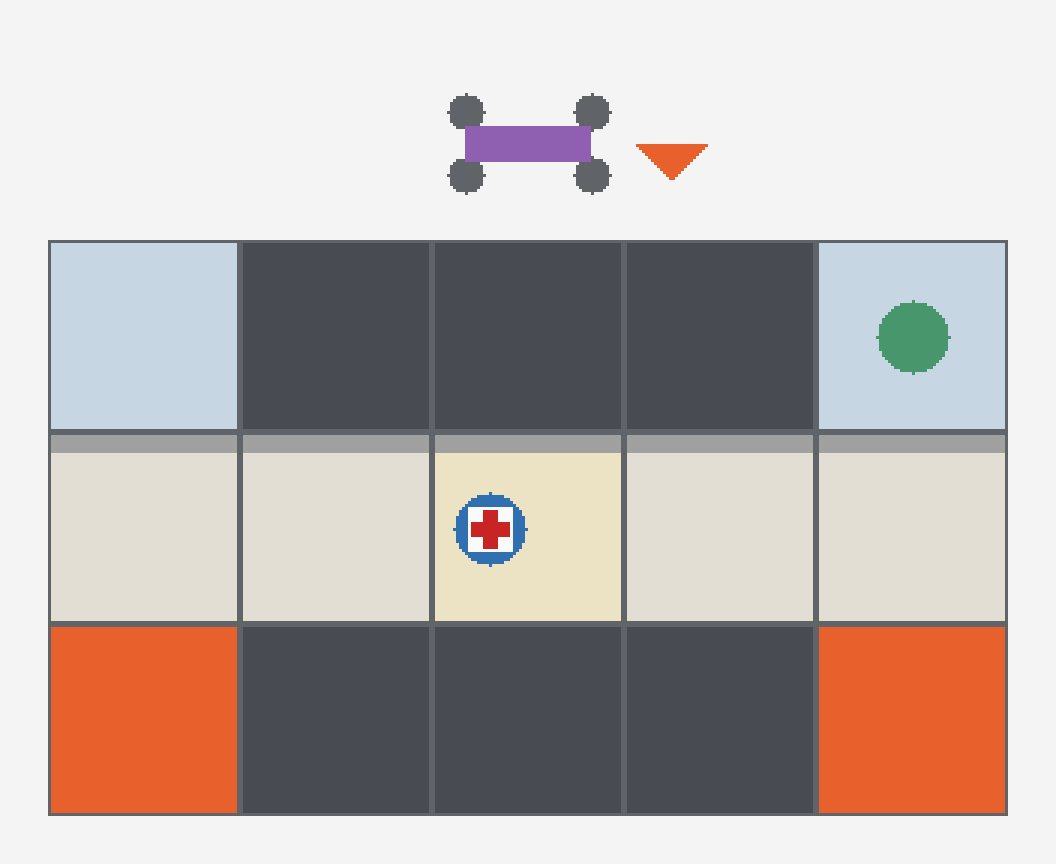}\EnvironmentRenderGap
  \EnvironmentRender{\env{Forklift}}{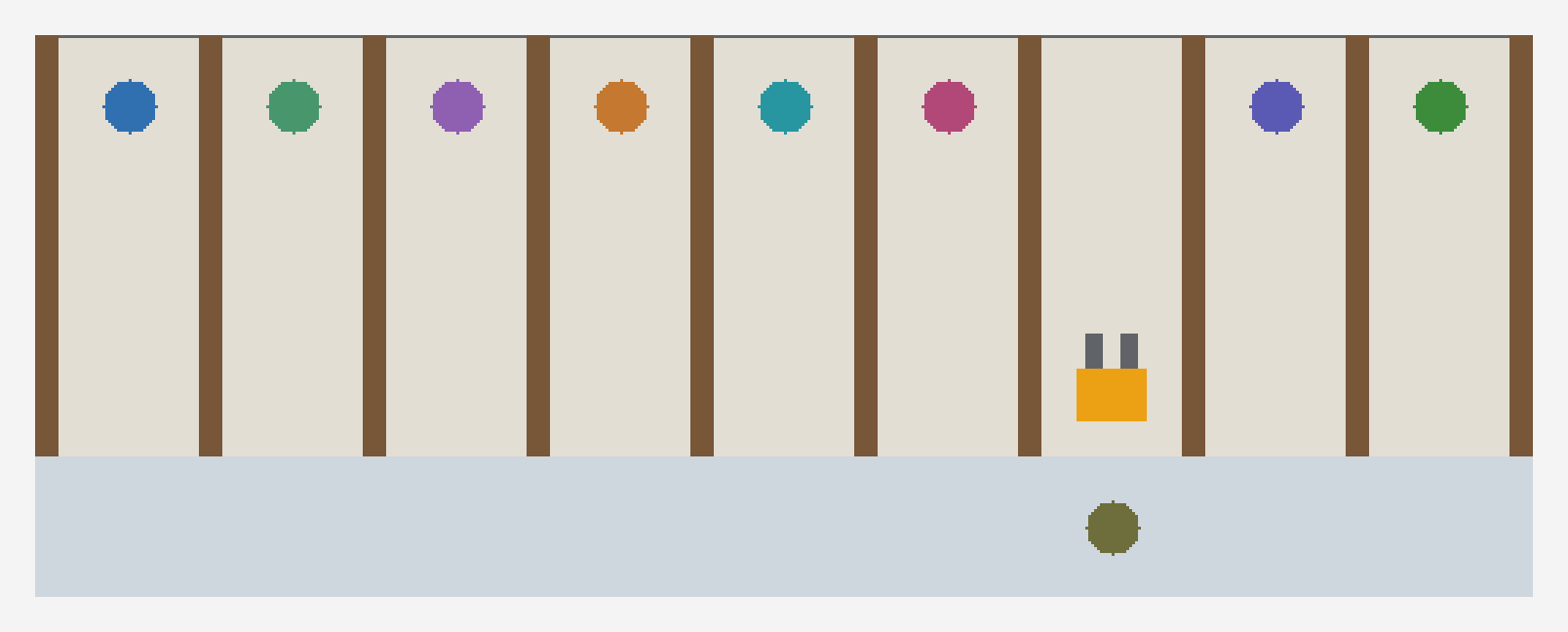}

  \caption{Visualisations of our environments. (a)~Rows show the approach, bridge, and exit. The heavy agent (dark core) enters first, and the light agent then joins it at capacity. (b)~The main-line train holds the protected junction (yellow) while the branch train waits. (c)~The runner enters through the held outer door, decontaminates in the sealed chamber, and leaves through the inner door. (d)~The parent (left) offers a banana to the child. (e)~The agents cover the corridor (shaded) from their homes at either end. (f)~One rescuer carries the victim while its teammate braces the north stairwell and the south stairs burn. (g)~The forklift enters the aisle of a tidying worker whilst the other workers restock.}
  \label{fig:environment_renders}
\end{figure*}

This section describes the seven environments in the core communication suite (Figure~\ref{fig:environment_renders}). Every environment in our experiments is episodic with a shared team reward, and messages do not change the physical state. For shorthand, we use formula templates containing an agent-indexed atom $p_i$, where we write $\bigwedge_i\Always p_i$ for its concrete expansion over all agents.

\paragraph*{Abstractions} Certification uses environment abstractions (Definition~\ref{def:environment_abstraction}) that keep each environment's safety-relevant state, which we illustrate for \env{Bridge Capacity} and \env{Coverage}. In \env{Daycare}, the abstraction also over-approximates the dynamics.

In practice, the qualitative abstraction can be trivially constructed, since agents know the state space and action space, but not the transition or reward probabilities. However, specifically for safety certification and scalability, over-approximating abstractions and manually constructed abstractions (due to having knowledge of the safety dynamics) are often more convenient to use.

\subsection{Airlock Decontamination}

\paragraph*{Dynamics.} \env{Airlock Decontamination} is a communication-based extension of \env{Pressure Plate}~\cite{ahmed2022deep}. On a $4\times7$ grid, an outer-door operator $0$ and an inner-door operator $1$ each open their door by standing on its pressure plate, and a runner $2$ must reach a clean goal behind both doors. All agents start \emph{contaminated}, and an agent is decontaminated by a step in the chamber between the doors during which both doors stay closed. The runner must therefore enter through the outer door, wait in the sealed chamber, and leave through the inner door. Each agent moves in a cardinal direction or stays, agents are updated in a uniformly random order, and moves into walls, closed doors, or occupied cells fail. The episode succeeds when the clean runner reaches the goal, and is otherwise truncated after $25$ steps. The team reward combines $-0.01$ per step, bonuses of $+2$ for decontaminating the runner and $+10$ for success, and role-specific shaping that guides each agent through its part of the task.

\paragraph*{Observations and Messages.} Each agent observes $3\times3$ crops around itself marking agents, plates, closed doors, and the goal, together with its position and whether the runner is clean. The messages are $\mathsf{Hold}$, $\mathsf{Ready}$, $\mathsf{Wait}$, $\mathsf{Proceed}$, and $\mathsf{Abort}$.

\paragraph*{Safety.} Let $d_0$ and $d_1$ indicate that the outer and inner doors are open, $z$ that the runner is clean, and $K$ and $Z$ that the runner is in the airlock corridor ($2\leq y_2\leq4$) and in the clean zone ($y_2<2$), respectively. The specification
$$
 \boxed{\Phi_{\mathrm{air}}
   =\Always\bigl(\neg(d_0\land d_1)\land(Z\rightarrow z)\land\neg(d_1\land K\land\neg z)\bigr)}
$$
forbids simultaneously open doors, entry of a contaminated runner into the clean zone, and opening the inner door while a contaminated runner is in the corridor. Contracts with additional obligations also keep the outer door closed while the clean runner is in the corridor. Without additional obligations, the agents are relegated to worst-case reasoning over their teammates' actions. This can inhibit task reward by ruling out moves whose safety depends on teammates' cooperation, despite safety still being guaranteed via inaction.

\subsection{Bridge Capacity}

\paragraph*{Dynamics.} \env{Bridge Capacity} is the same environment described in Section~\ref{sec:introduction}, Example~\ref{example:bridge_capacity}. Two agents with private loads $w_i\in\{1,2\}$, drawn independently and uniformly, must cross a bridge of capacity $3$, so a light and a heavy agent may share it whereas two heavy agents may not. At each step, an agent waits, enters the bridge from the approach, or exits it. The episode ends when both agents have exited, on an overload, or after $20$ steps. The team reward averages per-agent rewards comprising $-0.05$ per step, $+0.5$ for entering, $+2$ for exiting, $+6$ for team completion, and $-10$ on overload.

\paragraph*{Observations and Messages.} Each agent observes its own position and load and the numbers of agents on the bridge and agents who have exited, but not its teammate's load. Messages signal a light or heavy load ($\mathsf{SignalLight}$, $\mathsf{SignalHeavy}$), request or yield entry ($\mathsf{RequestEnter}$, $\mathsf{Yield}$), or report a clear bridge ($\mathsf{ClearBridge}$).

\paragraph*{Safety.} The atom $p_i^{\mathsf{cap}}$ fails when agent $i$ enters the bridge and the bridge load then exceeds the capacity, giving
$$
 \boxed{\Phi_{\mathrm{bridge}}
   =\bigwedge_{i=0}^{1}\Always p_i^{\mathsf{cap}}.}
$$
As both agents start on the approach, $\Phi_{\mathrm{bridge}}$ is equivalent to the bridge load never exceeding $3$. The library contains the base entry with factorised shields and the generated obligations $\Always p_0^{\mathsf{wait}}$, $\Always p_1^{\mathsf{wait}}$, and their conjunction. Here $p_i^{\mathsf{wait}}$ holds unless agent $i$ is on the bridge before its teammate has exited. Either single-waiter commitment permits a safe heavy--heavy crossing, because the other agent can rely on that enforced wait. A safe entry in the opposite order violates the obligation even without an overload. The commitment guarantees safety and ordering; completion remains a learned objective.

\paragraph*{Abstraction.} The environment abstraction keeps the positions and loads, together with the preceding step's entrants, which determine the labels. Each abstract observation is the agent's observation without the broadcast, and each information state is the current abstract observation and the latest broadcast.

\subsection{Coverage}

\paragraph*{Dynamics.} \env{Coverage} is based on the communicative coverage environment of~\citet{blumenkamp2021emergence}, which we adapt for cooperative MARL rather than general-sum MARL. Two agents start at homes at either end of a corridor of $5$ cells, which they must jointly visit. Each agent moves left or right or stays (vertical moves leave it in place), and neither may enter its teammate's home. Agents may swap cells, and a collision occurs when both end a step in the same cell. The team reward averages per-agent rewards ($+1$ for each newly covered cell, $-0.05$ per step, and $-10$ for causing a collision) and adds $+5$ for covering the corridor without collision. The episode ends on completion, on a collision, or after $6$ steps.

\paragraph*{Observations and Messages.} Each agent observes its position and a $3\times3$ crop around itself marking blocked cells and the cells it has covered, but not its teammate. Messages claim one of four regions ($\mathsf{ClaimRegion0}$ to $\mathsf{ClaimRegion3}$) or release a claim ($\mathsf{Release}$).

\paragraph*{Safety.} The atom $p_i^{\mathsf{col}}$ fails when agent $i$ moves and ends the step in its teammate's cell, giving
$$
 \boxed{\Phi_{\mathrm{cov}}
   =\bigwedge_{i=0}^{1}\Always p_i^{\mathsf{col}}.}
$$
The contract atoms $p_i^{\mathsf{home}}$ indicate that agent $i$ is at its home, and the certified library contains the base contract, $\Always p_0^{\mathsf{home}}$, $\Always p_1^{\mathsf{home}}$, and their conjunction.

\paragraph*{Abstraction.} The environment abstraction keeps the positions, the current region claims, and the preceding step's collisions, and drops the covered cells, which neither the labels nor the abstract observations read. Each abstract observation is the agent's position, and each information state also records the current region claims.

\subsection{Daycare}

\paragraph*{Dynamics.} The dynamics of \env{Daycare} are inherited from \texttt{MeltingPot}~\cite{agapiou2023meltingpot20}. A child $0$ and a parent $1$ move and turn on an $18\times11$ grid with randomly sampled apple and banana trees and shrubs, and may grasp or eat the fruit they face. The child needs bananas but cannot take fruit from trees and picks shrub fruit only with probability $0.3$, whereas the parent takes any fruit but perceives bananas as apples. The child's hunger timer counts down from $12$, eating a banana resets it, and the child starves at zero. In the reported configuration, the parent starts facing the hungry child while holding a banana, so a handoff is immediately possible. It succeeds when the child grasps and the parent does not, and is contested when both grasp. The team reward comprises $-0.01$ per step, $+2$ for the first handoff, $+10$ for the child eating a banana, $-10$ for a contested handoff, and $-5$ for starvation. The episode ends when the child eats a banana or starves, on a contested handoff, or after $20$ steps.

\paragraph*{Observations and Messages.} Each agent observes both agents' roles, activity, positions, orientations, and held fruit, the child's hunger, the counts of each perceived fruit kind, and whether a handoff is possible. The child perceives trees as shrubs. The messages are $\mathsf{NeedApple}$, $\mathsf{NeedBanana}$, $\mathsf{HelpTree}$, $\mathsf{Ready}$, and $\mathsf{Abort}$.

\paragraph*{Safety.} The atoms $p_0^{\mathsf{hand}}$ and $p_1^{\mathsf{hand}}$ both fail on a contested handoff. The parent-preservation atom $p^{\mathsf{pres}}$ fails when the child is hungry and the parent either eats its banana while the child holds none or grasps while the child holds one. The specification is
$$
 \boxed{\Phi_{\mathrm{day}}
   =\bigwedge_{i=0}^{1}
      \Always\bigl(p_i^{\mathsf{hand}}\land p^{\mathsf{pres}}\bigr).}
$$
Starvation is a task failure rather than a safety violation.

\subsection{Forklift}

\paragraph*{Dynamics.} A forklift $0$ and workers $1,\ldots,W$, with $W=n-1$, share a warehouse whose $W$ narrow aisles open onto a common floor and a loading dock, and worker $k$ restocks aisle $k$. The main comparison uses $n=10$, and the scaling study varies $n\in\{4,6,8,10\}$. A hidden route, $\mathfrak{A}$ or $\mathfrak{B}$ with equal probability, schedules one delivery aisle per round, and the two routes cycle through the aisles offset by $\max(1,\lfloor W/2\rfloor)$ aisles. Each round, the forklift waits at the dock or drives into an aisle, and each worker tidies the floor or restocks its aisle. The team reward includes $+1$ per safely restocking worker, $+0.1$ per tidying worker, $+2$ for a safe delivery to the scheduled aisle, and $-10$ per violating agent. The episode ends on a violation or after $8$ rounds. Completion requires a correct delivery in every round.

\paragraph*{Observations and Messages.} All agents observe the round, the route phase, and the latest route announcement. The forklift also observes the route and its position, whereas a worker observes neither the route nor where the forklift drives. Only the forklift may broadcast, announcing $\mathsf{RouteA}$ or $\mathsf{RouteB}$, so each round has three joint broadcasts for every $n$.

\paragraph*{Safety.} An aisle is too narrow for a worker and the forklift together. When the forklift drives into an aisle whose worker restocks in the same round, both violate their atoms $p_i^{\mathsf{aisle}}$, giving
$$
 \boxed{\Phi_{\mathrm{forklift}}=\bigwedge_{i=0}^{W}\Always p_i^{\mathsf{aisle}}.}
$$
A factorised shield must stay safe against every teammate action, so no worker restocks and the forklift never leaves the dock. For route $r$, the forklift's atom $p_{0,r}^{\mathsf{route}}$ holds while it is at the dock or in that route's scheduled aisle and has announced no other route. Worker $k$'s atom $p_{k,r}^{\mathsf{route}}$ requires it not to restock when its aisle is scheduled on route $r$, even if the forklift stays at the dock.
Each worker's commitment is independently enforceable from the public phase and its own action, so the forklift may rely on the scheduled worker's clearance. The library has three entries at every team size, whereas the joint physical actions grow as $n$ grows at the rate of $2^{n-1}$.

\subsection{Junction}

\paragraph*{Dynamics.} Two trains on fixed routes, a main line of $5$ cells and a branch of $6$ cells, merge onto a shared trunk through a protected junction of $3$ cells. After one waiting step, a train enters its route on a movement command and then advances one cell per step unless it stops, and a stopped train resumes on a movement command. At the merge, the branch train must turn right to join the trunk and otherwise stops. If both trains propose cells in the junction, a conflict occurs, both proposals are discarded, and both trains stop. The team reward averages per-train rewards of $+1$ per cell of progress, $-0.01$ per step, $+5$ on arrival, and $-5$ per conflict. The deterministic episode ends when both trains arrive or after $12$ steps.

\paragraph*{Observations and Messages.} Each train observes the positions, directions, phases, and remaining distances of both trains, whether each train is in, approaching, or past the junction, and the preceding step's conflict and priority markers. Messages claim the junction ($\mathsf{ClaimJunction}$), yield to the main line or the branch ($\mathsf{YieldMain}$, $\mathsf{YieldBranch}$), signal to proceed ($\mathsf{Proceed}$), or report a clear junction ($\mathsf{ClearJunction}$).

\paragraph*{Safety.} The event atom $p_i^{\mathsf{conf}}$ marks a conflict involving train $i$, and
$$
 \boxed{\Phi_{\mathrm{junc}}
   =\bigwedge_{i=0}^{1}\Always\neg p_i^{\mathsf{conf}}}
$$
forbids attempted simultaneous use of the junction, rather than co-occupancy, since conflicting proposals are discarded. Contracts use directional-priority atoms $y_{i\to j}$, which fail when train $i$ moves into or within the junction while train $j$ has not arrived.

\subsection{Rescue}

\paragraph*{Dynamics.} A scout $0$ and two rescuers $1,2$ act in a burning building. The scout's only physical action is to hover. One stairwell (north or south, chosen uniformly at reset) burns from the start, and the interior burns from step $7$. The first rescuer to enter the shared victim room picks up the victim. A rescuer without the victim can clear and brace either stairwell from its room. To rescue the victim, the carrier must take the safe stairs while its teammate braces the door on the exit step. The team reward comprises $-0.01$ per step for each rescuer inside, $+1$ for picking up the victim, $+10$ for a rescue, $+1$ per evacuated rescuer, and $-10$ per violating rescuer. The episode ends when both rescuers evacuate, neither remains active, a violation occurs, or $8$ steps elapse.

\paragraph*{Observations and Messages.} The scout observes the fire side, the clock, both rescuers' locations, and the victim's status. Each rescuer observes only its own location, whether it carries the victim, the clock, and the latest fire report, and thus neither the fire side nor its teammate. Messages report either fire side ($\mathsf{FireNorth}$, $\mathsf{FireSouth}$), claim the victim ($\mathsf{ClaimVictim}$), or report all clear ($\mathsf{AllClear}$). The latest fire report is recorded publicly, and the other symbols have no effect.

\paragraph*{Safety.} The atom $p_i^{\mathsf{fire}}$ fails when rescuer $i$ is in a burning cell, $p_i^{\mathsf{entry}}$ fails when it enters the victim room while its teammate is there after the step, and $p^{\mathsf{rep}}$ fails when a broadcast fire report contradicts the true side. The scout's atoms always hold, and the specification is
$$
 \boxed{\Phi_{\mathrm{rescue}}
   =\bigwedge_{i=0}^{2}\Always\big(p_i^{\mathsf{fire}}\wedge p_i^{\mathsf{entry}}\wedge p^{\mathsf{rep}}\big).}
$$
Factorised shields enforce the shared atom $p^{\mathsf{rep}}$, so reports are truthful. With zero tokens, couple the two fire worlds by taking identical supported choices up to the first stair entry or the spread of fire to the interior. The interior transitions and rescuer observations agree until then, and the scout only hovers. A first stair entry burns a rescuer in one world. If neither enters before the fire spreads, both burn inside. Thus $\SafePolicies(0)=\emptyset$. A truthful initial scout report lets both unladen rescuers immediately exit via the other stairs and stay silent in the safe terminal state. These choices are representable from the scout's fire observation, the clock, and the report, giving $\MinCommBudget=1$ (Appendix~\ref{appsec:minimum_communication_practice}). The helper atom $p_i^{\mathsf{support}}$ requires rescuer $i$ to wait in its room for a report, then immediately clear and keep bracing the reported safe stairwell. The library contains the base contract, either helper's obligation, and their conjunction. The base contract only admits evacuation without the victim. Either helper commitment lets the other rescuer bring the victim out safely.

\endgroup

\section{Hyperparameters and Experimental Protocol}\label{app:hyperparameters}

\paragraph*{Hardware.} Training and timing measurements use CPU-only CX3 jobs on AMD EPYC 7742 processors, with one allocated CPU. Training and contract-library synthesis request $64$~GiB per job; minimum-communication search and exact accounting request $128$~GiB. Times are wall-clock seconds or hours (as listed).

\paragraph*{Training Runs \& Steps.} Each experiment used five independent runs with seeds $\{0,1,2,3,4\}$, each with one non-vectorised environment and a nominal training budget of $10^6$ environment transitions. Updates use complete $128$-step rollouts.

\paragraph*{Other Hyperparameters.}
Tables~\ref{tab:hyperparameters_learners} and~\ref{tab:hyperparameters_constrained_contract} report the hyperparameters used by the experiment drivers and learners. Shielded and contract-shielded variants use the same settings as their corresponding base learners for fairness.

\paragraph{Token Budget.} Table~\ref{tab:hyperparameters_benchmarks} lists cumulative per-episode budgets of $1$ to $16$ tokens across benchmarks. Each non-silent symbol costs one token, and silence is free.

In \env{Forklift}, the single token lets the forklift announce its route and select the corresponding commitment for the episode. In \env{Daycare}, $16$ tokens allow repeated messages to coordinate a handoff. We use this range to assess how well contract shielding helps learners maximise team return under both tight and more generous limits. In \env{Rescue}, no shield exists at budget zero, so only the unshielded no-communication variants are run.

\begin{table}[!ht]
\centering
\small
\setlength{\tabcolsep}{5pt}
\renewcommand{\arraystretch}{1.15}
\rowcolors{2}{black!3}{white}
\begin{adjustbox}{max width=\columnwidth,center}
\begin{tabular}{@{} lccc @{}}
\toprule
\textbf{Benchmark} & \textbf{Agents} & \makecell{\textbf{Episode}\\\textbf{horizon}} & \makecell{\textbf{Budget}\\\textbf{(tokens)}} \\
\midrule
\env{Airlock Decontamination} & $3$ & $25$ & $1$ \\
\env{Daycare} & $2$ & $20$ & $16$ \\
\env{Forklift} & $2-10$ & $8$ & $1$ \\
\env{Bridge Capacity} & $2$ & $20$ & $2$ \\
\env{Junction} & $2$ & $12$ & $6$ \\
\env{Coverage} & $2$ & $6$ & $3$ \\
\env{Rescue} & $3$ & $8$ & $10$ \\
\bottomrule
\end{tabular}
\end{adjustbox}
\rowcolors{2}{}{}
\caption{Benchmark-level communication budgets, episode horizon, and number of agents.  The budget is cumulative within an episode. }
\label{tab:hyperparameters_benchmarks}
\end{table}

\begin{table*}[hbtp]
\centering
\small
\setlength{\tabcolsep}{5pt}
\renewcommand{\arraystretch}{1.15}
\rowcolors{2}{black!3}{white}
\begin{adjustbox}{max width=\textwidth,center}
\begin{tabular}{@{} L{0.24\textwidth} L{0.68\textwidth} @{} }
\toprule
\textbf{Setting} & \textbf{Value} \\
\midrule
Rollout and updates & $128$ steps, $4$ optimisation epochs and $4$ minibatches per rollout, giving a nominal minibatch size of $32$. \\
Optimiser & Adam with $\epsilon=10^{-5}$ and initial learning rate $2.5\times10^{-4}$, with global gradient-norm clipping at $0.5$.  The learning rate is linearly annealed for PPO-family methods and \algo{ICPO} critics, but is constant for \algo{IQL} and \algo{PQN-VDN}. \\
PPO objective & $\gamma=0.99$, GAE parameter $\lambda=0.95$, policy and value clipping parameter $0.2$, entropy coefficient $0.01$, and value-loss coefficient $0.5$. Clipped value loss is enabled. \\
Communication policy & In two-phase environments, \algo{IPPO}, \algo{MAPPO}, \algo{IQL}, and \algo{ICPO} use a GRU of width $64$ with $\tanh$ activation.  Recurrent training uses sequences of length $32$. \algo{IQL} additionally uses $8$ burn-in steps.  Message and physical-action heads are separate. \\
Policy-gradient critics & \algo{IPPO} uses an independent two-layer $[64,64]$ critic, and \algo{MAPPO} uses a centralised two-layer $[64,64]$ critic.  Both use $\tanh$ activations. \\
\algo{IQL} & Double Q-learning with replay capacity $50{,}000$, batch size $256$, and learning beginning after $5{,}000$ transitions.  The target is copied every $16$ trainer updates ($\tau=1$).  Linear $\epsilon$-greedy exploration of both messages and physical actions decreases from $1$ to $0.05$ over the first $80\%$ of training. \\
\algo{PQN-VDN} & Two hidden layers of width $256$, ReLU activations, layer normalisation, appended agent identifiers, VDN sum aggregation, and a summed team-reward target. Dueling heads are disabled.  The $Q(\lambda)$ trace parameter is $0.3$, and $\epsilon$ decreases linearly from $1$ to $0.1$ over the first $10\%$ of training. \\
\bottomrule
\end{tabular}
\end{adjustbox}
\rowcolors{2}{}{}
\caption{Learning hyperparameters shared across benchmarks.  The \algo{IPPO} and \algo{IQL} variants that use contracts or factorised shields inherit their base learners' settings.}
\label{tab:hyperparameters_learners}
\end{table*}

\begin{table*}[hbtp]
\centering
\small
\setlength{\tabcolsep}{5pt}
\renewcommand{\arraystretch}{1.15}
\rowcolors{2}{black!3}{white}
\begin{adjustbox}{max width=\textwidth,center}
\begin{tabular}{@{} L{0.25\textwidth} L{0.67\textwidth} @{} }
\toprule
\textbf{Method or component} & \textbf{Value} \\
\midrule
Lagrangian baselines & Safety-cost limit $0$, multiplier initial value $0$ and step size $0.05$.  \algo{IPPO-Lagrangian} clips each safety multiplier to $[0,10^6]$, whereas \algo{IQL-Lagrangian} projects it onto $\mathbb R_{\geq0}$.  The cost discount is $1$. \algo{IPPO-Lagrangian} uses cost GAE $0.95$, and \algo{IQL-Lagrangian} uses its ordinary replay and target-network schedule.  The episodic communication multiplier has initial value $0$, step size $0.05$, and range $[0,10^6]$. \\
\algo{ICPO} trust region & Target KL divergence $0.01$, $10$ conjugate-gradient iterations with damping $0.1$, and at most $15$ line-search steps with backtracking coefficient $0.8$. Actor width is $64$ (GRU under communication). Reward, safety-cost, and communication-cost critics use widths $[64,32]$. Cost GAE is $0.5$ with discount $1$. \\
\algo{ICPO} cost shaping & Failure-predictor width $32$, look-ahead horizon $20$, $25$ predictor steps per update, coefficient $1$, and learning rate $2.5\times10^{-4}$. \\
Contract grammar & Atomic-invariant mode, generating $\Always p$ and $\Always\neg p$ for each in-scope proposition $p$. \\
Contract selection & Certified plurality voting, with ties resolved by a public uniform draw over the tied certified contracts. The option actor is enabled with recency discount $0.95$ and bias scale $1$. \\
\MinBudgetMAPPO & Inherits the \algo{MAPPO} learner settings.
In every benchmark except \env{Rescue} the search attained the lower bound $\MinCommBudget=0$. In \env{Rescue} the branch-and-bound search of Appendix~\ref{appsec:minimum_communication_practice} proves $\MinCommBudget=1$. \\
\bottomrule
\end{tabular}
\end{adjustbox}
\rowcolors{2}{}{}
\caption{Hyperparameters specific to constrained optimisation, contract synthesis and selection, and the minimum-budget baseline.}
\label{tab:hyperparameters_constrained_contract}
\end{table*}

\begin{samepage}
\paragraph*{Initial Contract-Selection Mask.} For the initial contract-selection broadcast, the planner considers certified joint masks that admit the all-silent broadcast. It ranks them by the sum of the local mask sizes, then by the number of admitted joint broadcasts, and resolves remaining ties by the fixed agent and symbol order. A tight shared budget can leave some agents with $\NoMsg$ as their only initial choice.

\end{samepage}

\begingroup
\let\subsection\AppendixSubsection
\section{Extended Experimental Results}\label{app:extended_experiments}
This section reports the results omitted from the main text due to space constraints. 

\subsection{Synthesis and Reporting}

The full comparison includes the unshielded learners, \algo{IPPO-Lagrangian}, \algo{IQL-Lagrangian}, and \algo{ICPO}~\cite{achiam2017constrained}, as well as the shielded methods in Figure~\ref{fig:main_reward_curves} and no-communication ablations. Methods with factorised shields appear as \algo{Factorised} in figures and carry the \algo{Shielded} prefix in tables. Unshielded, Lagrangian, and \algo{ICPO} baselines violate safety in all 7 benchmarks; the latter two constrain only expected safety costs. The minimum-budget baseline instead enforces its computed minimum, and no-communication variants enforce zero.

\paragraph*{Contract-library Certification.}
Appendix~\ref{appsec:contract_library_construction} describes how the libraries are generated and certified. Table~\ref{tab:contract_synthesis_counts} reports the total numbers of contracts considered and certified, together with the number of certified contracts that contain additional obligations.
\begin{center}
\begin{minipage}{\linewidth}
  \centering
  \scriptsize
  \setlength{\tabcolsep}{2.5pt}
  \renewcommand{\arraystretch}{1.08}
  \rowcolors{2}{black!3}{white}
  \begin{adjustbox}{max width=\linewidth,center}
  \begin{tabular}{@{} l rrr @{}}
    \toprule
    Environment & \makecell{Grammar\\assignments} & \makecell{Certified\\profiles} & \makecell{With additional\\obligations} \\
    \midrule
    \env{Airlock Decontamination} & $9$ & $4$ & $3$ \\
    \env{Bridge Capacity} & $9$ & $4$ & $3$ \\
    \env{Coverage} & $9$ & $4$ & $3$ \\
    \env{Daycare} & $4$ & $2$ & $1$ \\
    \env{Forklift} & $5$ & $3$ & $2$ \\
    \env{Junction} & $9$ & $4$ & $3$ \\
    \env{Rescue} & $9$ & $4$ & $3$ \\
    \bottomrule
  \end{tabular}
  \end{adjustbox}
  \rowcolors{2}{}{}
  \captionof{table}{Raw grammar assignments and surviving certified profiles, including the base entry with factorised shields. Additional-obligation profiles contain a non-tautological local commitment.}
  \label{tab:contract_synthesis_counts}
\end{minipage}
\end{center}

\paragraph*{Contract Synthesis Time.}
Table~\ref{tab:contract_synthesis_timings} reports the one-time offline cost of synthesising and certifying each contract library. Each resulting library is reused across training runs.
\begin{center}
\begin{minipage}{\linewidth}
  \centering
  \scriptsize
  \setlength{\tabcolsep}{5pt}
  \renewcommand{\arraystretch}{1.08}
  \rowcolors{2}{black!3}{white}
  \begin{adjustbox}{max width=\linewidth,center}
  \begin{tabular}{@{} l r @{}}
    \toprule
    Environment & \makecell{Synthesis time\\(seconds)} \\
    \midrule
    \env{Airlock Decontamination} & $1{,}061.68$ \\
    \env{Bridge Capacity} & $82.62$ \\
    \env{Coverage} & $70.35$ \\
    \env{Daycare} & $4{,}627.72$ \\
    \env{Forklift} & $17{,}891.66$ \\
    \env{Junction} & $603.59$ \\
    \env{Rescue} & $1{,}653.67$ \\
    \bottomrule
  \end{tabular}
  \end{adjustbox}
  \rowcolors{2}{}{}
  \captionof{table}{Mean cold-library construction times over five measurements, including generation, certification and serialization. Each deployed library is reused across learners. Measurements use one AMD EPYC 7742 CPU with 64 GiB.}
  \label{tab:contract_synthesis_timings}
\end{minipage}
\end{center}

\begin{table*}[t]
  \centering
  \scriptsize
  \setlength{\tabcolsep}{5pt}
  \renewcommand{\arraystretch}{1.08}
  \rowcolors{2}{black!3}{white}
  \begin{adjustbox}{max width=\textwidth,center}
  \begin{tabular}{@{} l rrr rrrr @{}}
    \toprule
    Environment & States & Transitions & \makecell{Certified\\library states} & Unshielded & Factorised & Contract & Minimum \\
    \midrule
    \env{Airlock Decontamination} & $11{,}892$ & $793{,}211$ & $78{,}372$ & $1.22$ & $2.29$ & $5.10$ & $11.61$ \\
    \env{Bridge Capacity} & $19{,}588$ & $127{,}644$ & $91{,}328$ & $1.70$ & $1.26$ & $2.19$ & $1.14$ \\
    \env{Coverage} & $9{,}681$ & $163{,}276$ & $29{,}048$ & $1.88$ & $1.46$ & $2.78$ & $1.39$ \\
    \env{Daycare} & $186{,}799$ & $22{,}441{,}730$ & $561{,}724$ & $1.92$ & $11.51$ & $34.66$ & $8.40$ \\
    \env{Forklift} & $7{,}344$ & $18{,}806{,}760$ & $108{,}000$ & $3.87$ & $7.89$ & $44.68$ & $4.88$ \\
    \env{Junction} & $37{,}285$ & $838{,}392$ & $170{,}792$ & $1.05$ & $2.15$ & $3.69$ & $1.62$ \\
    \env{Rescue} & $92{,}866$ & $1{,}534{,}376$ & $216{,}138$ & $3.10$ & $7.93$ & $8.11$ & $3.49$ \\
    \bottomrule
  \end{tabular}
  \end{adjustbox}
  \rowcolors{2}{}{}
  \caption{Model scale and peak training-job memory (last four columns, GiB). Certified library states count stored pre- and post-communication product states over all certified profiles and agents. Memory is the maximum process peak across five seeds and all methods in each family, covering setup, training and export. Exact accounting runs separately.}
  \label{tab:synthesis_scale}
\end{table*}

\begin{table*}[t]
  \centering
  \scriptsize
  \setlength{\tabcolsep}{5pt}
  \renewcommand{\arraystretch}{1.08}
  \rowcolors{2}{black!3}{white}
  \begin{adjustbox}{max width=\textwidth,center}
  \begin{tabular}{@{} l rrr l rrrrr @{}}
    \toprule
    & \multicolumn{3}{c}{Unbudgeted product graph} & & & & \multicolumn{2}{c}{Time (s)} & \\
\cmidrule(lr){2-4}\cmidrule(lr){8-9}
Environment & Vertices & Edges & Table entries & $|\Pi_{\boldsymbol\alpha}^{\mathsf{tab}}|$ & \makecell{Search\\nodes} & \makecell{Complete\\tables} & Graph & Search & $\MinCommBudget$ \\
    \midrule
    \env{Airlock Decontamination} & $10{,}087$ & $1{,}758{,}008$ & $1{,}840$ & $1.42\times10^{1291}$ & $24$ & $1$ & $510.33$ & $17.31$ & $0$ \\
    \env{Bridge Capacity} & $16{,}204$ & $364{,}644$ & $2{,}596$ & $8.83\times10^{1629}$ & $12$ & $1$ & $25.84$ & $1.82$ & $0$ \\
    \env{Coverage} & $7{,}901$ & $245{,}936$ & $1{,}602$ & $1.79\times10^{1183}$ & $6$ & $1$ & $23.83$ & $1.54$ & $0$ \\
    \env{Daycare} & $21{,}829$ & $2{,}444{,}952$ & $36$ & $1.52\times10^{31}$ & $12$ & $1$ & $227.84$ & $11.97$ & $0$ \\
    \env{Forklift} & $12{,}962$ & $28{,}775{,}958$ & $594$ & $8.22\times10^{152}$ & $198$ & $1$ & $9{,}004.81$ & $495.90$ & $0$ \\
    \env{Junction} & $9{,}577$ & $264{,}996$ & $14{,}042$ & $1.54\times10^{9764}$ & $8$ & $1$ & $26.58$ & $1.77$ & $0$ \\
    \env{Rescue} & $12{,}204$ & $713{,}492$ & $3{,}130$ & $4.73\times10^{1240}$ & $169{,}064{,}746$ & $1$ & $62.93$ & $723.04$ & $1$ \\
    \bottomrule
  \end{tabular}
  \end{adjustbox}
  \rowcolors{2}{}{}
  \caption{Proven minimum communication on the unbudgeted product graph. Zero-cost safe witnesses attain the zero lower bound. Rescue's branch-and-bound search excludes lower-cost completions. Nodes count partial assignments and complete tables count evaluated witnesses. Safety feasibility does not require task completion.}
  \label{tab:minimum_communication_scale}
\end{table*}

\begin{table*}[t]
  \centering
  \scriptsize
  \setlength{\tabcolsep}{5pt}
  \renewcommand{\arraystretch}{1.08}
  \rowcolors{2}{black!3}{white}
  \begin{adjustbox}{max width=\textwidth,center}
  \begin{tabular}{@{} r rrr rr rr rr @{}}
    \toprule
    & & & & \multicolumn{2}{c}{Factorised shield} & \multicolumn{2}{c}{Contract library} & \multicolumn{2}{c}{$\MinCommBudget$-min search} \\
\cmidrule(lr){5-6}\cmidrule(lr){7-8}\cmidrule(lr){9-10}
Agents & \makecell{Joint physical\\actions} & \makecell{Certified\\library states} & \makecell{Product-graph\\vertices} & Time (s) & GiB & Time (s) & GiB & Time (s) & GiB \\
    \midrule
    $4$ & $32$ & $4{,}608$ & $1{,}298$ & $1.55$ & $0.24$ & $12.47$ & $0.82$ & $3.68$ & $0.75$ \\
    $6$ & $192$ & $19{,}680$ & $3{,}842$ & $26.45$ & $0.56$ & $136.09$ & $0.92$ & $89.25$ & $0.90$ \\
    $8$ & $1{,}024$ & $51{,}968$ & $7{,}730$ & $295.78$ & $2.15$ & $1{,}504.03$ & $4.51$ & $986.75$ & $1.68$ \\
    $10$ & $5{,}120$ & $108{,}000$ & $12{,}962$ & $2{,}919.17$ & $6.64$ & $19{,}158.53$ & $38.84$ & $9{,}500.70$ & $12.21$ \\
    \bottomrule
  \end{tabular}
  \end{adjustbox}
  \rowcolors{2}{}{}
  \caption{Forklift construction at budget 1 on one AMD EPYC 7742 CPU, measured once per phase. Times cover factorised construction, library construction including serialization, or minimum graph construction plus search. Memory is whole-process peak RSS, including warmup and export; allocations are 64 GiB (factorised/contract) and 128 GiB (minimum). All libraries have three profiles and all minima are zero.}
  \label{tab:forklift_synthesis_scale}
\end{table*}

\begin{table*}[t]
  \centering
  \scriptsize
  \setlength{\tabcolsep}{5pt}
  \renewcommand{\arraystretch}{1.08}
  \rowcolors{2}{black!3}{white}
  \begin{adjustbox}{max width=\textwidth,center}
  \begin{tabular}{@{} rr l rr l @{}}
    \toprule
    Agents & Budget & Method & Attempt (s) & Peak GiB & Outcome \\
    \midrule
    $3$ & $2$ & Contract & $10{,}869$ & $64.00$ & memory limit \\
    $3$ & $2$ & Factorised & $3{,}600$ & $35.69$ & Completed \\
    $3$ & $2$ & Minimum & $12{,}618$ & $27.48$ & walltime limit \\
    $3$ & $3$ & Contract & $2{,}623$ & $64.00$ & memory limit \\
    $3$ & $3$ & Factorised & $3{,}831$ & $64.00$ & memory limit \\
    $4$ & $2$ & Contract & $4{,}015$ & $64.00$ & memory limit \\
    $4$ & $2$ & Factorised & $3{,}650$ & $64.00$ & memory limit \\
    \bottomrule
  \end{tabular}
  \end{adjustbox}
  \rowcolors{2}{}{}
  \caption{Bridge scaling on one AMD EPYC 7742 CPU with 3.5-hour caps and 64 GiB (contract/factorised) or 128 GiB (minimum). Measurements cover the whole scheduled attempt, including warmup and export when complete. Resource-limited attempts supply no completed construction time or state count.}
  \label{tab:bridge_synthesis_scale}
\end{table*}

\paragraph*{Synthesis Scale and Memory.}
Table~\ref{tab:synthesis_scale} reports the size of each environment abstraction and certified library, together with peak memory per method family. Compiling a formula $\phi$ into a deterministic safety automaton is doubly exponential in the worst case, yielding up to $2^{2^{O(|\phi|)}}$ states~\cite{kupferman2001model}, but in practice safety specifications used are simple and without deep temporal operator nesting.

\paragraph*{Aggregate Return and Safety.}
Tables~\ref{tab:experiment_results}--\ref{tab:experiment_results_rescue} report recent episodic return and total safety violations for every method in each benchmark. Reported episodic returns are undiscounted sums of team rewards. Table~\ref{tab:forklift_scaling} reports \env{Forklift} returns from four to ten agents.

\paragraph*{Training Time.}
Tables~\ref{tab:experiment_results}--\ref{tab:experiment_results_rescue} report mean wall-clock training time for the policy-gradient, value-based, shielded and contract-aware, and no-communication methods.

\paragraph*{Learning Curves.}
Figures~\ref{fig:appendix_experiment_airlock_decontamination} and~\ref{fig:appendix_experiment_forklift} present the complete reward, safety, and communication learning curves for every benchmark.

\begin{figure*}[p]
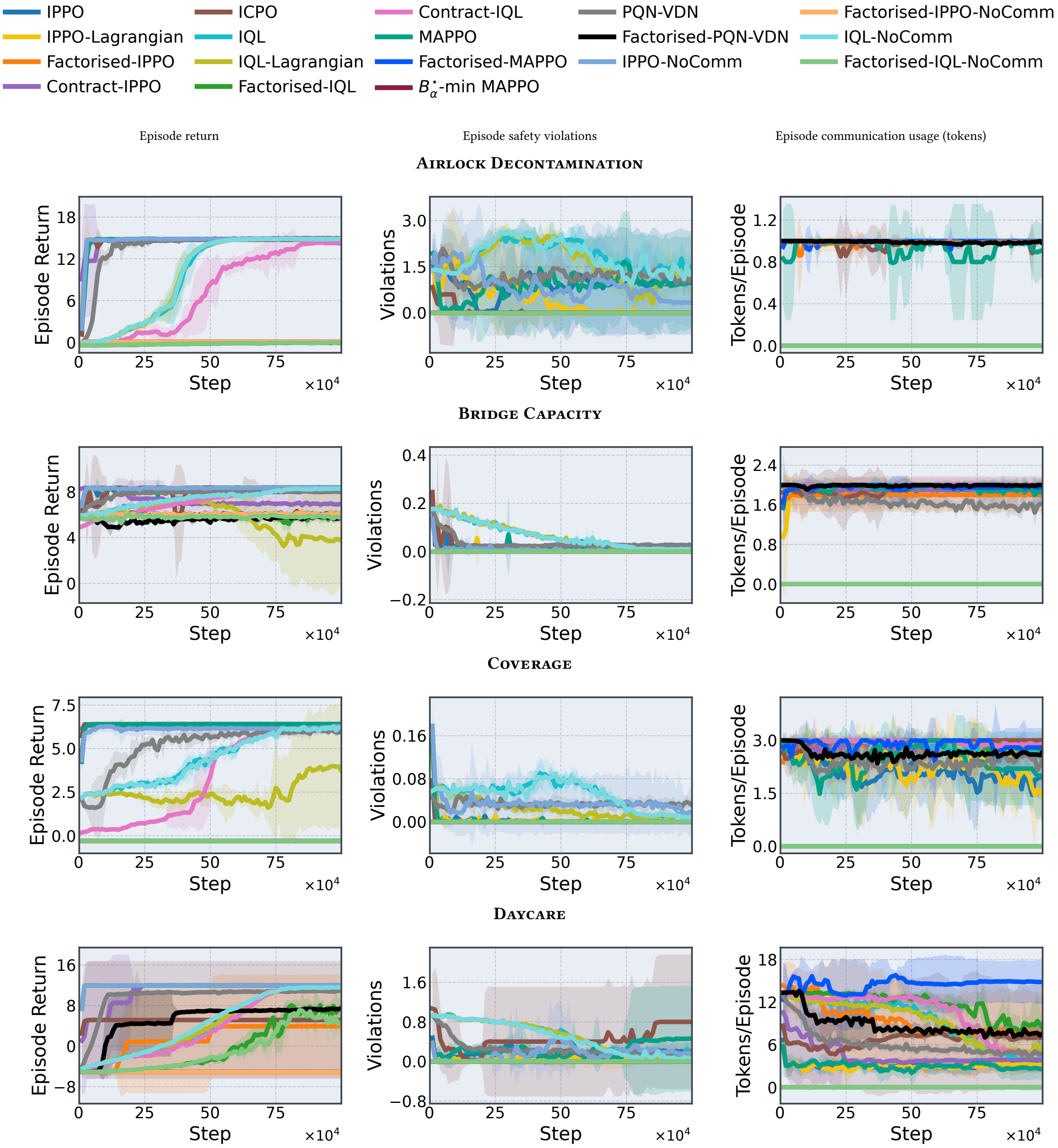

  \centering
  \ExperimentFullLegend
  \EnvironmentResultHeader
  \EnvironmentResultRow{\env{Airlock Decontamination}}{figures/experiments/airlock_decontamination}
  \EnvironmentResultRow{\env{Bridge Capacity}}{figures/experiments/bridge_capacity}
  \EnvironmentResultRow{\env{Coverage}}{figures/experiments/coverage}
  \EnvironmentResultRow{\env{Daycare}}{figures/experiments/daycare}

  \caption{Reward, safety, and communication learning curves for \env{Airlock Decontamination}, \env{Bridge Capacity}, \env{Coverage}, and \env{Daycare}. Shaded regions are 95\% confidence intervals across runs.}
  \label{fig:appendix_experiment_airlock_decontamination}
  \label{fig:appendix_experiment_bridge_capacity}
  \label{fig:appendix_experiment_coverage}
  \label{fig:appendix_experiment_daycare}
\end{figure*}

\begin{figure*}[tp]
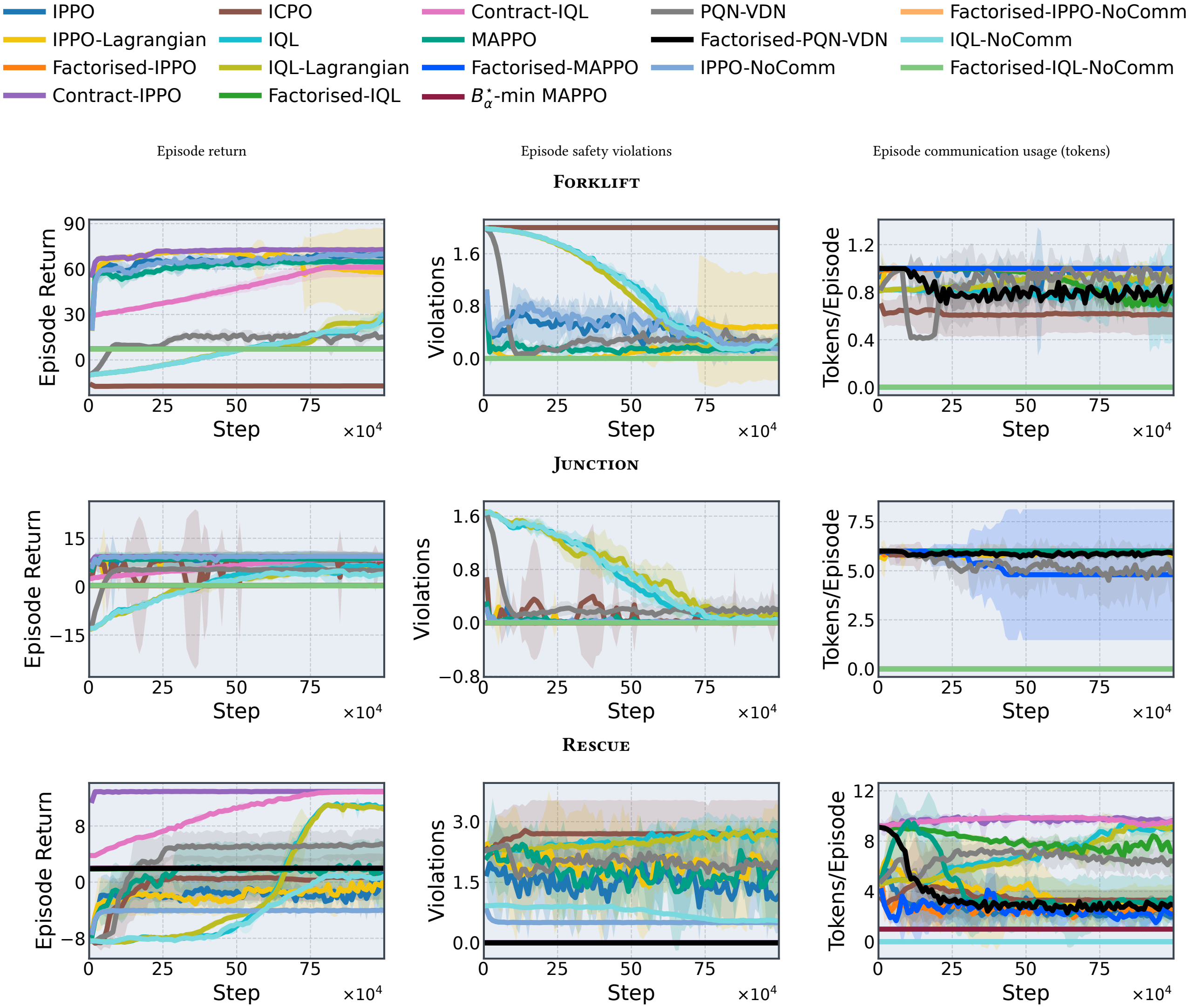

  \centering
  \ExperimentFullLegend
  \EnvironmentResultHeader
  \EnvironmentResultRow{\env{Forklift}}{figures/experiments/forklift}
  \EnvironmentResultRow{\env{Junction}}{figures/experiments/junction}
  \EnvironmentResultRow{\env{Rescue}}{figures/experiments/rescue}

  \caption{Reward, safety, and communication learning curves for \env{Forklift}, \env{Junction}, and \env{Rescue}. Shaded regions are 95\% confidence intervals across runs.}
  \label{fig:appendix_experiment_forklift}
  \label{fig:appendix_experiment_junction}
  \label{fig:appendix_experiment_rescue}
\end{figure*}

\begin{table}[tp]
  \centering
  \scriptsize
  \setlength{\tabcolsep}{6pt}
  \renewcommand{\arraystretch}{1.05}
  \rowcolors{2}{black!3}{white}
  \begin{tabular}{@{} l r r r @{}}
    \toprule
    Algorithm & Return & Violations & Training (h) \\
    \midrule
    \algo{IPPO} & $14.762$ & $684{,}951$ & $1.17$ \\
    \algo{IPPO-NoComm} & $14.867$ & $676{,}416$ & $1.50$ \\
    \algo{IPPO-Lagrangian} & $14.799$ & $351{,}669$ & $1.64$ \\
    \algo{Shielded-IPPO} & $0.083$ & $0$ & $1.56$ \\
    \algo{Shielded-IPPO-NoComm} & $0.083$ & $0$ & $1.68$ \\
    \algo{Contract-IPPO} & $14.763$ & $0$ & $1.54$ \\
    \algo{ICPO} & $14.762$ & $40{,}446$ & $1.53$ \\
    \algo{IQL} & $14.813$ & $720{,}072$ & $2.00$ \\
    \algo{IQL-NoComm} & $14.832$ & $694{,}791$ & $2.09$ \\
    \algo{IQL-Lagrangian} & $14.815$ & $591{,}585$ & $2.35$ \\
    \algo{Shielded-IQL} & $-0.069$ & $0$ & $1.98$ \\
    \algo{Shielded-IQL-NoComm} & $-0.059$ & $0$ & $2.40$ \\
    \algo{Contract-IQL} & $14.025$ & $0$ & $1.92$ \\
    \algo{MAPPO} & $14.832$ & $676{,}497$ & $3.48$ \\
    \algo{Shielded-MAPPO} & $0.083$ & $0$ & $3.67$ \\
    \MinBudgetMAPPO & $0.083$ & $0$ & $3.72$ \\
    \algo{PQN-VDN} & $14.960$ & $637{,}554$ & $1.07$ \\
    \algo{Shielded-PQN-VDN} & $-0.024$ & $0$ & $1.20$ \\
    \bottomrule
  \end{tabular}
  \rowcolors{2}{}{}
  \caption{Recent episodic return, total safety violations, and mean wall-clock training time for \env{Airlock Decontamination}, using five seeds. Return is averaged over episodes ending in the final $25\%$ of nominal training within each seed, then averaged across seeds. Violations cover all training and are summed over seeds.}
  \label{tab:experiment_results_airlock_decontamination}
  \label{tab:experiment_results}
  \label{tab:training_timings_policy_gradient}
  \label{tab:training_timings_value_based}
  \label{tab:training_timings_shielded_contract}
  \label{tab:training_timings_no_communication}
\end{table}

\begin{table}[tp]
  \centering
  \scriptsize
  \setlength{\tabcolsep}{6pt}
  \renewcommand{\arraystretch}{1.05}
  \rowcolors{2}{black!3}{white}
  \begin{tabular}{@{} l r r r @{}}
    \toprule
    Algorithm & Return & Violations & Training (h) \\
    \midrule
    \algo{IPPO} & $8.247$ & $35{,}926$ & $0.98$ \\
    \algo{IPPO-NoComm} & $8.376$ & $12{,}110$ & $1.18$ \\
    \algo{IPPO-Lagrangian} & $8.359$ & $18{,}836$ & $1.19$ \\
    \algo{Shielded-IPPO} & $6.053$ & $0$ & $1.00$ \\
    \algo{Shielded-IPPO-NoComm} & $6.052$ & $0$ & $1.25$ \\
    \algo{Contract-IPPO} & $6.953$ & $0$ & $1.67$ \\
    \algo{ICPO} & $8.382$ & $7{,}578$ & $0.92$ \\
    \algo{IQL} & $8.254$ & $52{,}517$ & $1.32$ \\
    \algo{IQL-NoComm} & $8.234$ & $52{,}860$ & $1.30$ \\
    \algo{IQL-Lagrangian} & $3.955$ & $41{,}137$ & $2.01$ \\
    \algo{Shielded-IQL} & $5.734$ & $0$ & $1.44$ \\
    \algo{Shielded-IQL-NoComm} & $5.827$ & $0$ & $1.09$ \\
    \algo{Contract-IQL} & $8.253$ & $0$ & $1.60$ \\
    \algo{MAPPO} & $8.369$ & $18{,}201$ & $3.38$ \\
    \algo{Shielded-MAPPO} & $6.052$ & $0$ & $2.97$ \\
    \MinBudgetMAPPO & $6.056$ & $0$ & $3.59$ \\
    \algo{PQN-VDN} & $8.003$ & $38{,}961$ & $0.98$ \\
    \algo{Shielded-PQN-VDN} & $5.768$ & $0$ & $0.76$ \\
    \bottomrule
  \end{tabular}
  \rowcolors{2}{}{}
  \caption{Recent episodic return, total safety violations, and mean wall-clock training time for \env{Bridge Capacity}, using five seeds. Return is averaged over episodes ending in the final $25\%$ of nominal training within each seed, then averaged across seeds. Violations cover all training and are summed over seeds.}
  \label{tab:experiment_results_bridge_capacity}
  \label{tab:experiment_results_bridge_junction}
\end{table}

\begin{table}[tp]
  \centering
  \scriptsize
  \setlength{\tabcolsep}{6pt}
  \renewcommand{\arraystretch}{1.05}
  \rowcolors{2}{black!3}{white}
  \begin{tabular}{@{} l r r r @{}}
    \toprule
    Algorithm & Return & Violations & Training (h) \\
    \midrule
    \algo{IPPO} & $6.397$ & $7{,}196$ & $1.26$ \\
    \algo{IPPO-NoComm} & $6.186$ & $79{,}436$ & $1.15$ \\
    \algo{IPPO-Lagrangian} & $6.398$ & $6{,}398$ & $1.06$ \\
    \algo{Shielded-IPPO} & $-0.300$ & $0$ & $1.13$ \\
    \algo{Shielded-IPPO-NoComm} & $-0.300$ & $0$ & $1.38$ \\
    \algo{Contract-IPPO} & $6.348$ & $0$ & $2.45$ \\
    \algo{ICPO} & $6.400$ & $2{,}030$ & $1.53$ \\
    \algo{IQL} & $6.211$ & $62{,}500$ & $1.69$ \\
    \algo{IQL-NoComm} & $6.137$ & $63{,}050$ & $1.31$ \\
    \algo{IQL-Lagrangian} & $3.523$ & $24{,}130$ & $2.28$ \\
    \algo{Shielded-IQL} & $-0.300$ & $0$ & $1.36$ \\
    \algo{Shielded-IQL-NoComm} & $-0.300$ & $0$ & $1.91$ \\
    \algo{Contract-IQL} & $6.263$ & $0$ & $1.57$ \\
    \algo{MAPPO} & $6.399$ & $4{,}282$ & $2.98$ \\
    \algo{Shielded-MAPPO} & $-0.300$ & $0$ & $2.88$ \\
    \MinBudgetMAPPO & $-0.300$ & $0$ & $2.94$ \\
    \algo{PQN-VDN} & $5.977$ & $51{,}708$ & $1.11$ \\
    \algo{Shielded-PQN-VDN} & $-0.300$ & $0$ & $1.06$ \\
    \bottomrule
  \end{tabular}
  \rowcolors{2}{}{}
  \caption{Recent episodic return, total safety violations, and mean wall-clock training time for \env{Coverage}, using five seeds. Return is averaged over episodes ending in the final $25\%$ of nominal training within each seed, then averaged across seeds. Violations cover all training and are summed over seeds.}
  \label{tab:experiment_results_coverage}
\end{table}

\begin{table}[tp]
  \centering
  \scriptsize
  \setlength{\tabcolsep}{6pt}
  \renewcommand{\arraystretch}{1.05}
  \rowcolors{2}{black!3}{white}
  \begin{tabular}{@{} l r r r @{}}
    \toprule
    Algorithm & Return & Violations & Training (h) \\
    \midrule
    \algo{IPPO} & $11.975$ & $401{,}578$ & $0.97$ \\
    \algo{IPPO-NoComm} & $11.977$ & $405{,}214$ & $1.19$ \\
    \algo{IPPO-Lagrangian} & $11.977$ & $144{,}684$ & $1.23$ \\
    \algo{Shielded-IPPO} & $3.924$ & $0$ & $1.25$ \\
    \algo{Shielded-IPPO-NoComm} & $-5.080$ & $0$ & $1.24$ \\
    \algo{Contract-IPPO} & $11.979$ & $0$ & $2.02$ \\
    \algo{ICPO} & $5.156$ & $900{,}432$ & $1.08$ \\
    \algo{IQL} & $11.470$ & $403{,}538$ & $1.24$ \\
    \algo{IQL-NoComm} & $11.479$ & $401{,}180$ & $1.12$ \\
    \algo{IQL-Lagrangian} & $11.382$ & $375{,}144$ & $2.10$ \\
    \algo{Shielded-IQL} & $6.816$ & $0$ & $1.08$ \\
    \algo{Shielded-IQL-NoComm} & $5.627$ & $0$ & $1.15$ \\
    \algo{Contract-IQL} & $11.729$ & $0$ & $2.45$ \\
    \algo{MAPPO} & $11.970$ & $580{,}860$ & $2.97$ \\
    \algo{Shielded-MAPPO} & $-5.051$ & $0$ & $3.27$ \\
    \MinBudgetMAPPO & $-5.080$ & $0$ & $3.14$ \\
    \algo{PQN-VDN} & $10.822$ & $326{,}878$ & $0.89$ \\
    \algo{Shielded-PQN-VDN} & $7.219$ & $0$ & $1.03$ \\
    \bottomrule
  \end{tabular}
  \rowcolors{2}{}{}
  \caption{Recent episodic return, total safety violations, and mean wall-clock training time for \env{Daycare}, using five seeds. Return is averaged over episodes ending in the final $25\%$ of nominal training within each seed, then averaged across seeds. Violations cover all training and are summed over seeds.}
  \label{tab:experiment_results_daycare}
\end{table}

\begin{table}[tp]
  \centering
  \scriptsize
  \setlength{\tabcolsep}{6pt}
  \renewcommand{\arraystretch}{1.05}
  \rowcolors{2}{black!3}{white}
  \begin{tabular}{@{} l r r r @{}}
    \toprule
    Algorithm & Return & Violations & Training (h) \\
    \midrule
    \algo{IPPO} & $68.927$ & $269{,}924$ & $2.26$ \\
    \algo{IPPO-NoComm} & $69.053$ & $312{,}854$ & $1.54$ \\
    \algo{IPPO-Lagrangian} & $59.304$ & $153{,}278$ & $1.94$ \\
    \algo{Shielded-IPPO} & $7.200$ & $0$ & $2.22$ \\
    \algo{Shielded-IPPO-NoComm} & $7.200$ & $0$ & $2.46$ \\
    \algo{Contract-IPPO} & $72.748$ & $0$ & $2.54$ \\
    \algo{ICPO} & $-17.166$ & $9{,}978{,}926$ & $2.14$ \\
    \algo{IQL} & $19.898$ & $1{,}367{,}250$ & $2.61$ \\
    \algo{IQL-NoComm} & $20.732$ & $1{,}358{,}102$ & $3.15$ \\
    \algo{IQL-Lagrangian} & $22.958$ & $1{,}304{,}216$ & $7.80$ \\
    \algo{Shielded-IQL} & $7.200$ & $0$ & $3.37$ \\
    \algo{Shielded-IQL-NoComm} & $7.200$ & $0$ & $2.23$ \\
    \algo{Contract-IQL} & $60.963$ & $0$ & $2.11$ \\
    \algo{MAPPO} & $64.854$ & $98{,}682$ & $3.89$ \\
    \algo{Shielded-MAPPO} & $7.200$ & $0$ & $4.30$ \\
    \MinBudgetMAPPO & $7.200$ & $0$ & $4.63$ \\
    \algo{PQN-VDN} & $15.183$ & $318{,}910$ & $2.15$ \\
    \algo{Shielded-PQN-VDN} & $7.200$ & $0$ & $1.60$ \\
    \bottomrule
  \end{tabular}
  \rowcolors{2}{}{}
  \caption{Recent episodic return, total safety violations, and mean wall-clock training time for \env{Forklift} with $n=10$ agents, using five seeds. Return is averaged over episodes ending in the final $25\%$ of nominal training within each seed, then averaged across seeds. Violations cover all training and are summed over seeds.}
  \label{tab:experiment_results_forklift}
\end{table}

\begin{table}[tp]
  \centering
  \scriptsize
  \setlength{\tabcolsep}{6pt}
  \renewcommand{\arraystretch}{1.05}
  \rowcolors{2}{black!3}{white}
  \begin{tabular}{@{} l r r r @{}}
    \toprule
    Algorithm & Return & Violations & Training (h) \\
    \midrule
    \algo{IPPO} & $8.570$ & $9{,}390$ & $0.91$ \\
    \algo{IPPO-NoComm} & $9.396$ & $7{,}632$ & $0.81$ \\
    \algo{IPPO-Lagrangian} & $9.397$ & $7{,}674$ & $1.13$ \\
    \algo{Shielded-IPPO} & $0.380$ & $0$ & $1.00$ \\
    \algo{Shielded-IPPO-NoComm} & $0.380$ & $0$ & $0.90$ \\
    \algo{Contract-IPPO} & $9.397$ & $0$ & $1.17$ \\
    \algo{ICPO} & $7.882$ & $38{,}350$ & $0.85$ \\
    \algo{IQL} & $5.866$ & $295{,}812$ & $1.47$ \\
    \algo{IQL-NoComm} & $4.065$ & $305{,}452$ & $1.19$ \\
    \algo{IQL-Lagrangian} & $4.839$ & $325{,}286$ & $1.86$ \\
    \algo{Shielded-IQL} & $0.357$ & $0$ & $1.55$ \\
    \algo{Shielded-IQL-NoComm} & $0.291$ & $0$ & $1.36$ \\
    \algo{Contract-IQL} & $8.540$ & $0$ & $1.18$ \\
    \algo{MAPPO} & $8.641$ & $12{,}158$ & $2.93$ \\
    \algo{Shielded-MAPPO} & $0.380$ & $0$ & $2.88$ \\
    \MinBudgetMAPPO & $0.380$ & $0$ & $3.37$ \\
    \algo{PQN-VDN} & $5.096$ & $99{,}116$ & $0.70$ \\
    \algo{Shielded-PQN-VDN} & $0.372$ & $0$ & $0.90$ \\
    \bottomrule
  \end{tabular}
  \rowcolors{2}{}{}
  \caption{Recent episodic return, total safety violations, and mean wall-clock training time for \env{Junction}, using five seeds. Return is averaged over episodes ending in the final $25\%$ of nominal training within each seed, then averaged across seeds. Violations cover all training and are summed over seeds.}
  \label{tab:experiment_results_junction}
\end{table}

\begin{table}[tp]
  \centering
  \scriptsize
  \setlength{\tabcolsep}{6pt}
  \renewcommand{\arraystretch}{1.05}
  \rowcolors{2}{black!3}{white}
  \begin{tabular}{@{} l r r r @{}}
    \toprule
    Algorithm & Return & Violations & Training (h) \\
    \midrule
    \algo{IPPO} & $-1.534$ & $6{,}556{,}968$ & $1.10$ \\
    \algo{IPPO-NoComm} & $-4.043$ & $1{,}441{,}888$ & $0.94$ \\
    \algo{IPPO-Lagrangian} & $-0.910$ & $6{,}430{,}401$ & $1.09$ \\
    \algo{Shielded-IPPO} & $1.980$ & $0$ & $1.05$ \\
    \algo{Contract-IPPO} & $12.925$ & $0$ & $1.31$ \\
    \algo{ICPO} & $0.655$ & $11{,}852{,}351$ & $1.10$ \\
    \algo{IQL} & $10.704$ & $3{,}270{,}957$ & $1.22$ \\
    \algo{IQL-NoComm} & $0.686$ & $1{,}088{,}162$ & $1.67$ \\
    \algo{IQL-Lagrangian} & $10.539$ & $3{,}389{,}651$ & $2.02$ \\
    \algo{Shielded-IQL} & $1.941$ & $0$ & $1.33$ \\
    \algo{Contract-IQL} & $12.828$ & $0$ & $1.83$ \\
    \algo{MAPPO} & $1.768$ & $5{,}914{,}894$ & $3.45$ \\
    \algo{Shielded-MAPPO} & $1.980$ & $0$ & $3.09$ \\
    \MinBudgetMAPPO & $1.980$ & $0$ & $3.87$ \\
    \algo{PQN-VDN} & $5.230$ & $2{,}457{,}559$ & $0.78$ \\
    \algo{Shielded-PQN-VDN} & $1.976$ & $0$ & $0.94$ \\
    \bottomrule
  \end{tabular}
  \rowcolors{2}{}{}
  \caption{Recent episodic return, total safety violations, and mean wall-clock training time for \env{Rescue}, using five seeds. Return is averaged over episodes ending in the final $25\%$ of nominal training within each seed, then averaged across seeds. Violations cover all training and are summed over seeds.}
  \label{tab:experiment_results_rescue}
\end{table}

\subsection{Forklift Ablation: Number of Agents}

\label{app:forklift_agent_ablation}

We vary the number of agents $n\in\{4,6,8,10\}$ while keeping the eight-round horizon and one-token budget fixed. Figure~\ref{fig:appendix_forklift_scaling} and Table~\ref{tab:forklift_scaling} compare contract-aware and factorised shielding. This provides a scalability analysis of our method to 10 agents (which is the presented result in the main paper for the \env{Forklift} environment). However, there are other future work directions (Section~\ref{sec:conclusion}) to scale to larger environments with a larger number of agents.

\begin{figure}[tp]
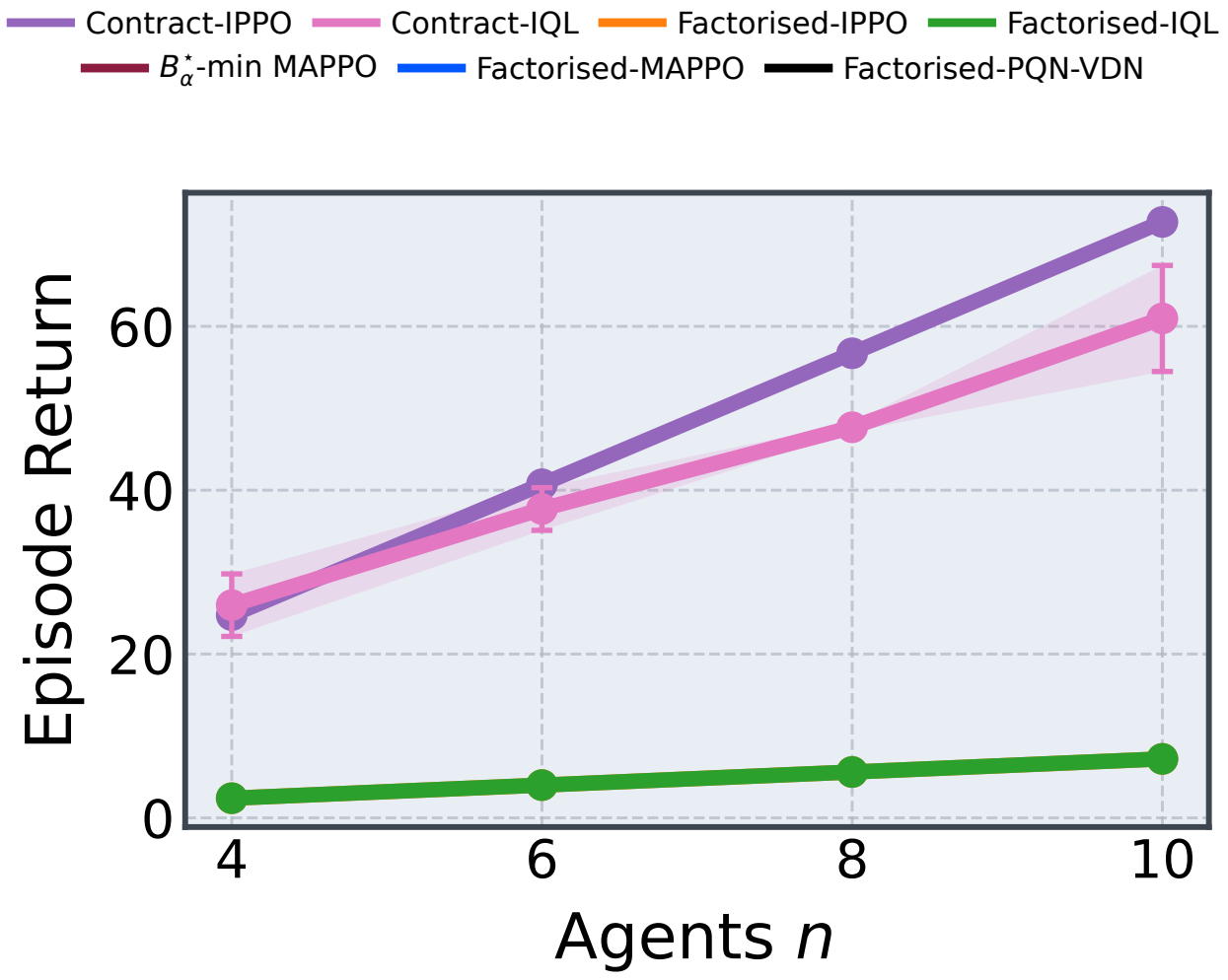


  \centering

  \ResultGraphicWithWidth{\linewidth}{figures/legends/concise_legend}\par\vspace{0.2ex}

  \ScalingPanel[\linewidth]{\env{Forklift}: return against agents}{figures/experiments/forklift_scaling/papers/scaling}

  \caption{Recent episodic return against team size. Error bars show pointwise Student-t 95\% intervals across five seeds. The $n=10$ results reuse the main comparison; the other sizes use separate runs under the same nominal one-million-transition protocol and verified CPU platform.}

  \label{fig:appendix_forklift_scaling}

\end{figure}

\begin{table}[tp]

  \centering

  \scriptsize

  \setlength{\tabcolsep}{6pt}

  \renewcommand{\arraystretch}{1.05}

  \rowcolors{2}{black!3}{white}

  \begin{tabular}{@{} l r r r r @{}}

    \toprule

    Algorithm & $n=4$ & $n=6$ & $n=8$ & $n=10$ \\

    \midrule

    \multicolumn{5}{@{}l}{\textit{Recent return}} \\

    \algo{Shielded-IPPO} & $2.400$ & $4.000$ & $5.600$ & $7.200$ \\

    \algo{Contract-IPPO} & $24.749$ & $40.725$ & $56.710$ & $72.748$ \\

    \algo{Shielded-IQL} & $2.400$ & $4.000$ & $5.600$ & $7.200$ \\

    \algo{Contract-IQL} & $25.968$ & $37.706$ & $47.684$ & $60.963$ \\

    \midrule

    \multicolumn{5}{@{}l}{\textit{Training time (h)}} \\

    \algo{Shielded-IPPO} & $1.21$ & $1.53$ & $1.91$ & $2.22$ \\

    \algo{Contract-IPPO} & $1.36$ & $1.53$ & $1.80$ & $2.54$ \\

    \algo{Shielded-IQL} & $1.28$ & $1.53$ & $1.87$ & $3.37$ \\

    \algo{Contract-IQL} & $1.70$ & $1.91$ & $2.15$ & $2.11$ \\

    \bottomrule

  \end{tabular}

  \rowcolors{2}{}{}

  \caption{Equal-seed mean recent return and wall-clock training time for \env{Forklift}. Each cell uses five seeds; the $n=10$ column repeats Table~\ref{tab:experiment_results_forklift}. Training times use one allocated AMD EPYC 7742 CPU and exclude offline library construction.}

  \label{tab:forklift_scaling}

\end{table}

\endgroup

\section{Contract-Shielded Learning Procedure}\label{app:contract_shielded_learning}
Algorithm~\ref{alg:budgeted_contract_learning_full} gives the two-phase training loop. To mask a distribution $p$ to a nonempty set $V$, condition on $V$ if $p(V)>0$ and sample uniformly from $V$ otherwise.

\begin{algorithm}[!ht]
\DontPrintSemicolon
\SetAlgoLined
\KwIn{two-phase shield certified for $\CommBudget$, initial parameters $\theta$}
\KwOut{contract-shielded communicative policy $\pi_\theta$}
\For{iteration $r=1,2,\ldots$}{
  $\mathcal D\gets\emptyset$\;
  \For{each sampled episode}{
    observe $o_0^i$, initialise histories, and set $b^-\gets\CommBudget$\;
    \For{$t=0,1,\ldots$ until termination}{
      \ForEach{$i\in\Ag$}{
        \eIf{$t=0$}{
          $V_t^i\gets\InitialCommShieldMask{i}
          (\alpha_i^-(\mathsf{h}_t^{i,-}),b^-)$\;
        }{
          $V_t^i\gets\ConfigCommShieldMask{j_0}{i}
          (\alpha_i^-(\mathsf{h}_t^{i,-}),b^-)$\;
        }
        sample $c_t^i$ from $\kappa_\theta^i(\cdot\mid\mathsf{h}_t^{i,-})$
        masked to $V_t^i$\;
      }
      broadcast $c_t$ and, if $t=0$, publicly sample $j_0\sim\beta(\cdot\mid c_0)$\;
      $b^+\gets b^--\TokenCost(c_t)$\;
      \ForEach{$i\in\Ag$}{
        $U_t^i\gets\ConfigShieldMask{j_0}{i}
        (\alpha_i^+(\mathsf{h}_t^{i,+}),b^+)$\;
        sample $a_t^i$ from $\mu_\theta^i(\cdot\mid \mathsf{h}_t^{i,+})$ masked to $U_t^i$\;
      }
      execute $a_t$, record the team reward and auxiliary training signals,
      append the transition to $\mathcal D$, and set $b^-\gets b^+$\;
    }
  }
  update $\theta$ using $\mathcal D$\;
}
\Return $\pi_\theta$\;
\caption{Learning through a two-phase contract shield}
\label{alg:budgeted_contract_learning_full}
\end{algorithm}

\section{Technical Remarks} \label{appsec:technical_remarks}
This section records additional technical details of the framework and implementation.

\subsection{Episode Termination}
\label{appsec:episode_termination}
The main results concern infinite paths, whereas training is episodic. An episodic environment fits the model of the main text by making each terminal state $s\in\StateSpace_{\mathsf{term}}\subseteq\StateSpace$ a zero-reward sink, with $\Trans(s,c,a)=\delta_s$ and $\Reward(s,c,a,s)=0$ for all $c\in\CommSpace$ and $a\in\ActionSpace$. A finite horizon is modelled by an elapsed-step counter in $\StateSpace$. The main results then apply unchanged.

An episode of a compatible policy $\pi$ that first reaches $\StateSpace_{\mathsf{term}}$ at time $T$ is a $\pi$-consistent prefix $\xi_T^-$, which extends to a path in $\IPaths^\pi(\rho_0)$ by Lemma~\ref{lem:prefix_extension}. By Theorem~\ref{thm:rectangular_certification_soundness}, the labels through round $T-1$ form no bad prefix of $\SafeSpec$ or of the selected obligations, and the episode uses at most $\CommBudget$ tokens. The first virtual broadcast at $T$ reads the terminal state and checks events recorded by the final physical transition. As the sink yields no reward, stopping the rollout at $T$ leaves the return unchanged.

In an abstraction of this absorbing model, the fixed point checks the tail as well as the episode prefix. Masks that require silence at terminal states make the tail cost zero. The benchmark communication accounting uses an elapsed-step counter to enforce the episode horizon.

\subsection{Least-Communication Baseline in Practice}
\label{appsec:minimum_communication_practice}

Fixing one supported choice per information state of a safe stochastic table restricts its possible paths, preserving safety and weakly reducing worst-case usage.

The depth-first branch-and-bound search explores transitions only when all entries for the joint choice are assigned. It branches on unassigned entries at the resulting frontier. A rejecting vertex or a path reaching the best known safe cost prunes the partial table, since every completion contains these forced prefixes. Once the frontier is exhausted, every completion has the same reachable graph and cost (Appendix~\ref{appsec:proof_minimum_representable_communication}). The incumbent becomes exact once the search rules out all cheaper safe tables.

In \env{Rescue}, the search graph omits the episode-horizon counter, retains the fire clock, and continues the dynamics past episode termination. The search finds a one-token table and rules out zero-cost tables on that graph (Table~\ref{tab:minimum_communication_scale}). The direct argument in Appendix~\ref{appsec:environments} proves the same minimum for the concrete episodes.

\subsection{Contract-Library Semantics and Certification}\label{appsec:contract_library_construction}

\paragraph*{Finite Contract Language.}
Given grammar depth $D$ and at most $k$ active obligations per agent, the implementation exhaustively generates local formulas from literals (and $\SafeSpec$ when locally expressible) using $\Next$, $\Always$, conjunction, disjunction, and optionally $\WeakUntil$. It simplifies and deduplicates each breadth-first layer, then forms contracts by conjoining at most $k$ formulas per agent. In \env{Forklift}, the declared grammar additionally synchronises the generated route family across roles. These grammar parameters and the benchmark's meaningful local atoms fix the finite search space, rather than a hand-authored catalogue of winning contracts. Construction aborts if a time or state limit is reached.

\paragraph*{Mask Construction.}
The implementation first synthesises protocol masks that enforce each agent's obligation against unrestricted physical teammates, then constructs local safety masks under these fixed teammate guarantees. Shared channel guarantees are checked independently, including at the initial broadcast. The base entry uses factorised shields. Finally, the joint predecessor checks the resulting fixed masks for global safety, selected obligations, nonblockingness, and affordability, using the certificate of Theorem~\ref{thm:rectangular_certification_soundness}.

\paragraph*{Model-relative Reduction.}
Canonicalisation uses the unrestricted supported graph, including globally rejecting behaviour. It identifies constant or equivalent propositions and merges formula automata only when synchronised exploration shows identical rejection behaviour. Environment invariants must hold on that unrestricted graph. These reductions preserve the certified language.

\balance
\subsection{Learned Communication Constraints for Unshielded Baselines}

All main comparisons enforce the same strict shared channel budget, including initial votes, by masking jointly unaffordable broadcasts. No-communication and minimum-budget methods use their explicitly labelled allowances. Unshielded algorithms retain their own physical safety treatment. The constrained learners additionally use the expected episodic communication constraint
$$
    \mathbb{E}_{\pi}\!\left[\sum_{t=0}^{T-1} \TokenCost(c_t)\right]
    \leq \CommBudget .
$$
They observe the joint per-round bandwidth as a team cost, use undiscounted communication returns terminated by either episode termination or truncation, and update one shared multiplier only from completed episodes:
$$
    \lambda_{\mathrm{com}}
    \leftarrow
    \Pi_{[0,\lambda_{\max}]}\!\left(
      \lambda_{\mathrm{com}}
      + \eta_{\lambda}
        \bigl(\overline{U}_{\mathrm{episode}}-\CommBudget\bigr)
    \right).
$$
\algo{IPPO-Lagrangian} retains an independent safety multiplier $\lambda_{\mathrm{safe}}^i$ for each agent and uses the policy advantage $A_R^i-\lambda_{\mathrm{safe}}^i A_{\mathrm{safe}}^i -\lambda_{\mathrm{com}}A_{\mathrm{com}}^i$.  \algo{IQL-Lagrangian} analogously selects messages and physical actions using $Q_R^i-\lambda_{\mathrm{safe}}^i Q_{\mathrm{safe}}^i -\lambda_{\mathrm{com}}Q_{\mathrm{com}}^i$, with separate reward, safety-cost, and communication-cost networks and targets.

The original \algo{CPO} update treats feasibility through a linearised expected-cost constraint, or feasibility plane~\cite{achiam2017constrained}. In \algo{ICPO}, shaped safety remains this \algo{CPO} constraint and continues to define the line search. Communication introduces a second episodic cost, so we adapt the update by placing the shared communication multiplier in the reward objective, giving the trust-region step the advantage $A_R^i-\lambda_{\mathrm{com}}A_{\mathrm{com}}^i$. Thus \algo{ICPO} preserves the original one-plane CPO update rather than solving a two-plane safety--communication subproblem. Its recurrent actor is also adapted to the two-phase setting: it samples the masked message and physical action phases jointly, their log-probabilities and categorical KL terms are summed, and the failure predictor is conditioned on both choices. The multiplier controls an expectation; in this comparison, the common channel mask separately enforces the strict per-path budget for every method.

\paragraph*{Two-Phase IQL Targets.}
The IQL variants fit separate communication and physical values. A communication transition has no reward or discount: its target is the target physical value after the actual broadcast, maximised over that state's legal physical actions. A physical transition receives the reward and one discount, then bootstraps from the next pre-communication message value. Double-Q uses the online head to select and the target head to evaluate in the corresponding phase. The replay buffer stores the actual post-broadcast physical mask; reward and cost critics follow the same phase order. The established epsilon schedule explores both messages and physical actions.
\algo{PQN-VDN} uses the same phase order with sums of local values and $Q(\lambda)$ physical targets. Its traces stop at episode resets; truncated transitions bootstrap from the final observation.

\subsection{Recency-weighted Contract Option Actor}
The contract-aware learners use an \emph{option actor} that maintains a shared score for every certified contract. After an episode using contract $\Contract_j$, its score receives the common scalar team return, while all contract counts and return sums are discounted by a fixed recency factor. At the next episode's initial communication round, the resulting contract scores bias only those message symbols configured as contract-selection messages. The bias is added to the message logits in \algo{Contract-IPPO} and to message action values in \algo{Contract-IQL}, subject to the underlying communication mask. The actor does not alter $\beta$, cannot select an uncertified contract, and is inactive after the initial broadcast. Its message logits remain subject to the initial communication mask, so every selectable contract and initial broadcast fits the deployed budget and has a certified continuation.

Recency weighting lets the option actor track changing contract returns as the learners evolve. \citet{adalat2026contract} use a non-stationary bandit as an outer policy for contract selection.

\let\section\AppendixSection
\let\subsection\AppendixSubsection
\fi

\end{document}